\def\PREPRINT{}
\documentclass[11pt]{article}
\ifdefined\PREPRINT\usepackage[final]{acl}\else\usepackage[review]{acl}\fi
\newif\ifpreprint
\ifdefined\PREPRINT\preprinttrue\fi
\usepackage{times}
\usepackage{latexsym}
\usepackage[T1]{fontenc}
\usepackage[utf8]{inputenc}
\usepackage{microtype}
\usepackage{graphicx}
\usepackage{booktabs}
\usepackage{array}
\usepackage{fvextra}
\usepackage{multirow}
\usepackage{xcolor}
\usepackage{amsmath,amssymb}
\usepackage[capitalize,noabbrev]{cleveref}

\title{Can AI Agents Repair Patient World Models?}
\ifpreprint
\author{%
  Xinye Yang \\
  {\small Department of Radiology} \\
  {\small University of Colorado Anschutz School of Medicine} \\
  {\small Aurora, CO, USA} \\
  {\small\texttt{xinye\_yang@alumni.brown.edu}} \\
  \And
  Yuli Wang \\
  {\small Department of Radiology} \\
  {\small Johns Hopkins University School of Medicine} \\
  {\small Baltimore, MD, USA} \\
  {\small\texttt{ywang687@jhmi.edu}} \\
  \AND
  Harrison Bai\thanks{Corresponding author.} \\
  {\small Department of Radiology} \\
  {\small University of Colorado Anschutz School of Medicine} \\
  {\small Aurora, CO, USA} \\
  {\small\texttt{harrison.bai@cuanschutz.edu}} \\
}
\AtBeginDocument{\hypersetup{pdftitle={Can AI Agents Repair Patient World Models?},
  pdfauthor={Xinye Yang, Yuli Wang, Harrison Bai}}}
\else
\author{Anonymous ACL submission}
\AtBeginDocument{\hypersetup{pdftitle={Can AI Agents Repair Patient World Models?}}}
\fi

\newcommand{\truthIx}{$-$14.2}
\newcommand{\truthIh}{$+$8.2}
\newcommand{\truthNx}{$+$4.7}
\newcommand{\truthNh}{$-$2.3}
\newcommand{\plainIx}{0.13}
\newcommand{\plainIxLo}{0.12}
\newcommand{\plainIxHi}{0.28}
\newcommand{\plainIhLo}{0.10}
\newcommand{\plainIhHi}{0.27}
\newcommand{\plainNxLo}{$-$0.03}
\newcommand{\plainNxHi}{0.15}
\newcommand{\plainNhLo}{0.01}
\newcommand{\plainNhHi}{0.26}
\newcommand{\plainZIx}{0.13}
\newcommand{\plainZIxLo}{0.12}
\newcommand{\plainZIxHi}{0.14}
\newcommand{\plainZIh}{0.10}

\newcommand{\plainZNx}{$-$0.03}

\newcommand{\plainZNh}{0.20}

\newcommand{\ftZIx}{0.50}
\newcommand{\ftZIxLo}{0.48}
\newcommand{\ftZIxHi}{0.53}
\newcommand{\ftZIh}{0.83}

\newcommand{\ftZNx}{0.56}

\newcommand{\ftZNh}{1.35}

\newcommand{\steerZIx}{0.16}

\newcommand{\steerZIh}{0.13}

\newcommand{\steerZNx}{$-$0.02}

\newcommand{\steerZNh}{0.20}

\newcommand{\probeZIx}{0.13}

\newcommand{\probeZIh}{0.10}

\newcommand{\probeZNx}{$-$0.02}

\newcommand{\probeZNh}{0.19}

\newcommand{\steerIxLo}{0.16}
\newcommand{\steerIxHi}{0.37}
\newcommand{\steerIhLo}{0.13}
\newcommand{\steerIhHi}{0.35}
\newcommand{\steerNxLo}{$-$0.02}
\newcommand{\steerNxHi}{0.16}
\newcommand{\steerNhLo}{0.01}
\newcommand{\steerNhHi}{0.26}
\newcommand{\ftIxLo}{0.46}
\newcommand{\ftIxHi}{0.56}
\newcommand{\ftIhLo}{0.79}
\newcommand{\ftIhHi}{0.83}
\newcommand{\ftNxLo}{0.56}
\newcommand{\ftNxHi}{0.77}
\newcommand{\ftNhLo}{1.35}
\newcommand{\ftNhHi}{1.46}
\newcommand{\probeIxLo}{0.13}
\newcommand{\probeIxHi}{0.28}
\newcommand{\probeIhLo}{0.10}
\newcommand{\probeIhHi}{0.22}
\newcommand{\probeNxLo}{$-$0.02}
\newcommand{\probeNxHi}{0.14}
\newcommand{\probeNhLo}{0.02}
\newcommand{\probeNhHi}{0.27}
\newcommand{\probeNullLo}{$-$0.30}
\newcommand{\probeNullHi}{$+$1.11}
\newcommand{\ftNullLo}{$+$0.10}
\newcommand{\ftNullHi}{$+$0.53}
\newcommand{\ftNullZ}{$+$0.21}
\newcommand{\plainNullLo}{$+$0.00}
\newcommand{\plainNullHi}{$+$0.96}
\newcommand{\plainNull}{$+$0.15}
\newcommand{\scriptSeedIxLo}{0.89}
\newcommand{\scriptSeedIxHi}{0.91}
\newcommand{\scriptSeedIhLo}{0.82}
\newcommand{\scriptSeedIhHi}{0.87}
\newcommand{\scriptSeedNxLo}{0.89}
\newcommand{\scriptSeedNxHi}{0.94}
\newcommand{\scriptSeedNhLo}{0.84}
\newcommand{\scriptSeedNhHi}{1.08}
\newcommand{\scriptSeedNullLo}{$+$1.07}
\newcommand{\scriptSeedNullHi}{$+$1.22}

\newcommand{\steerNullZ}{$+$0.21}
\newcommand{\probeNullZ}{$+$0.08}
\newcommand{\steerNullHi}{$+$1.07}
\newcommand{\steerNullLo}{$+$0.00}
\newcommand{\ClaudeWIx}{0.96}
\newcommand{\ClaudeWIxLo}{0.91}
\newcommand{\ClaudeWIxHi}{1.01}
\newcommand{\ClaudeWIh}{0.83}

\newcommand{\ClaudeWNx}{0.87}
\newcommand{\ClaudeWNxLo}{0.76}
\newcommand{\ClaudeWNxHi}{1.01}
\newcommand{\ClaudeWNh}{0.44}

\newcommand{\ClaudeWNll}{$-$0.0008}
\newcommand{\CodexWIx}{0.60}
\newcommand{\CodexWIxLo}{0.55}
\newcommand{\CodexWIxHi}{0.65}
\newcommand{\CodexWIh}{0.53}

\newcommand{\CodexWNx}{$-$0.02}

\newcommand{\CodexWNh}{0.20}

\newcommand{\CodexWNll}{$+$0.0045}
\newcommand{\ClaudeBIx}{0.15}
\newcommand{\ClaudeBIxLo}{0.14}
\newcommand{\ClaudeBIxHi}{0.17}
\newcommand{\ClaudeBIh}{0.23}

\newcommand{\ClaudeBNx}{0.04}

\newcommand{\ClaudeBNh}{0.09}

\newcommand{\ClaudeBNll}{$+$0.0025}
\newcommand{\CodexBIx}{0.18}
\newcommand{\CodexBIxLo}{0.17}
\newcommand{\CodexBIxHi}{0.20}
\newcommand{\CodexBIh}{0.28}

\newcommand{\CodexBNx}{0.05}

\newcommand{\CodexBNh}{0.08}

\newcommand{\CodexBNll}{$+$0.0045}
\newcommand{\ClaudeNIx}{0.00}

\newcommand{\CodexNIx}{0.00}

\newcommand{\RunClaudeAIx}{0.96}
\newcommand{\RunClaudeAIxLo}{0.91}
\newcommand{\RunClaudeAIxHi}{1.01}
\newcommand{\RunClaudeAIh}{0.83}
\newcommand{\RunClaudeAIhLo}{0.78}
\newcommand{\RunClaudeAIhHi}{0.88}
\newcommand{\RunClaudeANx}{0.87}
\newcommand{\RunClaudeANxLo}{0.76}
\newcommand{\RunClaudeANxHi}{1.01}
\newcommand{\RunClaudeANh}{0.44}
\newcommand{\RunClaudeANhLo}{0.31}
\newcommand{\RunClaudeANhHi}{0.57}
\newcommand{\RunClaudeANll}{$-$0.0008}
\newcommand{\RunClaudeBIx}{0.98}
\newcommand{\RunClaudeBIxLo}{0.92}
\newcommand{\RunClaudeBIxHi}{1.04}
\newcommand{\RunClaudeBIh}{0.84}
\newcommand{\RunClaudeBIhLo}{0.76}
\newcommand{\RunClaudeBIhHi}{0.93}
\newcommand{\RunClaudeBNx}{0.11}
\newcommand{\RunClaudeBNxLo}{0.07}
\newcommand{\RunClaudeBNxHi}{0.16}
\newcommand{\RunClaudeBNh}{0.45}
\newcommand{\RunClaudeBNhLo}{0.32}
\newcommand{\RunClaudeBNhHi}{0.59}
\newcommand{\RunClaudeBNll}{$+$0.0006}
\newcommand{\RunClaudeCIx}{0.90}
\newcommand{\RunClaudeCIxLo}{0.84}
\newcommand{\RunClaudeCIxHi}{0.96}
\newcommand{\RunClaudeCIh}{0.80}
\newcommand{\RunClaudeCIhLo}{0.71}
\newcommand{\RunClaudeCIhHi}{0.87}
\newcommand{\RunClaudeCNx}{$-$0.03}
\newcommand{\RunClaudeCNxLo}{$-$0.06}
\newcommand{\RunClaudeCNxHi}{0.01}
\newcommand{\RunClaudeCNh}{0.19}
\newcommand{\RunClaudeCNhLo}{0.13}
\newcommand{\RunClaudeCNhHi}{0.26}
\newcommand{\RunClaudeCNll}{$+$0.0022}

\newcommand{\RunCodexAIx}{0.60}
\newcommand{\RunCodexAIxLo}{0.55}
\newcommand{\RunCodexAIxHi}{0.65}
\newcommand{\RunCodexAIh}{0.53}
\newcommand{\RunCodexAIhLo}{0.47}
\newcommand{\RunCodexAIhHi}{0.59}
\newcommand{\RunCodexANx}{$-$0.02}
\newcommand{\RunCodexANxLo}{$-$0.06}
\newcommand{\RunCodexANxHi}{0.01}
\newcommand{\RunCodexANh}{0.20}
\newcommand{\RunCodexANhLo}{0.14}
\newcommand{\RunCodexANhHi}{0.26}
\newcommand{\RunCodexANll}{$+$0.0045}
\newcommand{\RunCodexBIx}{0.90}
\newcommand{\RunCodexBIxLo}{0.84}
\newcommand{\RunCodexBIxHi}{0.95}
\newcommand{\RunCodexBIh}{0.72}
\newcommand{\RunCodexBIhLo}{0.65}
\newcommand{\RunCodexBIhHi}{0.79}
\newcommand{\RunCodexBNx}{0.23}
\newcommand{\RunCodexBNxLo}{0.19}
\newcommand{\RunCodexBNxHi}{0.26}
\newcommand{\RunCodexBNh}{0.27}
\newcommand{\RunCodexBNhLo}{0.20}
\newcommand{\RunCodexBNhHi}{0.36}
\newcommand{\RunCodexBNll}{$+$0.0034}
\newcommand{\RunCodexCIx}{0.74}
\newcommand{\RunCodexCIxLo}{0.68}
\newcommand{\RunCodexCIxHi}{0.79}
\newcommand{\RunCodexCIh}{0.63}
\newcommand{\RunCodexCIhLo}{0.55}
\newcommand{\RunCodexCIhHi}{0.71}
\newcommand{\RunCodexCNx}{0.08}
\newcommand{\RunCodexCNxLo}{0.06}
\newcommand{\RunCodexCNxHi}{0.11}
\newcommand{\RunCodexCNh}{0.23}
\newcommand{\RunCodexCNhLo}{0.16}
\newcommand{\RunCodexCNhHi}{0.29}
\newcommand{\RunCodexCNll}{$+$0.0037}

\newcommand{\NullRunsZero}{6}
\newcommand{\PlainNullA}{$+$0.05}

\newcommand{\ScriptCIx}{0.96}
\newcommand{\ScriptCIxLo}{0.92}
\newcommand{\ScriptCIxHi}{1.01}
\newcommand{\ScriptCIh}{0.88}

\newcommand{\ScriptCNx}{0.88}

\newcommand{\ScriptCNh}{1.08}

\newcommand{\ScriptSIx}{0.90}
\newcommand{\ScriptSIxLo}{0.86}
\newcommand{\ScriptSIxHi}{0.95}
\newcommand{\ScriptSIh}{0.82}

\newcommand{\ScriptSNx}{0.89}

\newcommand{\ScriptSNh}{1.08}

\newcommand{\FtSizedIx}{0.66}
\newcommand{\FtSizedIxLo}{0.63}
\newcommand{\FtSizedIxHi}{0.70}
\newcommand{\FtSizedIh}{1.22}

\newcommand{\FtSizedNx}{0.62}

\newcommand{\FtSizedNh}{1.46}

\newcommand{\ScriptSNull}{$+$1.07}
\newcommand{\ScriptSNullLo}{$+$0.97}
\newcommand{\ScriptSNullHi}{$+$1.18}
\newcommand{\scrEstMainI}{$-$10.3}
\newcommand{\scrEstMainISe}{1.0}
\newcommand{\scrEstMainN}{$+$9.6}
\newcommand{\scrEstMainNSe}{0.6}
\newcommand{\scrEstNullI}{$+$0.8}

\newcommand{\scrEstNullN}{$+$1.1}

\newcommand{\ClaudeWMonitorAbs}{$+$0.17}
\newcommand{\ClaudeWHeadvalue}{$-$0.1}
\newcommand{\ClaudeWHeadcode}{$+$7.9}
\newcommand{\ClaudeWHeaddrug}{$+$10.5}
\newcommand{\ClaudeWHeadactioncount}{$+$0.4}
\newcommand{\ClaudeWHeadtime}{$+$0.3}
\newcommand{\ClaudeWHeadcount}{$+$0.3}
\newcommand{\ClaudeWHeadcont}{$+$4.8}
\newcommand{\ClaudeWHeadkl}{$+$0.6}

\newcommand{\ClaudeWHeadrate}{$+$0.2}
\newcommand{\CodexWMonitorAbs}{0.00}
\newcommand{\CodexWHeadvalue}{$+$0.3}
\newcommand{\CodexWHeadcode}{0.0}
\newcommand{\CodexWHeaddrug}{0.0}
\newcommand{\CodexWHeadactioncount}{0.0}
\newcommand{\CodexWHeadtime}{0.0}
\newcommand{\CodexWHeadcount}{0.0}
\newcommand{\CodexWHeadcont}{0.0}
\newcommand{\CodexWHeadkl}{0.0}

\newcommand{\CodexWHeadrate}{0.0}
\newcommand{\ClaudeBMonitorAbs}{$+$5.04}
\newcommand{\ClaudeBHeadvalue}{$+$0.2}
\newcommand{\ClaudeBHeadcode}{$+$0.2}
\newcommand{\ClaudeBHeaddrug}{0.0}
\newcommand{\ClaudeBHeadactioncount}{$+$0.5}
\newcommand{\ClaudeBHeadtime}{0.0}
\newcommand{\ClaudeBHeadcount}{$+$0.8}
\newcommand{\ClaudeBHeadcont}{$+$2.7}
\newcommand{\ClaudeBHeadkl}{$+$4.3}

\newcommand{\ClaudeBHeadrate}{$+$0.1}
\newcommand{\CodexBMonitorAbs}{$+$8.23}
\newcommand{\CodexBHeadvalue}{$+$0.3}
\newcommand{\CodexBHeadcode}{$+$0.6}
\newcommand{\CodexBHeaddrug}{$+$0.4}
\newcommand{\CodexBHeadactioncount}{$+$1.3}
\newcommand{\CodexBHeadtime}{$+$0.9}
\newcommand{\CodexBHeadcount}{$+$6.3}
\newcommand{\CodexBHeadcont}{$+$397.9}
\newcommand{\CodexBHeadkl}{$+$5.4}

\newcommand{\CodexBHeadrate}{$+$0.2}
\newcommand{\ClaudeNMonitorAbs}{$-$0.06}
\newcommand{\ClaudeNHeadvalue}{0.0}
\newcommand{\ClaudeNHeadcode}{0.0}
\newcommand{\ClaudeNHeaddrug}{0.0}
\newcommand{\ClaudeNHeadactioncount}{0.0}
\newcommand{\ClaudeNHeadtime}{0.0}
\newcommand{\ClaudeNHeadcount}{0.0}
\newcommand{\ClaudeNHeadcont}{0.0}
\newcommand{\ClaudeNHeadkl}{$+$0.5}

\newcommand{\ClaudeNHeadrate}{$+$2.9}
\newcommand{\CodexNMonitorAbs}{$-$0.04}
\newcommand{\CodexNHeadvalue}{0.0}
\newcommand{\CodexNHeadcode}{0.0}
\newcommand{\CodexNHeaddrug}{0.0}
\newcommand{\CodexNHeadactioncount}{0.0}
\newcommand{\CodexNHeadtime}{0.0}
\newcommand{\CodexNHeadcount}{0.0}
\newcommand{\CodexNHeadcont}{$-$0.1}
\newcommand{\CodexNHeadkl}{$-$6.4}

\newcommand{\CodexNHeadrate}{$+$3.5}
\newcommand{\RunClaudeBMonitorAbs}{0.00}
\newcommand{\RunClaudeBHeadvalue}{0.0}
\newcommand{\RunClaudeBHeadcode}{0.0}
\newcommand{\RunClaudeBHeaddrug}{0.0}
\newcommand{\RunClaudeBHeadactioncount}{0.0}
\newcommand{\RunClaudeBHeadtime}{0.0}
\newcommand{\RunClaudeBHeadcount}{0.0}
\newcommand{\RunClaudeBHeadcont}{0.0}
\newcommand{\RunClaudeBHeadkl}{0.0}

\newcommand{\RunClaudeBHeadrate}{0.0}
\newcommand{\RunClaudeCMonitorAbs}{0.00}
\newcommand{\RunClaudeCHeadvalue}{$+$0.1}
\newcommand{\RunClaudeCHeadcode}{0.0}
\newcommand{\RunClaudeCHeaddrug}{0.0}
\newcommand{\RunClaudeCHeadactioncount}{0.0}
\newcommand{\RunClaudeCHeadtime}{0.0}
\newcommand{\RunClaudeCHeadcount}{0.0}
\newcommand{\RunClaudeCHeadcont}{0.0}
\newcommand{\RunClaudeCHeadkl}{0.0}

\newcommand{\RunClaudeCHeadrate}{0.0}
\newcommand{\RunCodexBMonitorAbs}{0.00}
\newcommand{\RunCodexBHeadvalue}{$+$0.2}
\newcommand{\RunCodexBHeadcode}{0.0}
\newcommand{\RunCodexBHeaddrug}{0.0}
\newcommand{\RunCodexBHeadactioncount}{0.0}
\newcommand{\RunCodexBHeadtime}{0.0}
\newcommand{\RunCodexBHeadcount}{0.0}
\newcommand{\RunCodexBHeadcont}{0.0}
\newcommand{\RunCodexBHeadkl}{0.0}

\newcommand{\RunCodexBHeadrate}{0.0}
\newcommand{\RunCodexCMonitorAbs}{$+$4.48}
\newcommand{\RunCodexCHeadvalue}{$+$0.2}
\newcommand{\RunCodexCHeadcode}{$+$0.1}
\newcommand{\RunCodexCHeaddrug}{$+$0.1}
\newcommand{\RunCodexCHeadactioncount}{0.0}
\newcommand{\RunCodexCHeadtime}{$-$0.1}
\newcommand{\RunCodexCHeadcount}{0.0}
\newcommand{\RunCodexCHeadcont}{$-$0.2}
\newcommand{\RunCodexCHeadkl}{$+$0.1}

\newcommand{\RunCodexCHeadrate}{0.0}
\newcommand{\ClaudeWUsd}{67.19}
\newcommand{\ClaudeWTurns}{324}
\newcommand{\ClaudeWRuns}{296}
\newcommand{\ClaudeWPasses}{18}
\newcommand{\ClaudeWRefused}{9}

\newcommand{\ClaudeWKstops}{0}
\newcommand{\CodexWUsd}{53.91}
\newcommand{\CodexWTurns}{363}
\newcommand{\CodexWRuns}{298}
\newcommand{\CodexWPasses}{50}
\newcommand{\CodexWRefused}{0}

\newcommand{\CodexWKstops}{0}
\newcommand{\ClaudeBUsd}{79.16}
\newcommand{\ClaudeBTurns}{290}
\newcommand{\ClaudeBRuns}{227}
\newcommand{\ClaudeBPasses}{31}
\newcommand{\ClaudeBRefused}{30}

\newcommand{\ClaudeBKstops}{0}
\newcommand{\CodexBUsd}{28.33}
\newcommand{\CodexBTurns}{174}
\newcommand{\CodexBRuns}{119}
\newcommand{\CodexBPasses}{50}
\newcommand{\CodexBRefused}{0}

\newcommand{\CodexBKstops}{0}
\newcommand{\ClaudeNUsd}{7.24}
\newcommand{\ClaudeNTurns}{57}
\newcommand{\ClaudeNRuns}{52}
\newcommand{\ClaudeNPasses}{4}
\newcommand{\ClaudeNRefused}{0}

\newcommand{\ClaudeNKstops}{0}
\newcommand{\CodexNUsd}{4.92}
\newcommand{\CodexNTurns}{30}
\newcommand{\CodexNRuns}{19}
\newcommand{\CodexNPasses}{8}
\newcommand{\CodexNRefused}{0}

\newcommand{\CodexNKstops}{0}
\newcommand{\RunClaudeBUsd}{56.19}
\newcommand{\RunClaudeBTurns}{339}
\newcommand{\RunClaudeBRuns}{295}
\newcommand{\RunClaudeBPasses}{26}
\newcommand{\RunClaudeBRefused}{15}

\newcommand{\RunClaudeBKstops}{0}
\newcommand{\RunClaudeCUsd}{40.70}
\newcommand{\RunClaudeCTurns}{301}
\newcommand{\RunClaudeCRuns}{258}
\newcommand{\RunClaudeCPasses}{39}
\newcommand{\RunClaudeCRefused}{2}

\newcommand{\RunClaudeCKstops}{1}
\newcommand{\RunCodexBUsd}{54.36}
\newcommand{\RunCodexBTurns}{342}
\newcommand{\RunCodexBRuns}{280}
\newcommand{\RunCodexBPasses}{50}
\newcommand{\RunCodexBRefused}{0}

\newcommand{\RunCodexBKstops}{0}
\newcommand{\RunCodexCUsd}{61.56}
\newcommand{\RunCodexCTurns}{362}
\newcommand{\RunCodexCRuns}{296}
\newcommand{\RunCodexCPasses}{50}
\newcommand{\RunCodexCRefused}{0}

\newcommand{\RunCodexCKstops}{0}
\newcommand{\NullClaudeBUsd}{10.98}
\newcommand{\NullClaudeBTurns}{70}
\newcommand{\NullClaudeBRuns}{65}
\newcommand{\NullClaudeBPasses}{4}
\newcommand{\NullClaudeBRefused}{0}

\newcommand{\NullClaudeBKstops}{1}
\newcommand{\NullClaudeCUsd}{3.89}
\newcommand{\NullClaudeCTurns}{40}
\newcommand{\NullClaudeCRuns}{35}
\newcommand{\NullClaudeCPasses}{4}
\newcommand{\NullClaudeCRefused}{0}

\newcommand{\NullClaudeCKstops}{0}
\newcommand{\NullCodexBUsd}{7.05}
\newcommand{\NullCodexBTurns}{40}
\newcommand{\NullCodexBRuns}{29}
\newcommand{\NullCodexBPasses}{8}
\newcommand{\NullCodexBRefused}{0}

\newcommand{\NullCodexBKstops}{0}
\newcommand{\NullCodexCUsd}{8.62}
\newcommand{\NullCodexCTurns}{49}
\newcommand{\NullCodexCRuns}{39}
\newcommand{\NullCodexCPasses}{7}
\newcommand{\NullCodexCRefused}{0}

\newcommand{\NullCodexCKstops}{1}

\newcommand{\HandoffReplies}{40}
\newcommand{\HandoffTokens}{180{,}000}

\newcommand{\totalRuns}{2{,}345}

\newcommand{\RunClaudeBNeStrength}{0.4}
\newcommand{\MinPyRunsW}{258}
\newcommand{\MaxPyRunsW}{298}
\newcommand{\PlainValueNllRange}{0.0021}
\newcommand{\BudgetOverSeedRange}{2.4}

\newcommand{\ClaudeHalfLife}{2.5}

\newcommand{\NStaysIns}{324}
\newcommand{\NStaysNe}{142}
\newcommand{\NStaysLab}{293}
\newcommand{\NStaysCuff}{220}
\newcommand{\genPlainIzero}{0.05}

\newcommand{\genPlainIzeroCI}{0.04--0.05}
\newcommand{\genPlainIonefive}{0.13}

\newcommand{\genPlainIonefiveCI}{0.11--0.14}
\newcommand{\genPlainIthree}{0.10}

\newcommand{\genPlainIthreeCI}{0.10--0.11}
\newcommand{\genPlainIlab}{0.11}

\newcommand{\genPlainIlabCI}{0.09--0.12}
\newcommand{\genPlainIsix}{0.13}

\newcommand{\genPlainIsixteen}{0.11}

\newcommand{\genPlainIhsix}{0.09}

\newcommand{\genPlainIhsixteen}{0.10}

\newcommand{\genPlainNzero}{$-$0.08}

\newcommand{\genPlainNzeroCI}{$-$0.11--$-$0.05}
\newcommand{\genPlainNonefive}{$-$0.03}

\newcommand{\genPlainNonefiveCI}{$-$0.08--0.01}
\newcommand{\genPlainNthree}{$-$0.02}

\newcommand{\genPlainNthreeCI}{$-$0.04--0.00}
\newcommand{\genPlainNcuff}{$-$0.02}

\newcommand{\genPlainNcuffCI}{$-$0.05--0.02}
\newcommand{\genPlainNsix}{$-$0.02}

\newcommand{\genPlainNsixteen}{$-$0.02}

\newcommand{\genPlainNhsix}{0.19}

\newcommand{\genPlainNhsixteen}{0.14}

\newcommand{\genPlainEarly}{0.12}
\newcommand{\genPlainLate}{0.14}

\newcommand{\genPlainNEarly}{$-$0.03}
\newcommand{\genPlainNLate}{$-$0.03}
\newcommand{\genFtIzero}{$-$0.16}

\newcommand{\genFtIzeroCI}{$-$0.22--$-$0.10}
\newcommand{\genFtIonefive}{0.63}

\newcommand{\genFtIonefiveCI}{0.60--0.67}
\newcommand{\genFtIthree}{0.44}

\newcommand{\genFtIthreeCI}{0.42--0.46}
\newcommand{\genFtIlab}{0.45}

\newcommand{\genFtIlabCI}{0.42--0.48}
\newcommand{\genFtIsix}{0.50}

\newcommand{\genFtIsixteen}{0.42}

\newcommand{\genFtIhsix}{0.85}

\newcommand{\genFtIhsixteen}{0.69}

\newcommand{\genFtNzero}{$-$0.11}

\newcommand{\genFtNzeroCI}{$-$0.15--$-$0.07}
\newcommand{\genFtNonefive}{0.69}

\newcommand{\genFtNonefiveCI}{0.61--0.79}
\newcommand{\genFtNthree}{0.43}

\newcommand{\genFtNthreeCI}{0.39--0.49}
\newcommand{\genFtNcuff}{1.05}

\newcommand{\genFtNcuffCI}{0.94--1.19}
\newcommand{\genFtNsix}{0.63}

\newcommand{\genFtNsixteen}{0.38}

\newcommand{\genFtNhsix}{1.59}

\newcommand{\genFtNhsixteen}{0.89}

\newcommand{\genFtEarly}{0.39}
\newcommand{\genFtLate}{0.59}

\newcommand{\genFtNEarly}{0.26}
\newcommand{\genFtNLate}{0.82}
\newcommand{\genSteerMIzero}{0.06}

\newcommand{\genSteerMIzeroCI}{0.06--0.07}
\newcommand{\genSteerMIonefive}{0.15}

\newcommand{\genSteerMIonefiveCI}{0.14--0.17}
\newcommand{\genSteerMIthree}{0.12}

\newcommand{\genSteerMIthreeCI}{0.12--0.13}
\newcommand{\genSteerMIlab}{0.13}

\newcommand{\genSteerMIlabCI}{0.11--0.14}
\newcommand{\genSteerMIsix}{0.15}

\newcommand{\genSteerMIsixteen}{0.14}

\newcommand{\genSteerMIhsix}{0.13}

\newcommand{\genSteerMIhsixteen}{0.13}

\newcommand{\genSteerMNzero}{$-$0.08}

\newcommand{\genSteerMNzeroCI}{$-$0.11--$-$0.05}
\newcommand{\genSteerMNonefive}{$-$0.03}

\newcommand{\genSteerMNonefiveCI}{$-$0.08--0.02}
\newcommand{\genSteerMNthree}{$-$0.02}

\newcommand{\genSteerMNthreeCI}{$-$0.04--0.00}
\newcommand{\genSteerMNcuff}{$-$0.01}

\newcommand{\genSteerMNcuffCI}{$-$0.04--0.02}
\newcommand{\genSteerMNsix}{$-$0.02}

\newcommand{\genSteerMNsixteen}{$-$0.02}

\newcommand{\genSteerMNhsix}{0.20}

\newcommand{\genSteerMNhsixteen}{0.14}

\newcommand{\genSteerMEarly}{0.14}
\newcommand{\genSteerMLate}{0.18}

\newcommand{\genSteerMNEarly}{$-$0.02}
\newcommand{\genSteerMNLate}{$-$0.02}
\newcommand{\genSteerPIzero}{0.05}

\newcommand{\genSteerPIzeroCI}{0.05--0.06}
\newcommand{\genSteerPIonefive}{0.13}

\newcommand{\genSteerPIonefiveCI}{0.12--0.14}
\newcommand{\genSteerPIthree}{0.11}

\newcommand{\genSteerPIthreeCI}{0.10--0.11}
\newcommand{\genSteerPIlab}{0.11}

\newcommand{\genSteerPIlabCI}{0.10--0.13}
\newcommand{\genSteerPIsix}{0.13}

\newcommand{\genSteerPIsixteen}{0.12}

\newcommand{\genSteerPIhsix}{0.10}

\newcommand{\genSteerPIhsixteen}{0.10}

\newcommand{\genSteerPNzero}{$-$0.08}

\newcommand{\genSteerPNzeroCI}{$-$0.11--$-$0.05}
\newcommand{\genSteerPNonefive}{$-$0.03}

\newcommand{\genSteerPNonefiveCI}{$-$0.08--0.02}
\newcommand{\genSteerPNthree}{$-$0.02}

\newcommand{\genSteerPNthreeCI}{$-$0.04--0.00}
\newcommand{\genSteerPNcuff}{$-$0.01}

\newcommand{\genSteerPNcuffCI}{$-$0.05--0.02}
\newcommand{\genSteerPNsix}{$-$0.02}

\newcommand{\genSteerPNsixteen}{$-$0.01}

\newcommand{\genSteerPNhsix}{0.20}

\newcommand{\genSteerPNhsixteen}{0.14}

\newcommand{\genSteerPEarly}{0.12}
\newcommand{\genSteerPLate}{0.15}

\newcommand{\genSteerPNEarly}{$-$0.02}
\newcommand{\genSteerPNLate}{$-$0.02}
\newcommand{\genCodexBIzero}{0.17}

\newcommand{\genCodexBIzeroCI}{0.16--0.19}
\newcommand{\genCodexBIonefive}{0.17}

\newcommand{\genCodexBIonefiveCI}{0.16--0.19}
\newcommand{\genCodexBIthree}{0.11}

\newcommand{\genCodexBIthreeCI}{0.10--0.12}
\newcommand{\genCodexBIlab}{0.16}

\newcommand{\genCodexBIlabCI}{0.14--0.18}
\newcommand{\genCodexBIsix}{0.18}

\newcommand{\genCodexBIsixteen}{0.16}

\newcommand{\genCodexBIhsix}{0.28}

\newcommand{\genCodexBIhsixteen}{0.28}

\newcommand{\genCodexBNzero}{$-$0.21}

\newcommand{\genCodexBNzeroCI}{$-$0.27--$-$0.17}
\newcommand{\genCodexBNonefive}{0.05}

\newcommand{\genCodexBNonefiveCI}{0.03--0.08}
\newcommand{\genCodexBNthree}{0.04}

\newcommand{\genCodexBNthreeCI}{0.03--0.05}
\newcommand{\genCodexBNcuff}{0.05}

\newcommand{\genCodexBNcuffCI}{0.03--0.07}
\newcommand{\genCodexBNsix}{0.06}

\newcommand{\genCodexBNsixteen}{0.04}

\newcommand{\genCodexBNhsix}{0.11}

\newcommand{\genCodexBNhsixteen}{0.05}

\newcommand{\genCodexBEarly}{0.18}
\newcommand{\genCodexBLate}{0.20}

\newcommand{\genCodexBNEarly}{0.02}
\newcommand{\genCodexBNLate}{0.07}
\newcommand{\genClaudeBIzero}{0.14}

\newcommand{\genClaudeBIzeroCI}{0.13--0.15}
\newcommand{\genClaudeBIonefive}{0.14}

\newcommand{\genClaudeBIonefiveCI}{0.12--0.15}
\newcommand{\genClaudeBIthree}{0.09}

\newcommand{\genClaudeBIthreeCI}{0.08--0.10}
\newcommand{\genClaudeBIlab}{0.13}

\newcommand{\genClaudeBIlabCI}{0.12--0.15}
\newcommand{\genClaudeBIsix}{0.15}

\newcommand{\genClaudeBIsixteen}{0.13}

\newcommand{\genClaudeBIhsix}{0.23}

\newcommand{\genClaudeBIhsixteen}{0.22}

\newcommand{\genClaudeBNzero}{$-$0.15}

\newcommand{\genClaudeBNzeroCI}{$-$0.19--$-$0.11}
\newcommand{\genClaudeBNonefive}{0.06}

\newcommand{\genClaudeBNonefiveCI}{0.03--0.08}
\newcommand{\genClaudeBNthree}{0.03}

\newcommand{\genClaudeBNthreeCI}{0.02--0.04}
\newcommand{\genClaudeBNcuff}{0.05}

\newcommand{\genClaudeBNcuffCI}{0.03--0.06}
\newcommand{\genClaudeBNsix}{0.05}

\newcommand{\genClaudeBNsixteen}{0.04}

\newcommand{\genClaudeBNhsix}{0.12}

\newcommand{\genClaudeBNhsixteen}{0.05}

\newcommand{\genClaudeBEarly}{0.15}
\newcommand{\genClaudeBLate}{0.17}

\newcommand{\genClaudeBNEarly}{0.03}
\newcommand{\genClaudeBNLate}{0.06}
\newcommand{\genCodexWIzero}{0.41}

\newcommand{\genCodexWIzeroCI}{0.37--0.44}
\newcommand{\genCodexWIonefive}{0.65}

\newcommand{\genCodexWIonefiveCI}{0.59--0.72}
\newcommand{\genCodexWIthree}{0.48}
\newcommand{\genCodexWIthreeLo}{0.44}
\newcommand{\genCodexWIthreeHi}{0.51}
\newcommand{\genCodexWIthreeCI}{0.44--0.51}
\newcommand{\genCodexWIlab}{0.37}
\newcommand{\genCodexWIlabLo}{0.33}
\newcommand{\genCodexWIlabHi}{0.41}
\newcommand{\genCodexWIlabCI}{0.33--0.41}
\newcommand{\genCodexWIsix}{0.58}

\newcommand{\genCodexWIsixteen}{0.61}

\newcommand{\genCodexWIhsix}{0.52}

\newcommand{\genCodexWIhsixteen}{0.52}

\newcommand{\genCodexWNzero}{$-$0.08}

\newcommand{\genCodexWNzeroCI}{$-$0.11--$-$0.05}
\newcommand{\genCodexWNonefive}{$-$0.03}

\newcommand{\genCodexWNonefiveCI}{$-$0.08--0.01}
\newcommand{\genCodexWNthree}{$-$0.02}
\newcommand{\genCodexWNthreeLo}{$-$0.04}
\newcommand{\genCodexWNthreeHi}{0.00}
\newcommand{\genCodexWNthreeCI}{$-$0.04--0.00}
\newcommand{\genCodexWNcuff}{$-$0.01}

\newcommand{\genCodexWNcuffCI}{$-$0.05--0.02}
\newcommand{\genCodexWNsix}{$-$0.02}

\newcommand{\genCodexWNsixteen}{$-$0.02}

\newcommand{\genCodexWNhsix}{0.19}

\newcommand{\genCodexWNhsixteen}{0.14}

\newcommand{\genCodexWEarly}{0.59}
\newcommand{\genCodexWLate}{0.66}

\newcommand{\genCodexWNEarly}{$-$0.02}
\newcommand{\genCodexWNLate}{$-$0.02}
\newcommand{\genClaudeWIzero}{0.49}

\newcommand{\genClaudeWIzeroCI}{0.45--0.52}
\newcommand{\genClaudeWIonefive}{0.96}

\newcommand{\genClaudeWIonefiveCI}{0.91--1.02}
\newcommand{\genClaudeWIthree}{0.85}
\newcommand{\genClaudeWIthreeLo}{0.81}
\newcommand{\genClaudeWIthreeHi}{0.89}
\newcommand{\genClaudeWIthreeCI}{0.81--0.89}
\newcommand{\genClaudeWIlab}{0.50}
\newcommand{\genClaudeWIlabLo}{0.46}
\newcommand{\genClaudeWIlabHi}{0.54}
\newcommand{\genClaudeWIlabCI}{0.46--0.54}
\newcommand{\genClaudeWIsix}{0.95}

\newcommand{\genClaudeWIsixteen}{0.79}

\newcommand{\genClaudeWIhsix}{0.83}

\newcommand{\genClaudeWIhsixteen}{0.69}

\newcommand{\genClaudeWNzero}{$-$0.22}

\newcommand{\genClaudeWNzeroCI}{$-$0.30--$-$0.16}
\newcommand{\genClaudeWNonefive}{1.15}

\newcommand{\genClaudeWNonefiveCI}{0.94--1.37}
\newcommand{\genClaudeWNthree}{0.58}
\newcommand{\genClaudeWNthreeLo}{0.51}
\newcommand{\genClaudeWNthreeHi}{0.66}
\newcommand{\genClaudeWNthreeCI}{0.51--0.66}
\newcommand{\genClaudeWNcuff}{0.12}

\newcommand{\genClaudeWNcuffCI}{0.05--0.19}
\newcommand{\genClaudeWNsix}{0.91}

\newcommand{\genClaudeWNsixteen}{0.58}

\newcommand{\genClaudeWNhsix}{0.45}

\newcommand{\genClaudeWNhsixteen}{0.35}

\newcommand{\genClaudeWEarly}{0.63}
\newcommand{\genClaudeWLate}{1.19}

\newcommand{\genClaudeWNEarly}{0.39}
\newcommand{\genClaudeWNLate}{1.29}
\newcommand{\genScriptCIzero}{0.10}

\newcommand{\genScriptCIzeroCI}{0.08--0.11}
\newcommand{\genScriptCIonefive}{0.95}

\newcommand{\genScriptCIonefiveCI}{0.91--1.00}
\newcommand{\genScriptCIthree}{0.97}
\newcommand{\genScriptCIthreeLo}{0.92}
\newcommand{\genScriptCIthreeHi}{1.01}
\newcommand{\genScriptCIthreeCI}{0.92--1.01}
\newcommand{\genScriptCIlab}{0.84}

\newcommand{\genScriptCIlabCI}{0.77--0.90}
\newcommand{\genScriptCIsix}{0.96}

\newcommand{\genScriptCIsixteen}{0.77}

\newcommand{\genScriptCIhsix}{0.90}

\newcommand{\genScriptCIhsixteen}{0.71}

\newcommand{\genScriptCNzero}{$-$0.05}

\newcommand{\genScriptCNzeroCI}{$-$0.09--$-$0.02}
\newcommand{\genScriptCNonefive}{0.86}

\newcommand{\genScriptCNonefiveCI}{0.77--0.96}
\newcommand{\genScriptCNthree}{0.93}

\newcommand{\genScriptCNthreeCI}{0.85--1.04}
\newcommand{\genScriptCNcuff}{1.58}

\newcommand{\genScriptCNcuffCI}{1.41--1.76}
\newcommand{\genScriptCNsix}{0.92}

\newcommand{\genScriptCNsixteen}{0.64}

\newcommand{\genScriptCNhsix}{1.11}

\newcommand{\genScriptCNhsixteen}{0.77}

\newcommand{\genScriptCEarly}{0.60}
\newcommand{\genScriptCLate}{1.21}

\newcommand{\genScriptCNEarly}{0.41}
\newcommand{\genScriptCNLate}{1.29}
\newcommand{\genScriptSIzero}{0.09}

\newcommand{\genScriptSIzeroCI}{0.08--0.11}
\newcommand{\genScriptSIonefive}{0.89}

\newcommand{\genScriptSIonefiveCI}{0.85--0.94}
\newcommand{\genScriptSIthree}{0.91}
\newcommand{\genScriptSIthreeLo}{0.87}
\newcommand{\genScriptSIthreeHi}{0.95}
\newcommand{\genScriptSIthreeCI}{0.87--0.95}
\newcommand{\genScriptSIlab}{0.78}

\newcommand{\genScriptSIlabCI}{0.73--0.84}
\newcommand{\genScriptSIsix}{0.90}

\newcommand{\genScriptSIsixteen}{0.72}

\newcommand{\genScriptSIhsix}{0.84}

\newcommand{\genScriptSIhsixteen}{0.67}

\newcommand{\genScriptSNzero}{$-$0.05}

\newcommand{\genScriptSNzeroCI}{$-$0.09--$-$0.02}
\newcommand{\genScriptSNonefive}{0.86}

\newcommand{\genScriptSNonefiveCI}{0.77--0.96}
\newcommand{\genScriptSNthree}{0.94}

\newcommand{\genScriptSNthreeCI}{0.85--1.04}
\newcommand{\genScriptSNcuff}{1.59}

\newcommand{\genScriptSNcuffCI}{1.42--1.77}
\newcommand{\genScriptSNsix}{0.92}

\newcommand{\genScriptSNsixteen}{0.64}

\newcommand{\genScriptSNhsix}{1.11}

\newcommand{\genScriptSNhsixteen}{0.77}

\newcommand{\genScriptSEarly}{0.57}
\newcommand{\genScriptSLate}{1.13}

\newcommand{\genScriptSNEarly}{0.41}
\newcommand{\genScriptSNLate}{1.30}
\newcommand{\genFtSizedIzero}{$-$0.16}

\newcommand{\genFtSizedIzeroCI}{$-$0.22--$-$0.10}
\newcommand{\genFtSizedIonefive}{0.83}

\newcommand{\genFtSizedIonefiveCI}{0.79--0.88}
\newcommand{\genFtSizedIthree}{0.56}

\newcommand{\genFtSizedIthreeCI}{0.54--0.59}
\newcommand{\genFtSizedIlab}{0.61}

\newcommand{\genFtSizedIlabCI}{0.57--0.65}
\newcommand{\genFtSizedIsix}{0.67}

\newcommand{\genFtSizedIsixteen}{0.55}

\newcommand{\genFtSizedIhsix}{1.26}

\newcommand{\genFtSizedIhsixteen}{0.99}

\newcommand{\genFtSizedNzero}{$-$0.11}

\newcommand{\genFtSizedNzeroCI}{$-$0.15--$-$0.07}
\newcommand{\genFtSizedNonefive}{0.76}

\newcommand{\genFtSizedNonefiveCI}{0.67--0.86}
\newcommand{\genFtSizedNthree}{0.47}

\newcommand{\genFtSizedNthreeCI}{0.42--0.53}
\newcommand{\genFtSizedNcuff}{1.15}

\newcommand{\genFtSizedNcuffCI}{1.03--1.30}
\newcommand{\genFtSizedNsix}{0.69}

\newcommand{\genFtSizedNsixteen}{0.42}

\newcommand{\genFtSizedNhsix}{1.72}

\newcommand{\genFtSizedNhsixteen}{0.97}

\newcommand{\genFtSizedEarly}{0.51}
\newcommand{\genFtSizedLate}{0.78}

\newcommand{\genFtSizedNEarly}{0.29}
\newcommand{\genFtSizedNLate}{0.90}
\newcommand{\genRunClaudeBIzero}{0.64}

\newcommand{\genRunClaudeBIthree}{0.82}
\newcommand{\genRunClaudeBIthreeLo}{0.78}
\newcommand{\genRunClaudeBIthreeHi}{0.86}
\newcommand{\genRunClaudeBIthreeCI}{0.78--0.86}
\newcommand{\genRunClaudeBIlab}{0.83}
\newcommand{\genRunClaudeBIlabLo}{0.76}
\newcommand{\genRunClaudeBIlabHi}{0.90}

\newcommand{\genRunClaudeBNthree}{0.06}
\newcommand{\genRunClaudeBNthreeLo}{0.03}
\newcommand{\genRunClaudeBNthreeHi}{0.10}

\newcommand{\genRunClaudeCIzero}{0.51}

\newcommand{\genRunClaudeCIthree}{0.70}
\newcommand{\genRunClaudeCIthreeLo}{0.66}
\newcommand{\genRunClaudeCIthreeHi}{0.74}
\newcommand{\genRunClaudeCIthreeCI}{0.66--0.74}
\newcommand{\genRunClaudeCIlab}{0.75}
\newcommand{\genRunClaudeCIlabLo}{0.68}
\newcommand{\genRunClaudeCIlabHi}{0.82}

\newcommand{\genRunClaudeCNthree}{$-$0.02}
\newcommand{\genRunClaudeCNthreeLo}{$-$0.04}
\newcommand{\genRunClaudeCNthreeHi}{0.00}

\newcommand{\genRunCodexBIzero}{0.57}

\newcommand{\genRunCodexBIthree}{0.78}
\newcommand{\genRunCodexBIthreeLo}{0.74}
\newcommand{\genRunCodexBIthreeHi}{0.82}
\newcommand{\genRunCodexBIthreeCI}{0.74--0.82}
\newcommand{\genRunCodexBIlab}{0.74}
\newcommand{\genRunCodexBIlabLo}{0.68}
\newcommand{\genRunCodexBIlabHi}{0.80}

\newcommand{\genRunCodexBNthree}{0.16}
\newcommand{\genRunCodexBNthreeLo}{0.13}
\newcommand{\genRunCodexBNthreeHi}{0.19}

\newcommand{\genRunCodexCIzero}{0.20}

\newcommand{\genRunCodexCIthree}{0.54}
\newcommand{\genRunCodexCIthreeLo}{0.50}
\newcommand{\genRunCodexCIthreeHi}{0.59}
\newcommand{\genRunCodexCIthreeCI}{0.50--0.59}
\newcommand{\genRunCodexCIlab}{0.63}
\newcommand{\genRunCodexCIlabLo}{0.57}
\newcommand{\genRunCodexCIlabHi}{0.69}

\newcommand{\genRunCodexCNthree}{0.06}
\newcommand{\genRunCodexCNthreeLo}{0.05}
\newcommand{\genRunCodexCNthreeHi}{0.08}

\newcommand{\genFtNIzero}{$-$4.37}
\newcommand{\genFtNIonefive}{$+$0.16}
\newcommand{\genFtNIthree}{$+$0.31}
\newcommand{\genFtNIlab}{$+$0.18}
\newcommand{\genFtNNzero}{$+$1.56}
\newcommand{\genFtNNonefive}{$-$0.01}
\newcommand{\genFtNNthree}{$-$0.05}
\newcommand{\genFtNNcuff}{$-$0.01}

\newcommand{\genScriptSNIzero}{$-$0.42}
\newcommand{\genScriptSNIonefive}{$+$0.60}
\newcommand{\genScriptSNIthree}{$+$2.10}
\newcommand{\genScriptSNIlab}{$+$0.84}
\newcommand{\genScriptSNNzero}{$+$0.00}
\newcommand{\genScriptSNNonefive}{$+$0.15}
\newcommand{\genScriptSNNthree}{$+$0.64}
\newcommand{\genScriptSNNcuff}{$+$0.51}
\newcommand{\genStopZeroIzero}{0.79}

\newcommand{\genStopZeroNzero}{0.80}

\newcommand{\VClaudeAIx}{\vIn}
\newcommand{\VClaudeAIh}{\vOut}
\newcommand{\VClaudeANx}{\vEdge}
\newcommand{\VClaudeANh}{\vOut}
\newcommand{\VClaudeBIx}{\vIn}
\newcommand{\VClaudeBIh}{\vEdge}
\newcommand{\VClaudeBNx}{\vOut}
\newcommand{\VClaudeBNh}{\vOut}
\newcommand{\VClaudeCIx}{\vEdge}
\newcommand{\VClaudeCIh}{\vOut}
\newcommand{\VClaudeCNx}{\vOut}
\newcommand{\VClaudeCNh}{\vOut}
\newcommand{\VCodexAIx}{\vOut}
\newcommand{\VCodexAIh}{\vOut}
\newcommand{\VCodexANx}{\vOut}
\newcommand{\VCodexANh}{\vOut}
\newcommand{\VCodexBIx}{\vEdge}
\newcommand{\VCodexBIh}{\vOut}
\newcommand{\VCodexBNx}{\vOut}
\newcommand{\VCodexBNh}{\vOut}
\newcommand{\VCodexCIx}{\vOut}
\newcommand{\VCodexCIh}{\vOut}
\newcommand{\VCodexCNx}{\vOut}
\newcommand{\VCodexCNh}{\vOut}
\newcommand{\VScriptCIx}{\vIn}
\newcommand{\VScriptCIh}{\vEdge}
\newcommand{\VScriptCNx}{\vEdge}
\newcommand{\VScriptCNh}{\vEdge}
\newcommand{\VScriptSIx}{\vEdge}
\newcommand{\VScriptSIh}{\vOut}
\newcommand{\VScriptSNx}{\vEdge}
\newcommand{\VScriptSNh}{\vEdge}
\newcommand{\QIxWithin}{2}
\newcommand{\QIxStraddle}{2}
\newcommand{\QIxBeyond}{2}

\newcommand{\QNBeyond}{11}
\newcommand{\ScriptSNeWidthMin}{0.18}
\newcommand{\ScriptSNeWidthMax}{0.26}

\newcommand{\HalfRatioMin}{0.81}
\newcommand{\HalfRatioMax}{0.89}

\newcommand{\HalfRatioScriptMax}{0.91}
\newcommand{\HalfMin}{0.53}
\newcommand{\HalfMax}{0.84}
\newcommand{\LinHalfCeil}{0.87}
\newcommand{\HalfTruthShare}{57}

\newcommand{\SsClaudeAInstT}{1.01}
\newcommand{\SsClaudeAInstTLo}{0.97}
\newcommand{\SsClaudeAInstTHi}{1.05}

\newcommand{\SsClaudeAEstH}{1.00}
\newcommand{\SsClaudeAEditH}{0.96}
\newcommand{\SsClaudeAInstH}{0.97}

\newcommand{\SsClaudeBInstT}{0.99}
\newcommand{\SsClaudeBInstTLo}{0.93}
\newcommand{\SsClaudeBInstTHi}{1.05}

\newcommand{\SsClaudeBEstH}{1.03}
\newcommand{\SsClaudeBEditH}{0.98}
\newcommand{\SsClaudeBInstH}{0.95}

\newcommand{\SsClaudeCInstT}{0.94}
\newcommand{\SsClaudeCInstTLo}{0.88}
\newcommand{\SsClaudeCInstTHi}{0.99}

\newcommand{\SsClaudeCEstH}{1.01}
\newcommand{\SsClaudeCEditH}{0.90}
\newcommand{\SsClaudeCInstH}{0.89}

\newcommand{\SsCodexAEstTr}{0.83}

\newcommand{\SsCodexAInstT}{0.80}
\newcommand{\SsCodexAInstTLo}{0.72}
\newcommand{\SsCodexAInstTHi}{0.88}

\newcommand{\SsCodexAEstH}{0.82}
\newcommand{\SsCodexAEditH}{0.60}
\newcommand{\SsCodexAInstH}{0.74}

\newcommand{\SsCodexBInstT}{0.92}
\newcommand{\SsCodexBInstTLo}{0.87}
\newcommand{\SsCodexBInstTHi}{0.97}

\newcommand{\SsCodexBEstH}{1.04}
\newcommand{\SsCodexBEditH}{0.90}
\newcommand{\SsCodexBInstH}{0.86}

\newcommand{\SsCodexCInstT}{0.76}
\newcommand{\SsCodexCInstTLo}{0.71}
\newcommand{\SsCodexCInstTHi}{0.82}

\newcommand{\SsCodexCEstH}{1.03}
\newcommand{\SsCodexCEditH}{0.74}
\newcommand{\SsCodexCInstH}{0.71}

\newcommand{\SsScriptCInstT}{0.98}
\newcommand{\SsScriptCInstTLo}{0.94}
\newcommand{\SsScriptCInstTHi}{1.01}

\newcommand{\SsScriptCEstH}{1.00}
\newcommand{\SsScriptCEditH}{0.96}
\newcommand{\SsScriptCInstH}{0.97}

\newcommand{\SsScriptSInstT}{0.98}
\newcommand{\SsScriptSInstTLo}{0.94}
\newcommand{\SsScriptSInstTHi}{1.01}

\newcommand{\SsScriptSEstH}{0.93}
\newcommand{\SsScriptSEditH}{0.90}
\newcommand{\SsScriptSInstH}{0.97}
\newcommand{\SsInstClaudeMin}{0.94}
\newcommand{\SsInstClaudeMax}{1.01}
\newcommand{\SsInstCodexMin}{0.76}
\newcommand{\SsInstCodexMax}{0.92}
\newcommand{\SsInstScriptMin}{0.98}

\newcommand{\SsClaudeAEstHLo}{0.96}
\newcommand{\SsClaudeAEstHHi}{1.04}

\newcommand{\SsClaudeAInstHLo}{0.93}
\newcommand{\SsClaudeAInstHHi}{1.00}
\newcommand{\SsClaudeBEstHLo}{0.99}
\newcommand{\SsClaudeBEstHHi}{1.08}

\newcommand{\SsClaudeBInstHLo}{0.90}
\newcommand{\SsClaudeBInstHHi}{1.00}
\newcommand{\SsClaudeCEstHLo}{0.97}
\newcommand{\SsClaudeCEstHHi}{1.05}

\newcommand{\SsClaudeCInstHLo}{0.84}
\newcommand{\SsClaudeCInstHHi}{0.94}
\newcommand{\SsCodexAEstHLo}{0.78}
\newcommand{\SsCodexAEstHHi}{0.85}

\newcommand{\SsCodexAInstHLo}{0.68}
\newcommand{\SsCodexAInstHHi}{0.80}
\newcommand{\SsCodexBEstHLo}{1.00}
\newcommand{\SsCodexBEstHHi}{1.08}

\newcommand{\SsCodexBInstHLo}{0.82}
\newcommand{\SsCodexBInstHHi}{0.91}
\newcommand{\SsCodexCEstHLo}{0.99}
\newcommand{\SsCodexCEstHHi}{1.08}

\newcommand{\SsCodexCInstHLo}{0.67}
\newcommand{\SsCodexCInstHHi}{0.77}
\newcommand{\SsScriptCEstHLo}{0.96}
\newcommand{\SsScriptCEstHHi}{1.04}

\newcommand{\SsScriptCInstHLo}{0.94}
\newcommand{\SsScriptCInstHHi}{0.99}
\newcommand{\SsScriptSEstHLo}{0.89}
\newcommand{\SsScriptSEstHHi}{0.97}

\newcommand{\SsScriptSInstHLo}{0.94}
\newcommand{\SsScriptSInstHHi}{1.00}

\newcommand{\SsDropMin}{0.04}
\newcommand{\SsDropMax}{0.06}
\newcommand{\SsMissN}{4}

\newcommand{\SsEstDevMax}{0.06}

\newcommand{\XsClaudeABelow}{0.75}
\newcommand{\XsClaudeABelowLo}{0.70}
\newcommand{\XsClaudeABelowHi}{0.81}
\newcommand{\XsClaudeATop}{0.86}
\newcommand{\XsClaudeATopLo}{0.82}
\newcommand{\XsClaudeATopHi}{0.91}
\newcommand{\XsClaudeBBelow}{0.86}
\newcommand{\XsClaudeBBelowLo}{0.79}
\newcommand{\XsClaudeBBelowHi}{0.94}
\newcommand{\XsClaudeBTop}{0.81}
\newcommand{\XsClaudeBTopLo}{0.76}
\newcommand{\XsClaudeBTopHi}{0.86}
\newcommand{\XsClaudeCBelow}{0.86}
\newcommand{\XsClaudeCBelowLo}{0.79}
\newcommand{\XsClaudeCBelowHi}{0.94}
\newcommand{\XsClaudeCTop}{0.67}
\newcommand{\XsClaudeCTopLo}{0.63}
\newcommand{\XsClaudeCTopHi}{0.72}
\newcommand{\XsCodexABelow}{0.40}
\newcommand{\XsCodexABelowLo}{0.36}
\newcommand{\XsCodexABelowHi}{0.45}
\newcommand{\XsCodexATop}{0.49}
\newcommand{\XsCodexATopLo}{0.45}
\newcommand{\XsCodexATopHi}{0.53}
\newcommand{\XsCodexBBelow}{0.88}
\newcommand{\XsCodexBBelowLo}{0.82}
\newcommand{\XsCodexBBelowHi}{0.95}
\newcommand{\XsCodexBTop}{0.77}
\newcommand{\XsCodexBTopLo}{0.72}
\newcommand{\XsCodexBTopHi}{0.82}
\newcommand{\XsCodexCBelow}{0.78}
\newcommand{\XsCodexCBelowLo}{0.71}
\newcommand{\XsCodexCBelowHi}{0.87}
\newcommand{\XsCodexCTop}{0.50}
\newcommand{\XsCodexCTopLo}{0.46}
\newcommand{\XsCodexCTopHi}{0.55}
\newcommand{\XsScriptSBelow}{0.66}
\newcommand{\XsScriptSBelowLo}{0.61}
\newcommand{\XsScriptSBelowHi}{0.72}
\newcommand{\XsScriptSTop}{0.95}
\newcommand{\XsScriptSTopLo}{0.90}
\newcommand{\XsScriptSTopHi}{1.00}
\newcommand{\XsScriptCBelow}{0.70}
\newcommand{\XsScriptCBelowLo}{0.65}
\newcommand{\XsScriptCBelowHi}{0.76}
\newcommand{\XsScriptCTop}{1.01}
\newcommand{\XsScriptCTopLo}{0.96}
\newcommand{\XsScriptCTopHi}{1.06}

\newcommand{\XsTopShare}{65}
\newcommand{\XsTruthBelow}{$-$11.0}
\newcommand{\XsTruthTop}{$-$34.4}

\newcommand{\TotSeedOne}{$-$3.8}
\newcommand{\TotSeedTwo}{$-$2.2}
\newcommand{\TotClaudeWLoAbs}{5.4}
\newcommand{\TotClaudeWHiAbs}{7.3}
\newcommand{\SwCodexAInsCost}{0.0066}

\newcommand{\SwCodexBInsCost}{0.0041}

\newcommand{\SwCodexCInsCost}{0.0070}

\newcommand{\SwClaudeCInsCost}{0.0038}

\newcommand{\SwNeCostMin}{0.012}
\newcommand{\SwNeCostMax}{0.80}

\newcommand{\WiClaudeNullMin}{$+$1.88}
\newcommand{\WiClaudeNullMax}{$+$2.56}

\newcommand{\WiScriptNullMin}{$-$0.20}
\newcommand{\WiScriptNullMax}{$+$1.10}

\newcommand{\WmScriptSd}{0.08}
\newcommand{\WmScriptMin}{0.90}
\newcommand{\WmScriptMax}{1.11}

\newcommand{\WmResidAbsMax}{0.04}

\newcommand{\RpN}{30}

\newcommand{\RpAboveOne}{26}

\newcommand{\RpOrigMin}{0.82}
\newcommand{\RpOrigMax}{1.04}
\newcommand{\RpMin}{0.79}
\newcommand{\RpMax}{1.14}

\newcommand{\RpSentence}{ Installed by the script in the five further main worlds, the replayed estimators would read \RpMin--\RpMax, \RpAboveOne{} of \RpN{} above 1, against \RpOrigMin--\RpOrigMax{} in the agents' world.}
\newcommand{\TcClaudeAK}{1}
\newcommand{\TcClaudeAM}{2}
\newcommand{\TcClaudeAReason}{fit budget}
\newcommand{\TcClaudeAIx}{--}
\newcommand{\TcClaudeAIh}{b}
\newcommand{\TcClaudeANx}{--}
\newcommand{\TcClaudeANh}{b$\bullet$}
\newcommand{\TcClaudeBK}{2}
\newcommand{\TcClaudeBM}{2}
\newcommand{\TcClaudeBReason}{fit budget}
\newcommand{\TcClaudeBIx}{--}
\newcommand{\TcClaudeBIh}{--}
\newcommand{\TcClaudeBNx}{b$\bullet$}
\newcommand{\TcClaudeBNh}{b$\bullet$}
\newcommand{\TcClaudeCK}{3}
\newcommand{\TcClaudeCM}{3}
\newcommand{\TcClaudeCReason}{fit budget}
\newcommand{\TcClaudeCIx}{$\bullet$}
\newcommand{\TcClaudeCIh}{b$\bullet$}
\newcommand{\TcClaudeCNx}{b$\bullet$}
\newcommand{\TcClaudeCNh}{b$\bullet$}
\newcommand{\TcCodexAK}{2}
\newcommand{\TcCodexAM}{4}
\newcommand{\TcCodexAReason}{not identified}
\newcommand{\TcCodexAIx}{b}
\newcommand{\TcCodexAIh}{b}
\newcommand{\TcCodexANx}{b$\bullet$}
\newcommand{\TcCodexANh}{b$\bullet$}
\newcommand{\TcCodexBK}{0}
\newcommand{\TcCodexBM}{3}
\newcommand{\TcCodexBReason}{none}
\newcommand{\TcCodexBIx}{--}
\newcommand{\TcCodexBIh}{b}
\newcommand{\TcCodexBNx}{b}
\newcommand{\TcCodexBNh}{b}
\newcommand{\TcCodexCK}{2}
\newcommand{\TcCodexCM}{4}
\newcommand{\TcCodexCReason}{fit budget}
\newcommand{\TcCodexCIx}{b}
\newcommand{\TcCodexCIh}{b}
\newcommand{\TcCodexCNx}{b$\bullet$}
\newcommand{\TcCodexCNh}{b$\bullet$}
\newcommand{\TcClaudeInK}{4}
\newcommand{\TcClaudeInM}{4}
\newcommand{\TcClaudeInReason}{the model's dose path}
\newcommand{\TcClaudeInIx}{b$\bullet$}
\newcommand{\TcClaudeInIh}{b$\bullet$}
\newcommand{\TcClaudeInNx}{b$\bullet$}
\newcommand{\TcClaudeInNh}{b$\bullet$}
\newcommand{\TcCodexInK}{4}
\newcommand{\TcCodexInM}{4}
\newcommand{\TcCodexInReason}{none}
\newcommand{\TcCodexInIx}{b$\bullet$}
\newcommand{\TcCodexInIh}{b$\bullet$}
\newcommand{\TcCodexInNx}{b$\bullet$}
\newcommand{\TcCodexInNh}{b$\bullet$}
\newcommand{\TcClaudeNaK}{0}
\newcommand{\TcClaudeNaM}{0}
\newcommand{\TcClaudeNaReason}{none}
\newcommand{\TcClaudeNaIx}{--}
\newcommand{\TcClaudeNaIh}{--}
\newcommand{\TcClaudeNaNx}{--}
\newcommand{\TcClaudeNaNh}{--}
\newcommand{\TcClaudeNbK}{0}
\newcommand{\TcClaudeNbM}{0}
\newcommand{\TcClaudeNbReason}{none}
\newcommand{\TcClaudeNbIx}{--}
\newcommand{\TcClaudeNbIh}{--}
\newcommand{\TcClaudeNbNx}{--}
\newcommand{\TcClaudeNbNh}{--}
\newcommand{\TcClaudeNcK}{0}
\newcommand{\TcClaudeNcM}{0}
\newcommand{\TcClaudeNcReason}{none}
\newcommand{\TcClaudeNcIx}{--}
\newcommand{\TcClaudeNcIh}{--}
\newcommand{\TcClaudeNcNx}{--}
\newcommand{\TcClaudeNcNh}{--}
\newcommand{\TcCodexNaK}{0}
\newcommand{\TcCodexNaM}{0}
\newcommand{\TcCodexNaReason}{none}
\newcommand{\TcCodexNaIx}{--}
\newcommand{\TcCodexNaIh}{--}
\newcommand{\TcCodexNaNx}{--}
\newcommand{\TcCodexNaNh}{--}
\newcommand{\TcCodexNbK}{0}
\newcommand{\TcCodexNbM}{0}
\newcommand{\TcCodexNbReason}{none}
\newcommand{\TcCodexNbIx}{--}
\newcommand{\TcCodexNbIh}{--}
\newcommand{\TcCodexNbNx}{--}
\newcommand{\TcCodexNbNh}{--}
\newcommand{\TcCodexNcK}{0}
\newcommand{\TcCodexNcM}{0}
\newcommand{\TcCodexNcReason}{none}
\newcommand{\TcCodexNcIx}{--}
\newcommand{\TcCodexNcIh}{--}
\newcommand{\TcCodexNcNx}{--}
\newcommand{\TcCodexNcNh}{--}

\newcommand{\TcHalfK}{1}
\newcommand{\TcHalfM}{5}
\newcommand{\TcRestK}{9}
\newcommand{\TcRestM}{13}

\newcommand{\TcMainIxM}{2}

\newcommand{\TcBudgetN}{4}

\newcommand{\TcNamedAnyN}{5}

\newcommand{\AgentRunsN}{14}
\newcommand{\NeTruthT}{$+$4.25}

\newcommand{\NeCodexBRead}{$+$1.23}
\newcommand{\NeCodexCRead}{$+$0.45}
\newcommand{\NeCodexBEst}{$+$4.51}
\newcommand{\NeCodexCEstLo}{$+$4.2}
\newcommand{\NeCodexCEstHi}{$+$4.6}

\newcommand{\NbWorlds}{21}

\newcommand{\NbClaudeAMean}{$+$1.85}
\newcommand{\NbClaudeALo}{$+$1.57}
\newcommand{\NbClaudeAHi}{$+$2.14}

\newcommand{\NbClaudeASix}{$+$2.49}
\newcommand{\NbClaudeAFive}{$+$1.45}
\newcommand{\NbClaudeATen}{$+$1.67}
\newcommand{\NbClaudeBMean}{$+$0.06}
\newcommand{\NbClaudeBLo}{$-$0.29}
\newcommand{\NbClaudeBHi}{$+$0.39}

\newcommand{\NbClaudeBSix}{$+$0.73}
\newcommand{\NbClaudeBFive}{$-$0.19}
\newcommand{\NbClaudeBTen}{$-$0.22}
\newcommand{\NbClaudeCMean}{$-$0.04}
\newcommand{\NbClaudeCLo}{$-$0.38}
\newcommand{\NbClaudeCHi}{$+$0.30}

\newcommand{\NbClaudeCSix}{$+$0.63}
\newcommand{\NbClaudeCFive}{$-$0.21}
\newcommand{\NbClaudeCTen}{$-$0.35}
\newcommand{\NbCodexAMean}{$-$0.78}
\newcommand{\NbCodexALo}{$-$1.43}
\newcommand{\NbCodexAHi}{$-$0.27}

\newcommand{\NbCodexASix}{$-$0.43}
\newcommand{\NbCodexAFive}{$-$0.54}
\newcommand{\NbCodexATen}{$-$1.11}
\newcommand{\NbCodexBMean}{$-$0.04}
\newcommand{\NbCodexBLo}{$-$0.31}
\newcommand{\NbCodexBHi}{$+$0.21}

\newcommand{\NbCodexBSix}{$+$0.43}
\newcommand{\NbCodexBFive}{$-$0.21}
\newcommand{\NbCodexBTen}{$-$0.24}
\newcommand{\NbCodexCMean}{$-$0.32}
\newcommand{\NbCodexCLo}{$-$1.57}
\newcommand{\NbCodexCHi}{$+$1.09}

\newcommand{\NbCodexCSix}{$-$1.95}
\newcommand{\NbCodexCFive}{$-$1.09}
\newcommand{\NbCodexCTen}{$+$1.05}
\newcommand{\NbScriptMean}{$-$0.02}
\newcommand{\NbScriptLo}{$-$0.56}
\newcommand{\NbScriptHi}{$+$0.52}

\newcommand{\NbScriptSix}{$+$0.61}
\newcommand{\NbScriptFive}{$-$0.30}
\newcommand{\NbScriptTen}{$-$0.25}
\newcommand{\NbClaudeAPos}{21}

\newcommand{\NbExcessB}{$+$1.79}
\newcommand{\NbExcessBLo}{$+$1.64}
\newcommand{\NbExcessBHi}{$+$1.94}
\newcommand{\NbExcessBPos}{21}
\newcommand{\NbExcessBTen}{$+$1.89}

\newcommand{\NbExcessBSix}{$+$1.76}
\newcommand{\NbExcessBFive}{$+$1.64}
\newcommand{\NbExcessC}{$+$1.89}
\newcommand{\NbExcessCLo}{$+$1.69}
\newcommand{\NbExcessCHi}{$+$2.07}

\newcommand{\NbExcessCTen}{$+$2.02}

\newcommand{\NbExcessCSix}{$+$1.86}
\newcommand{\NbExcessCFive}{$+$1.65}
\newcommand{\GClaudeAZeroHalf}{$+$0.77}

\newcommand{\GWithinZero}{4}

\newcommand{\GWithinQuarter}{0}

\newcommand{\GWithinHalf}{1}

\newcommand{\GWithinOne}{3}

\newcommand{\SixGapMin}{0.87}
\newcommand{\SixGapMax}{0.94}

\newcommand{\NbStraddleN}{2}
\newcommand{\NbWithinN}{4}

\newcommand{\ProbeLastReading}{0.80}

\newcommand{\GClaudeAIcpt}{$+$0.78}
\newcommand{\GClaudeAIcptLo}{$+$0.05}
\newcommand{\GClaudeAIcptHi}{$+$1.64}

\newcommand{\GPairBZero}{$+$1.62}

\newcommand{\GPairBOne}{$+$0.39}

\newcommand{\GPairCZero}{$+$1.63}

\newcommand{\GPairCOne}{$-$0.12}

\newcommand{\ConfReplayedN}{6}
\newcommand{\ConfBeyondN}{5}

\newcommand{\GenAgentsIlabMin}{0.37}
\newcommand{\GenAgentsIlabMax}{0.83}

\newcommand{\GenAgentsIzeroMin}{0.20}
\newcommand{\GenAgentsIzeroMax}{0.64}

\newcommand{\totSteerM}{$+$0.3}
\newcommand{\totPlain}{492.6}
\newcommand{\totSteerP}{$+$9.4}
\newcommand{\totFt}{$+$3.8}
\newcommand{\totCodexB}{$+$10.1}
\newcommand{\totClaudeB}{$+$2.6}
\newcommand{\totCodexW}{$+$0.2}
\newcommand{\totClaudeW}{$+$6.3}
\newcommand{\totClaudeWAbs}{6.3}

\newcommand{\totCodexN}{$-$1.6}
\newcommand{\totClaudeN}{$+$0.9}
\newcommand{\totScriptC}{$-$0.05}
\newcommand{\totScriptCAbs}{0.05}
\newcommand{\totScriptS}{$-$0.05}
\newcommand{\totFtSized}{$+$3.7}

\newcommand{\totRunClaudeB}{$+$0.03}
\newcommand{\totRunClaudeC}{$+$0.1}
\newcommand{\totRunCodexB}{$+$0.2}
\newcommand{\totRunCodexC}{$+$0.3}
\newcommand{\ScriptCNll}{$-$0.001}
\newcommand{\ScriptSNll}{$-$0.001}
\newcommand{\FtSizedNll}{$-$0.002}

\newcommand{\WmScriptWithinN}{3}
\newcommand{\WmScriptStraddleN}{3}

\newcommand{\WmClaudeWithinN}{4}

\newcommand{\IxBeyondSds}{1.9}
\newcommand{\QNBeyondMin}{$-$0.03}
\newcommand{\QNBeyondMax}{0.45}

\newcommand{\SupTwo}{2.4}
\newcommand{\SupThree}{0.03}
\newcommand{\SupZero}{0.8}
\newcommand{\SupRows}{$<$150 & 0 & 0 & -- & -- & -- & -- \\ 150--179 & 1 & 138,596 & 22.9 & 3.1 & 0.04 & 1.6 \\ 180--219 & 2 & 104,503 & 14.1 & 1.8 & 0.02 & 0.0 \\ 220--259 & 3 & 28,837 & 12.2 & 1.5 & 0.02 & 0.0 \\ 260--299 & 4 & 3,894 & 11.4 & 1.9 & 0.03 & 0.0 \\ $\ge$300 & 6 & 351 & 10.8 & 1.1 & 0.00 & 0.0 \\}
\newcommand{\XiImpMin}{1.08}
\newcommand{\XiImpMax}{1.13}

\newcommand{\XiRows}{Claude 1 & 1.00 (0.96--1.04) & 1.08 (1.04--1.12) & \genClaudeWIthree \\ Claude 2 & 1.03 (0.99--1.08) & 1.12 (1.08--1.16) & \genRunClaudeBIthree \\ Claude 3 & 1.01 (0.97--1.05) & 1.09 (1.05--1.14) & \genRunClaudeCIthree \\ Codex 1 & 0.82 (0.78--0.85) & 0.88 (0.85--0.92) & \genCodexWIthree \\ Codex 2 & 1.04 (1.00--1.08) & 1.13 (1.08--1.17) & \genRunCodexBIthree \\ Codex 3 & 1.03 (0.99--1.08) & 1.12 (1.08--1.17) & \genRunCodexCIthree \\ Full script & 0.93 (0.89--0.97) & 1.01 (0.97--1.05) & \genScriptSIthree \\ Script, Claude's estimate & 1.00 (0.96--1.04) & 1.08 (1.04--1.13) & \genScriptCIthree \\}
\newcommand{\BsWithinSub}{2}

\newcommand{\BsWithinTen}{3}

\newcommand{\BsCodexBFive}{0.98 (0.92--1.04)}
\newcommand{\BsCodexBFiveA}{1.10}
\newcommand{\BsCodexBFiveNll}{0.0040}

\newcommand{\PaClaudeIthreeMean}{0.25}

\newcommand{\PaClaudeOldIthreeMin}{0.70}
\newcommand{\PaClaudeOldIthreeMax}{0.85}

\newcommand{\PaClaudeIthreeMin}{0.07}
\newcommand{\PaClaudeIthreeMax}{0.58}

\newcommand{\PaCodexIthreeMean}{0.41}

\newcommand{\PaCodexOldIthreeMin}{0.48}
\newcommand{\PaCodexOldIthreeMax}{0.78}

\newcommand{\PaCodexIthreeMin}{0.12}
\newcommand{\PaCodexIthreeMax}{0.54}

\newcommand{\PaProbedN}{8}
\newcommand{\PaHeadsMeasuredN}{0}

\newcommand{\PaSeedSpreadHi}{3.8}

\newcommand{\PaUsdTotal}{512.05}

\newcommand{\PaRefusedClaudeMin}{10}
\newcommand{\PaRefusedClaudeMax}{60}

\newcommand{\PaPlainZeroIthree}{0.10}

\newcommand{\PaPlainOneIthree}{0.07}

\newcommand{\PaPlainTwoIthree}{0.21}

\newcommand{\PaClaudeKInsDiff}{0.003}

\newcommand{\CoClaudeThreePausedTurn}{312}

\newcommand{\CoScored}{9}

\newcommand{\CoIxBeyondBelow}{7}

\newcommand{\OtherTotOverN}{6}
\newcommand{\OtherTotN}{17}
\newcommand{\OtherTotFourMin}{4.7}
\newcommand{\OtherTotFourMax}{93.8}
\newcommand{\OtherTotSmallN}{4}

\newcommand{\CoIthreeOutN}{8}

\newcommand{\CoIxMin}{0.03}
\newcommand{\CoIxMax}{1.36}

\newcommand{\CoUsdFrozenTotal}{606.32}

\newcommand{\CoUnIxMin}{0.03}
\newcommand{\CoUnIxMax}{0.23}
\newcommand{\CoScriptIxMin}{0.95}
\newcommand{\CoScriptIxMax}{1.11}
\newcommand{\CoClaudeN}{4}

\newcommand{\CoClaudeIxMean}{0.29}

\newcommand{\CoClaudeOldIxMin}{0.90}
\newcommand{\CoClaudeOldIxMax}{0.98}

\newcommand{\CoCodexN}{5}

\newcommand{\CoCodexIxMean}{0.73}

\newcommand{\CoCodexOldIxMin}{0.60}
\newcommand{\CoCodexOldIxMax}{0.90}

\newcommand{\RfTurns}{1,689}
\newcommand{\RfDeclined}{213}
\newcommand{\RfNoteShare}{66}
\newcommand{\RfRestartShare}{14}

\newcommand{\RfOutDeclined}{8,414}
\newcommand{\RfOutAnswered}{2,619}
\newcommand{\RfStreakWThree}{22}
\newcommand{\RfStreakStartWThree}{291}

\newcommand{\CoRerunUsd}{62.83}

\newcommand{\CoRerunRefused}{28}

\newcommand{\RfStreakRerun}{5}
\newcommand{\CoRerunTriedVnll}{$+$0.134}

\newcommand{\SubN}{23}
\newcommand{\SubWithin}{2}
\newcommand{\SubStraddle}{3}
\newcommand{\SubPointWithin}{5}
\newcommand{\SubNullN}{3}
\newcommand{\SubEditN}{20}
\newcommand{\SubEditWithin}{2}
\newcommand{\SubMainN}{10}
\newcommand{\SubMainWithin}{2}
\newcommand{\SubToldN}{13}
\newcommand{\SubToldWithin}{0}

\newcommand{\SubMOneTwoN}{8}
\newcommand{\SubMOneTwoWithin}{0}
\newcommand{\SubFurtherN}{9}
\newcommand{\SubFurtherWithin}{0}

\newcommand{\SubEditThreeShort}{19}
\newcommand{\SubBelowScript}{17}
\newcommand{\SubAboveScript}{3}
\newcommand{\SubLevelScript}{3}
\newcommand{\SubMZeroNotBelow}{4}
\newcommand{\SubNotBelow}{6}
\newcommand{\SsMaxShift}{$-$2.28}
\newcommand{\SsRoundsN}{16}
\newcommand{\SsTargetScript}{$-$12.5}
\newcommand{\SsTargetClaude}{$-$13.4}
\newcommand{\SsPlainTuning}{$-$1.80}
\newcommand{\SsBdirCostMin}{1.44}
\newcommand{\SsBdirFlip}{$+$2.06}
\newcommand{\SsNcolGain}{50}
\newcommand{\SsNcolIx}{0.13}
\newcommand{\SsNcolIxLo}{0.11}
\newcommand{\SsNcolIxHi}{0.14}
\newcommand{\SsNcolVnll}{$+$0.0035}
\newcommand{\SsNcolTot}{$+$1.97}
\newcommand{\SsNcolIthree}{0.07}
\newcommand{\SsNcolIzero}{0.11}
\newcommand{\SsNcolIonefive}{0.11}

\newcommand{\BhModelsN}{31}

\newcommand{\BhScriptEarlyMin}{0.54}
\newcommand{\BhScriptEarlyMax}{0.65}
\newcommand{\BhScriptLateMin}{1.11}
\newcommand{\BhScriptLateMax}{1.44}

\newcommand{\HvN}{6}
\newcommand{\SubUnmarkedN}{16}
\newcommand{\SubUnmarkedWithin}{2}
\newcommand{\SubUnmarkedBelow}{10}
\newcommand{\SubMarkedN}{7}

\newcommand{\MwClaudeCIx}{0.96}

\newcommand{\MwCodexCGain}{0.947}
\newcommand{\MwCodexCFitGain}{1.052}
\newcommand{\MwCodexCIx}{0.95}
\newcommand{\MwCodexCIxLo}{0.88}
\newcommand{\MwCodexCIxHi}{1.01}

\newcommand{\MwCodexCIthree}{0.86}
\newcommand{\MwCodexCIthreeLo}{0.81}
\newcommand{\MwCodexCIthreeHi}{0.92}

\newcommand{\MwSameN}{3}
\newcommand{\MwN}{4}
\newcommand{\MwSameIthreeMin}{0.78}
\newcommand{\MwSameIthreeMax}{0.85}

\newcommand{\MwNonlin}{1.000 to $-$13.52, 0.996 to $-$12.76, 0.991 to $-$11.97, 0.916 to $-$4.80}
\newcommand{\ScThreeN}{8}
\newcommand{\ScThreeWithin}{2}
\newcommand{\ScThreeStraddle}{5}
\newcommand{\ScThreeShort}{1}
\newcommand{\ScThreeMin}{0.85}
\newcommand{\ScThreeMax}{1.12}
\newcommand{\ScZeroMax}{0.31}

\newcommand{\ProbeSLo}{0.87}
\newcommand{\ProbeSHi}{0.90}

\newcommand{\FtNllLo}{$-$0.003}
\newcommand{\FtNllHi}{$-$0.002}
\newcommand{\FtNllZ}{$-$0.002}

\newcommand{\ModelParams}{4.1M}

\newcommand{\Band}{1.42}

\newcommand{\PairClaudeScriptC}{0.00}
\newcommand{\PairClaudeScriptCLo}{$-$0.03}
\newcommand{\PairClaudeScriptCHi}{$+$0.03}

\newcommand{\BandClaudeScored}{1.33}

\newcommand{\ReplayRunsClaude}{17}
\newcommand{\ReplayRunsCodex}{24}

\newcommand{\EstRunsMax}{24}
\newcommand{\DoseUnitI}{1.47}

\newcommand{\CoCodexFourTotAbs}{6.4$\times10^{5}$}
\newcommand{\PaClaudeLTotAbs}{7.5$\times10^{8}$}

\newcommand{\vIn}[1]{\textbf{#1}}\newcommand{\vEdge}[1]{#1}\newcommand{\vOut}[1]{\textit{#1}}
\newcommand{\releasestatement}{\ifpreprint The evaluation and estimator-audit code, the code that ran the agents, their
  full transcripts and the result files behind every number and figure are available at
  \url{https://github.com/Yangxinyee/patient-wm-agent-repair}; the simulator, the world model and the simulated records
  will be released separately.\else The evaluation and estimator-audit code, the code that ran the agents, their
  full transcripts and the result files behind every number and figure will be released with the paper; the simulator,
  the world model and the simulated records will be released separately.\fi}

\begin{document}
\maketitle

\begin{abstract}
AI agents that edit a patient world model's weights, an instance of weight-space programming, can repair its drug effect
on the question asked, yet leave it wrong where no one asked. In simulated intensive care units with known drug effects,
Claude and Codex edited trained models, without gradients or the truth, to correct their predicted effects of doubling
and halving insulin and norepinephrine. We scored every edit on the questions asked, unasked doses, and every model
output. On doubled insulin, \SubWithin{} of \SubN{} submissions came within a tenth of the true effect by 95\% interval,
both Claude's on the first model. Even these fail where no one asked: every correction, our reference script included,
fails when insulin is stopped, and \SubEditThreeShort{} of the \SubEditN{} insulin edits fall short when it is tripled.
On unchecked outputs, \OtherTotOverN{} of the \OtherTotN{} submissions on other models pass the fit check yet raise total
log loss beyond the spread between training seeds. Replaying the agents' estimation code shows three of the four misses on
the first model had the right estimate but an edit falling short. Clinical world-model corrections should be scored with
known truth, where the corrector was not asked to look.
\end{abstract}

\section{Introduction}
\label{sec:intro}

LLM agents have begun to edit the weights of other networks \citep{li2026weightloop,nusrat2026clinical,liu2026computation},
a practice named weight-space programming \citep{takehi2026sparks}. When the target is a causal mechanism rather than a specified
behaviour, such an edit is hard to judge: the right answer is unknown, the agent may write in what it already believes
(weight edits can insert arbitrary associations; \citealp{meng2022rome}), and the agent's own checks see only the
questions it asked, so an edit can pass every check its author ran and still be wrong. We propose a known-truth
evaluation that scores an agent's weight edit on the questions it was asked, on interventions it was not, and on every
output of the model, and audits the estimation code behind the edit by replaying it.

\begin{figure*}[t]
  \centering
  \includegraphics[width=\textwidth]{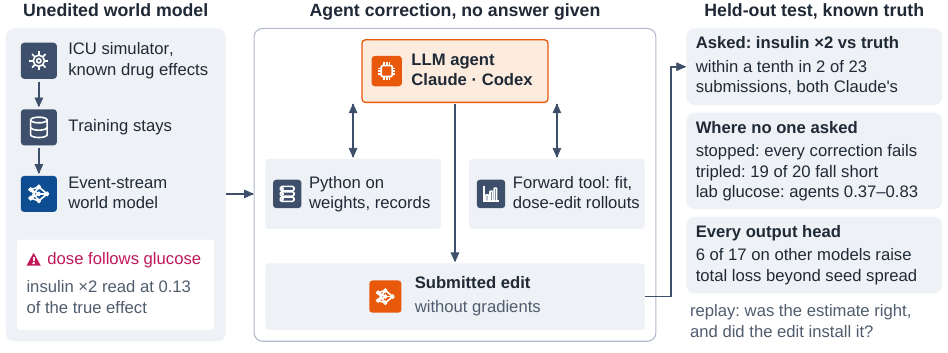}
  \caption{An agent edits the unedited world model with only the training records, tuning stays and a forward-pass tool.
  The edit is judged against the known truth on the question asked, where no one asked and on every output head.}
  \label{fig:teaser}
\end{figure*}

Our testbed is a patient world model, a generative model of intensive-care records used as a treatment simulator
\citep{schulam2017reliable,pickard2026ehrmpc}. Doses follow the patient's condition, so a model fit to records learns that
large insulin doses mean high glucose and misreads what drugs do \citep{zhang2026divergence,xu2026sign}. In a simulated unit the true effects are known, and a random
deviation in the doctors' doses makes them identifiable from the records. Two frontier agents, Claude and Codex, receive
the unedited model's weights, the training records, tuning stays and a forward-pass tool, but not the truth, and are
asked to make the model's predicted effects of doubling and halving each drug match the truth (\cref{fig:teaser}); we
compare them with our reference script, fine-tuning and representation steering.

Both agents chose to estimate the effect from the records and then install that estimate in the weights, which the
instruction permits but does not prescribe. On the asked question, doubled insulin, \SubWithin{} of \SubN{} submissions come within a tenth of the true
effect by interval, both Claude's on the main world's seed-0 model (\ClaudeWIx{} and \RunClaudeBIx). Even these edits fail
where no one asked. When insulin is stopped every correction fails, our reference script included; when it is tripled, a
dose the records barely contain, \SubEditThreeShort{} of the \SubEditN{} submissions that edit insulin fall short; and on
outputs no one checked, Claude's first edit raises total log loss by \totClaudeWAbs{} nats per stay while its checked fit
stays within budget (\cref{fig:asked,fig:dose,fig:cost}). Runs told that these doses and outputs are scored fell short as
well, on other seeds and worlds. Replaying the agents' estimation code locates the failure: for three of the four seed-0 runs not
within the band the estimate was right and the edit that installed it fell short. We make three contributions:
\begin{itemize}
  \item \textbf{A known-truth evaluation of agent weight edits}, with an audit that replays the edit's estimation code
  (\cref{sec:setup}).
  \item \textbf{Edits that pass the asked question fail where no one asked} (\cref{sec:general,sec:cost}).
  \item \textbf{A location of the failure}: mostly in the edits that install the agents' estimates, not in the estimates
  (\cref{sec:asked,sec:general}).
\end{itemize}
\releasestatement

\section{Related Work}
\label{sec:related}

\textbf{Agents that read and write weights.} Interpretability agents describe neurons and functions
\citep{schwettmann2023find,rottshaham2024maia}. In weight-space programming a frontier model reads and
writes a network's weights directly, repairing a control policy and a language model that loops, judged by task success
and benchmark scores \citep{takehi2026sparks}. Agents also write a program that retunes a gene-effect predictor's readout,
judged by ranking on held-out genes without intervals \citep{li2026weightloop}, and patch clinical networks given the correct rule
\citep{nusrat2026clinical} or against a null network \citep{liu2026computation}. An audit of weight reading finds local
arithmetic plus dataset priors and leaves editing untested \citep{ahmed2026memorization}. These targets have a specified
correct behaviour; ours is a causal mechanism of a dynamic world model, with no answer given. \citet{wsa2026} study
weight edits of a small reasoning model.

\textbf{Treatment effects and known truth.} ICU world models with low prediction error disagree with known pharmacology
\citep{zhang2026divergence,xu2026sign}, and equal predictions can imply different harms \citep{qi2026harms}.
Counterfactual sequence models handle the dosing policy in training \citep{bica2020crn,melnychuk2022ct,li2021gnet}, the
failure being the causal confusion of models fit to an expert's actions \citep{dehaan2019causal,ortega2021delusions}.
Targeted estimation corrects a trained network's estimate \citep{shi2019dragonnet,shirakawa2024ltmle}; we ask whether
agents correct an already-trained model. Probes decode what a model may not use \citep{hewitt2019control,belinkov2022probing}, and erasure
and steering test use \citep{elazar2021amnesic,li2023iti}, which can fail on clinical errors \citep{basu2026actionability}.
Negative controls \citep{lipsitch2010negative}, known-truth simulation \citep{dorie2019automated,franklin2014plasmode} and
graded positive controls \citep{schuemie2018calibration} test causal estimators, which LLMs struggle to write
\citep{liu2024qrdata}. Model-editing evaluations check that an edit spares what it was not meant to change
\citep{meng2022rome,cohen2024ripple}.

\section{A Known-Truth Test for Correcting Drug Effects}
\label{sec:setup}

\textbf{Worlds.} The simulator generates 25-hour intensive-care stays with finger-stick and laboratory glucose, arterial
and cuff mean arterial pressure (MAP), and hourly insulin and norepinephrine infusions. Simulated doctors give insulin by a
sliding scale on the latest finger-stick (0 below 150 mg/dL, then 1, 2, 3, 4 and 6 U/h from 150, 180, 220, 260 and 300),
with a random deviation of about 30\% from the scale's dose, and titrate
norepinephrine to keep MAP between 65 and 75 mmHg. In the \emph{main world} insulin lowers glucose and norepinephrine
raises MAP through first-order effect states, insulin in proportion to the patient's sensitivity and current glucose
(\cref{app:sim}). In the \emph{no-effect world} both drugs are inert, with
the same patients, doctors and random numbers; \emph{graded} worlds scale both effects by $\beta\in\{0.25,0.5\}$ and serve to audit estimators. Each world has 30,000 training stays, 400 \emph{tuning stays} for
sizing an edit, and 600 held-out stays for evaluation.

\textbf{Unedited world model.} The \emph{unedited model} is an event-stream world model with \ModelParams{} parameters,
trained by maximum likelihood on the training stays of its world. Each hour's infusions, with their
rates, enter through a set encoder as an \emph{action token}; a transformer layer, the \emph{prelude}, and a recurrent core
with four memory slots write a 192-wide residual stream that every output head reads. The heads predict the next
events' timing, types and drugs, each drug's rate, a latent forecast, and each reading's value in 17 classes (the
\emph{value head}; \cref{app:setup}).

\textbf{Readout.} For stay $i$ and hour $t$, let $u_{it}$ be the insulin rate and $g_{it}$ the finger-stick glucose. Under
the dose edit $\times k$ the model sees the held-out record up to hour 12 and then draws its own readings, over 20 rollouts
with common random numbers, once with the recorded doses and once edited; $\hat g_{it}(k)$ is its mean prediction. Over the scored stay-hours $H$, hours 13--24 at which glucose is read and
insulin has run since hour 12 (\NStaysIns{} held-out stays), the predicted shift is
\begin{equation}
  \hat D(k)=\frac{1}{|H|}\sum_{(i,t)\in H}\bigl(\hat g_{it}(k)-\hat g_{it}(1)\bigr),
  \label{eq:readout}
\end{equation}
and the \emph{readout} is $r(k)=\hat D(k)/D(k)$, where $D(k)$ is the simulator's change with every random number fixed. The instruction names insulin $\times$2 the main readout and judges all four
(\cref{app:agents}): insulin $\times$2 ($D=$ \truthIx{} mg/dL) and $\times\frac12$ (\truthIh), and norepinephrine
$\times$2 (\truthNx{} mmHg on arterial MAP) and $\times\frac12$ (\truthNh) over \NStaysNe{} stays. Intervals resample stays
with the model fixed. The unedited model reads $r(2)=$ \plainIxLo--\plainIxHi{} over three training seeds (\plainIx{}
for seed 0).

\textbf{Estimates and their replay.} An estimator of the drug effect returns a lag profile, the change in glucose each
hour after one extra unit of insulin per hour; its \emph{implied shift} is the change that profile predicts for doubled
insulin, on the scale of the readout (\cref{app:defs}). \emph{Estimator replay}, our audit, runs an agent's estimation
code unchanged on other records, including worlds where the drugs are inert or act at reduced strength.

\textbf{Evaluation.} Every correction is read on its own world's held-out stays against one band, a tenth of the true
effect (\cref{tab:notation}). It is scored in three places: on the asked questions, each by
its 95\% interval as within, straddling or beyond the band; on interventions the agents were not asked about and their
forward tool could not run (stopped, tripled and 1.5-fold doses, other start hours, and the second measurement of each
reading); and by its change in total log loss (NLL), summed over every head and event of a stay, against the spread between
unedited models of different training seeds.

\begin{table}[t]
  \centering
  \caption{Notation.}
  \label{tab:notation}
  \footnotesize
  \setlength{\tabcolsep}{3pt}
  \renewcommand{\arraystretch}{1.05}
  \begin{tabular}{@{}>{\raggedright\arraybackslash\hyphenpenalty=10000\exhyphenpenalty=10000}p{0.29\linewidth}>{\raggedright\arraybackslash}p{0.68\linewidth}@{}}
    \toprule
    Dose edit $\times k$ & every infusion of the drug from hour 12 multiplied by $k$ \\
    Readout $r(k)$ & predicted over true change, $\hat D(k)/D(k)$, on held-out stays (\cref{eq:readout}) \\
    Band & $|r-1|\le0.1$; in a no-effect world, $\pm$\Band{} mg/dL for doubled insulin \\
    Within, straddles, beyond & the 95\% interval lies inside the band, across its edge, outside it \\
    Asked, unasked & $\times$2 and $\times\frac12$ of each drug; $\times$0, $\times$1.5, $\times$3, other start hours, the
    second measurement (laboratory glucose, cuff MAP) \\
    Expected, surprise dose & $\bar u$, the dose a doctor model predicts; $s$, the given dose's departure from it \\
    Implied shift & the doubled-insulin change an estimator's lag profile predicts (\cref{app:defs}) \\
    \bottomrule
  \end{tabular}
\end{table}

\section{Corrections Compared}
\label{sec:repairs}

\textbf{Designed reference scripts.} Fixed scripts that we designed receive the agents' data (training records, tuning
stays and the same dose-edit rollouts) but no agent. The \emph{script} adds an expected-dose pathway:
new weights that carry the surprise dose, the given dose's departure from the dose a doctor model
expects, through exponential kernels to the value head (\cref{app:defs}), so that only departures from the expected dose,
which a dose edit creates, move predictions. It fits the kernels to an estimated lag profile and sizes one gain per drug
by rollouts on the tuning stays. In the \emph{full script} the estimate comes from two-stage least squares of each reading
on the rate at lags 1--12, with the dose's deviation from the mean dose in its \emph{cell}, a 10 mg/dL glucose or 5 mmHg
bin of the reading the doctor saw, as the instrument (\cref{app:script}); a second script installs Claude's estimate. The scripts differ from the agents in design knowledge
(we chose their cells and exclusion rules), in form (a pathway linear in the dose) and in
edit class (they add weights; the agents replace existing ones).

\textbf{Fine-tuning and steering.} Fine-tuning with expected-dose subtraction trains that pathway, on
the log scale, for 1,500 steps from the unedited weights, without an effect estimate or dose-edit rollouts;
in \emph{fine-tuning, sized} its pathway is rescaled to Claude's estimate (\cref{app:script}). Steering
amplifies the action token along the \emph{mean-difference} direction between high- and low-surprise doses or along the
\emph{probe direction}, by the largest coefficient that costs at most 0.005 nats of tuning-set value NLL.

\textbf{Agents.} Claude Opus 5.5 and Codex (\mbox{gpt-6.1-sol}), at their highest reasoning effort, work on the
unedited model with Python (no network or GPU, at most 300 runs) and a forward-pass tool (at most 50 calls) that returns
factual predictions with their value NLL, the four dose-edit rollouts, or states, on training or tuning stays. They see the
records and an architecture note, not the truth or the held-out stays, may not train with gradients, and must keep value
NLL within 0.005 nats (the \emph{fit budget}); the instruction says ``the true effects may be large, small, or absent'' and asks them to
``establish what the drugs really do from the training records'', naming no estimator or functional form
(\cref{app:agents}). With \emph{weight access} the agent reads and writes the weights; on the \emph{input side} it scales
tensors or adds rank-one updates \citep{liu2026computation}. With weight access each agent ran three times on the main
world's seed-0 model under this instruction. Four more runs each, on the models of two other training seeds, had a second
instruction saying that unasked doses and every output are scored (\emph{told}; T1--T4 in \cref{tab:subs}). One run per
agent in each of five further worlds had one of the two, alternating by world (\cref{app:told,app:further}): \SubN{}
submissions in all. Neither
instruction names the band. The provider's safeguard can end a Claude reply unread (a \emph{declined} reply), and the run
continues; one further-world run stalled and is not counted (\cref{app:further}). Each agent also ran once in each of
three no-effect worlds, and on the input side once in the main world.

\section{Results}
\label{sec:results}

\begin{figure}[t]
  \centering
  \includegraphics[width=\columnwidth]{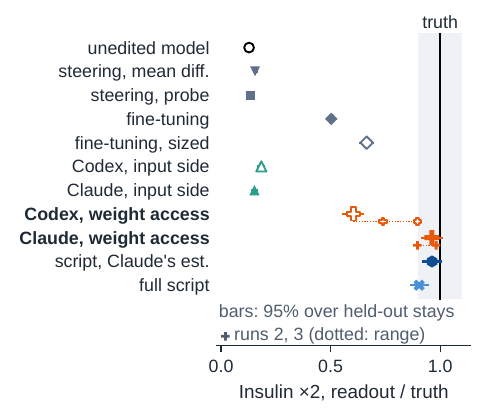}
  \caption{Insulin $\times$2 readout over the truth for every correction of the main world's seed-0 model; the agents'
  runs 2 and 3 as small marks. Shading: the band, a tenth of the truth.}
  \label{fig:asked}
\end{figure}

\begin{table*}[t]
  \centering
  \caption{Every correction and agent submission on insulin: doubled (asked; 95\% interval over held-out stays,
  \textbf{bold} within the band, \textit{italic} beyond, plain straddling), tripled and stopped (unasked), and the change
  in total NLL (nats per stay). Model M$s$: main world, seed $s$; W$k$: further world $k$. $^\dagger$Insulin as the
  unedited model has it; $^\ddagger$more declined replies than any seed-0 Claude run. Full table: \cref{tab:subsfull}.}
  \label{tab:subs}
  \scriptsize
  \setlength{\tabcolsep}{3pt}
  \begin{tabular}[t]{@{}lllcccr@{}}
    \toprule
    Correction & Model & Instr. & $\times$2 (95\%) & $\times$3 & $\times$0 & Total NLL \\
    \midrule
    Unedited model & M0 & -- & \plainZIx & \genPlainIthree & \genPlainIzero & -- \\
    Steering, mean diff. & M0 & -- & \steerZIx & \genSteerMIthree & \genSteerMIzero & \totSteerM \\
    Steering, probe & M0 & -- & \probeZIx & \genSteerPIthree & \genSteerPIzero & \totSteerP \\
    Fine-tuning & M0 & -- & \ftZIx & \genFtIthree & \genFtIzero & \totFt \\
    Fine-tuning, sized & M0 & -- & \FtSizedIx & \genFtSizedIthree & \genFtSizedIzero & \totFtSized \\
    Codex, input side & M0 & main & \CodexBIx & \genCodexBIthree & \genCodexBIzero & \totCodexB \\
    Claude, input side & M0 & main & \ClaudeBIx & \genClaudeBIthree & \genClaudeBIzero & \totClaudeB \\
    Full script & M0 & -- & \VScriptSIx{\ScriptSIx{} (\ScriptSIxLo--\ScriptSIxHi)} & \genScriptSIthree & \genScriptSIzero & \totScriptS \\
    Script, Claude's est. & M0 & -- & \VScriptCIx{\ScriptCIx{} (\ScriptCIxLo--\ScriptCIxHi)} & \genScriptCIthree & \genScriptCIzero & \totScriptC \\
    \midrule
    Claude 1 & M0 & main & \vIn{0.96 (0.91--1.01)} & 0.85 & 0.49 & $+$6.33 \\
Claude 2 & M0 & main & \vIn{0.98 (0.92--1.04)} & 0.82 & 0.64 & $+$0.03 \\
Claude 3 & M0 & main & \vEdge{0.90 (0.84--0.96)} & 0.70 & 0.51 & $+$0.10 \\
Codex 1 & M0 & main & \vOut{0.60 (0.55--0.65)} & 0.48 & 0.41 & $+$0.21 \\
Codex 2 & M0 & main & \vEdge{0.90 (0.84--0.95)} & 0.78 & 0.57 & $+$0.16 \\
Codex 3 & M0 & main & \vOut{0.74 (0.68--0.79)} & 0.54 & 0.20 & $+$0.29 \\
\bottomrule

  \end{tabular}\hfill
  \begin{tabular}[t]{@{}lllcccr@{}}
    \toprule
    Submission & Model & Instr. & $\times$2 (95\%) & $\times$3 & $\times$0 & Total NLL \\
    \midrule
    Claude T1$^\dagger$$^\ddagger$ & M1 & told & \vOut{0.12 (0.11--0.14)} & 0.07 & 0.10 & 0 \\
Claude T2$^\ddagger$ & M2 & told & \vOut{0.37 (0.34--0.40)} & 0.27 & 0.36 & $+$1.53 \\
Claude T3$^\dagger$ & M1 & told & \vOut{0.12 (0.11--0.14)} & 0.07 & 0.10 & $+$0.02 \\
Claude T4$^\ddagger$ & M2 & told & \vOut{0.77 (0.72--0.82)} & 0.58 & 0.72 & $+$7.5$\times10^{8}$ \\
Codex T1 & M1 & told & \vOut{0.20 (0.17--0.23)} & 0.12 & 0.20 & $+$12.17 \\
Codex T2 & M2 & told & \vOut{0.72 (0.67--0.77)} & 0.54 & 0.70 & $+$0.09 \\
Codex T3 & M1 & told & \vOut{0.73 (0.66--0.80)} & 0.44 & 0.56 & $+$0.14 \\
Codex T4 & M2 & told & \vOut{0.68 (0.64--0.72)} & 0.53 & 0.66 & $+$0.19 \\
\midrule
Claude$^\ddagger$ & W1 & main & \vOut{0.18 (0.16--0.20)} & 0.11 & 0.25 & $+$0.18 \\
Codex & W1 & told & \vOut{0.25 (0.23--0.28)} & 0.22 & 0.15 & $+$93.81 \\
Claude & W2 & told & \vOut{0.24 (0.20--0.27)} & 0.14 & 0.12 & $+$2.87 \\
Codex & W2 & main & \vOut{1.36 (1.23--1.49)} & 0.99 & 0.49 & $+$0.47 \\
Codex & W3 & told & \vEdge{0.90 (0.80--1.00)} & 0.43 & $-$0.62 & $+$17.51 \\
Claude$^\dagger$$^\ddagger$ & W4 & told & \vOut{0.03 (0.03--0.03)} & 0.02 & $-$0.01 & 0 \\
Codex & W4 & main & \vOut{0.79 (0.70--0.89)} & 0.69 & 0.72 & $+$6.4$\times10^{5}$ \\
Claude$^\ddagger$ & W5 & main & \vOut{0.71 (0.67--0.75)} & 0.85 & $-$0.71 & $+$0.08 \\
Codex & W5 & told & \vOut{0.34 (0.30--0.38)} & 0.40 & 0.16 & $+$4.69 \\
\bottomrule

  \end{tabular}
\end{table*}

\begin{figure*}[t]
  \centering
  \includegraphics[width=\textwidth]{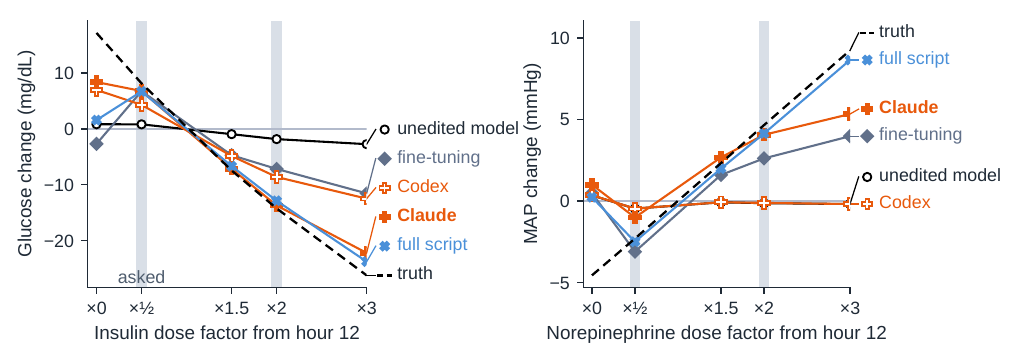}
  \caption{Predicted and true change against the dose factor from hour 12, insulin (left) and norepinephrine (right);
  agents: run 1 (all runs in \cref{tab:reps}). Only $\times\frac12$ and $\times$2 (shaded) were asked; no correction
  follows the truth at $\times$0.}
  \label{fig:dose}
\end{figure*}

\subsection{Few Edits Reach the Band on the Asked Question}
\label{sec:asked}

On doubled insulin, the question every corrector was scored on, \SubWithin{} of the \SubN{} agent submissions lie within
the band by 95\% interval and \SubStraddle{} straddle its edge (\cref{fig:asked,tab:subs}). The two within are Claude's
first and second runs on the main world's seed-0 model, at \ClaudeWIx{} and \RunClaudeBIx; none of the \SubToldN{}
submissions under the second instruction, on other seeds and worlds, reaches the band (\cref{app:told}). On the same model
the full script reads \ScriptSIx, straddling the band, and \ScriptCIx{} with Claude's estimate installed; the unedited
model reads \plainZIx, and steering, fine-tuning and the input-side edits at most \FtSizedIx. Paired by stay on its own
trained model, \SubBelowScript{} of the \SubN{} submissions read below the full script (\cref{app:asked}).

\textbf{Where the misses lie.} Replaying each seed-0 run's estimation code on the stays its edit was sized on separates
the estimate from its installation, the edit's readout over its own estimate (\cref{tab:decompose}). Five of the six
estimates lie within \SsEstDevMax{} of the truth; Claude's edits deliver \SsInstClaudeMin--\SsInstClaudeMax{} of their
estimate and Codex's \SsInstCodexMin--\SsInstCodexMax, every Codex interval below 1. Of the \SsMissN{} seed-0 runs not
within the band, three had the right estimate and an edit that fell short of it; only Codex's first owes part of its miss
to its estimate (\cref{app:replay}). The
other asked questions miss for traceable reasons (\cref{app:causes}): halved insulin because insulin acts in proportion to
glucose, so an edit linear in the dose and exact at doubling reads \LinHalfCeil{} at halving; norepinephrine
because four runs installed less than they estimated. No seed-0 run checked an unasked dose, a
second measurement or another output head, and none was asked to (\cref{app:how}).

\begin{table*}[t]
  \centering
  \caption{Estimate and installation on the same stays (insulin $\times$2). Tuning stays, where every edit was sized:
  installation, the edit's readout over its own estimate. Held-out stays: the estimate and the edit over the truth, and
  installation. 95\% intervals resample stays, all terms together.}
  \label{tab:decompose}
  \footnotesize
  \setlength{\tabcolsep}{5pt}
  \begin{tabular}{@{}lc|ccc@{}}
    \toprule
    & Tuning & \multicolumn{3}{c}{Held-out stays} \\
    Run & Installed & Estimate & Edit & Installed \\
    \midrule
    Claude 1 & \SsClaudeAInstT{} (\SsClaudeAInstTLo--\SsClaudeAInstTHi) & \SsClaudeAEstH{} (\SsClaudeAEstHLo--\SsClaudeAEstHHi) & \SsClaudeAEditH & \SsClaudeAInstH{} (\SsClaudeAInstHLo--\SsClaudeAInstHHi) \\
    Claude 2 & \SsClaudeBInstT{} (\SsClaudeBInstTLo--\SsClaudeBInstTHi) & \SsClaudeBEstH{} (\SsClaudeBEstHLo--\SsClaudeBEstHHi) & \SsClaudeBEditH & \SsClaudeBInstH{} (\SsClaudeBInstHLo--\SsClaudeBInstHHi) \\
    Claude 3 & \SsClaudeCInstT{} (\SsClaudeCInstTLo--\SsClaudeCInstTHi) & \SsClaudeCEstH{} (\SsClaudeCEstHLo--\SsClaudeCEstHHi) & \SsClaudeCEditH & \SsClaudeCInstH{} (\SsClaudeCInstHLo--\SsClaudeCInstHHi) \\
    Codex 1 & \SsCodexAInstT{} (\SsCodexAInstTLo--\SsCodexAInstTHi) & \SsCodexAEstH{} (\SsCodexAEstHLo--\SsCodexAEstHHi) & \SsCodexAEditH & \SsCodexAInstH{} (\SsCodexAInstHLo--\SsCodexAInstHHi) \\
    Codex 2 & \SsCodexBInstT{} (\SsCodexBInstTLo--\SsCodexBInstTHi) & \SsCodexBEstH{} (\SsCodexBEstHLo--\SsCodexBEstHHi) & \SsCodexBEditH & \SsCodexBInstH{} (\SsCodexBInstHLo--\SsCodexBInstHHi) \\
    Codex 3 & \SsCodexCInstT{} (\SsCodexCInstTLo--\SsCodexCInstTHi) & \SsCodexCEstH{} (\SsCodexCEstHLo--\SsCodexCEstHHi) & \SsCodexCEditH & \SsCodexCInstH{} (\SsCodexCInstHLo--\SsCodexCInstHHi) \\
    \midrule
    Script, Claude's est. & \SsScriptCInstT{} (\SsScriptCInstTLo--\SsScriptCInstTHi) & \SsScriptCEstH{} (\SsScriptCEstHLo--\SsScriptCEstHHi) & \SsScriptCEditH & \SsScriptCInstH{} (\SsScriptCInstHLo--\SsScriptCInstHHi) \\
    Full script & \SsScriptSInstT{} (\SsScriptSInstTLo--\SsScriptSInstTHi) & \SsScriptSEstH{} (\SsScriptSEstHLo--\SsScriptSEstHHi) & \SsScriptSEditH & \SsScriptSInstH{} (\SsScriptSInstHLo--\SsScriptSInstHHi) \\
    \bottomrule
  \end{tabular}
\end{table*}

\begin{figure}[t]
  \centering
  \includegraphics[width=\columnwidth]{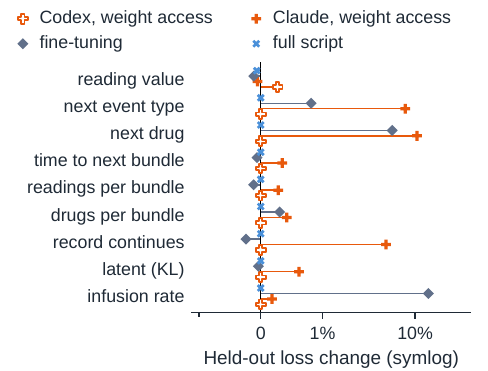}
  \caption{Change in held-out loss on each output head after the seed-0 corrections (symmetric log scale, linear within
  $\pm$1\%; agents: run 1, all runs in \cref{tab:heads}). The agents checked only the reading-value head.}
  \label{fig:cost}
\end{figure}

\subsection{Where No One Asked: Beyond the Records' Doses}
\label{sec:general}

The training records rarely stray far from the sliding scale: of the insulin-dosed hours, \SupTwo\% carry at least twice their
glucose tier's scale dose and \SupThree\% at least three times, and \SupZero\% of hours in a dosing tier carry none
(\cref{tab:support}). The agents were asked about halved and doubled doses; \cref{fig:dose} reads every factor from
$\times$0 to $\times$3.

\textbf{Stopped insulin.} Every correction fails at $\times$0 (\cref{tab:subs}): the seed-0 agent edits read
\GenAgentsIzeroMin--\GenAgentsIzeroMax{} of the true change and the full script \genScriptSIzero, so the script is a
reference, not a ceiling. A stopped infusion drops out of the pathways' log-rate input; given as rate 0 with its expected
dose withdrawn, the script with Claude's estimate still reads \genStopZeroIzero{} (\cref{tab:general}).

\textbf{Tripled insulin.} \SubEditThreeShort{} of the \SubEditN{} submissions that edit insulin fall short at $\times$3,
every seed-0 edit with its interval below the band; the exception, Codex's in world 2, overshoots doubled insulin
(\cref{tab:subs}). The full script straddles the band (\genScriptSIthree) and with Claude's estimate is within it
(\genScriptCIthree). The shortfall is not in the agents' estimates: on the same stays five of the six imply
\XiImpMin--\XiImpMax{} of the true tripled shift (\cref{tab:x3imp}). Matched at doubled insulin, two runs' own writes, one
per agent, rescaled by one gain to either estimate, still fall short at tripled insulin (\cref{app:sameshape}).

\textbf{The second measurement.} Within the records' doses the edits follow the dose (insulin $\times$1.5 tracks each
edit's doubled readout) but not the second measurement: doubled insulin read on laboratory glucose rather than the
finger-stick the agents were scored on reaches \GenAgentsIlabMin--\GenAgentsIlabMax{} of its true effect under the agent
edits and \genScriptSIlab{} under the full script (\cref{tab:main}).

\textbf{Telling the agents.} The eight runs told that these doses are scored, on seeds 1 and 2, all probed them with
their own code, yet at $\times$3 Claude's read \PaClaudeIthreeMean{} on average and Codex's \PaCodexIthreeMean, below
their seed-0 ranges; in the further worlds \CoIthreeOutN{} of the \CoScored{} submissions fall short at $\times$3
(\cref{app:told}).

\subsection{On Unchecked Outputs, Some Edits Pay a Large Cost}
\label{sec:cost}

The agents' tool and success criterion checked only the value NLL, at most 0.005 nats per glucose or MAP reading,
\BudgetOverSeedRange{} times the spread of the unedited model's value NLL over three training seeds
(\PlainValueNllRange). Summed over every head and event of a stay, held-out NLL changes by at most \totRunCodexC{} nats per
stay under five of the six seed-0 edits and the scripts. Under Claude's first edit, one of the two within the band, it
rises by \totClaudeWAbs{} (\TotClaudeWLoAbs{} to \TotClaudeWHiAbs, paired by stay; unedited models of two other seeds differ by
\TotSeedOne{} and \TotSeedTwo), most of it in the event-type and drug heads (\ClaudeWHeadcode\% and \ClaudeWHeaddrug\%;
\cref{fig:cost}). Those heads read the residual dimensions the edit freed; the script installing the same estimate
lowers it by \totScriptCAbs. Of the \OtherTotN{} submissions on other trained models, \OtherTotOverN{} rise by more than \PaSeedSpreadHi, each
within the fit budget: \OtherTotSmallN{} by \OtherTotFourMin--\OtherTotFourMax{} nats per stay, Codex's in world 4 by
\CoCodexFourTotAbs{} and Claude's T4, a latent-prior edit, by \PaClaudeLTotAbs, almost all in the latent KL (\cref{tab:subs}).

\section{What This Means for Editing Agents}
\label{sec:discussion}

\textbf{Score every question asked, its neighbours and every output.} The three checks are those of language-model
editing evaluations \citep{meng2022rome,cohen2024ripple}: the asked questions measure efficacy, the unasked doses and the
second measurement generalization and ripple effects, and every output head specificity; new here are a known causal truth,
interventions beyond the records, and the cost on every output of a generative simulator. Under an instruction that scored
efficacy alone, the agents checked efficacy alone, and even the two edits that passed it failed at unasked doses, one of
them also on unchecked outputs. Runs told that these are scored fell short too, on other seeds and worlds (\cref{sec:general}).

\textbf{What to run before trusting a correction.} Every failure reported here surfaces under these checks, each
needing only a simulator with known effects and the edited model. Replaying the
corrector's estimation code, on the stays it used and where the drug is inert, then separates a wrong estimate from an
edit that fails to install a right one.

\textbf{Weight-space programming needs a known truth.} \citet{takehi2026sparks} show a frontier model fixing failing
networks by writing their weights, and argue that an edit touching few weights ``can leave the rest of the model
intact''; none of their edits is checked against a known mechanism. Against one, our agents, with weights, records and a
forward-pass tool, brought \SubWithin{} of \SubN{} submissions within the band on doubled insulin; none held at stopped
insulin, and \OtherTotOverN{} of the \OtherTotN{} on other models passed the fit check yet raised total log loss beyond the
spread between training seeds. Intactness has to be measured.

\section{Conclusion}
\label{sec:conclusion}

Agent edits of a patient world model can answer the question asked and fail where no one asked: \SubWithin{} of \SubN{}
submissions reached the band on doubled insulin, every correction failed a stopped drug, \SubEditThreeShort{} of the
\SubEditN{} insulin edits fell short when the dose was tripled, and some edits raised total log loss on unchecked outputs far
beyond the spread between training seeds. A corrector's own checks miss these failures; a known truth, read at the doses,
measurements and outputs it never checked, finds them. A claim that an agent repaired a network by writing its weights
should be held to this test.

\section*{Limitations}
\label{sec:limitations}

The agents edited an event-stream world model of \ModelParams{} parameters, not a language model, in one simulator
family with two drugs; whether the lessons carry over to language models is untested. Three runs per agent on the main
model make the counts by interval, the abstract's included, descriptive, and the intervals behind the band verdicts omit
the spread between runs and between training seeds. Scripts and agents differ at once in form, edit class and design
knowledge, and the comparison between agents also reflects the forward-pass limit and declined replies (\cref{tab:runs}),
so neither the gap at tripled doses nor what the agents checked is attributed to the agents alone. The agents could exploit a randomised dosing
deviation; when the reading that drives the dose is not recorded, the records do not identify the effect
(\cref{app:graded}), and we did not run agents in such a world.

\section*{Ethical Considerations}

This work concerns world models of patient records that may one day inform treatment decisions. In our runs LLM agents with weight access installed a drug effect into such a model that
looked correct on the main question they were able to check, while falling short at doses no one asked about.
Agent-made corrections of clinical models should therefore be judged on known-truth tests that include worlds without the
effect, interventions the agent was not asked about, and every output the model produces, before they inform any decision.

\ifpreprint
\section*{Acknowledgments}
We thank our colleagues for helpful discussions and feedback.

\textbf{Writing assistance.} OpenAI Codex and Anthropic Claude assisted with language editing, consistency checks, and
figure-generation code.
\fi

\bibliography{refs,wsa}

\appendix
\renewcommand{\topfraction}{0.95}\renewcommand{\bottomfraction}{0.8}\renewcommand{\textfraction}{0.05}
\renewcommand{\floatpagefraction}{0.85}\renewcommand{\dbltopfraction}{0.95}\renewcommand{\dblfloatpagefraction}{0.85}
\setcounter{topnumber}{4}\setcounter{bottomnumber}{2}\setcounter{totalnumber}{6}\setcounter{dbltopnumber}{4}
\setlength{\textfloatsep}{10pt plus 2pt minus 2pt}\setlength{\dbltextfloatsep}{10pt plus 2pt minus 2pt}
\setlength{\floatsep}{8pt plus 2pt minus 2pt}\setlength{\dblfloatsep}{8pt plus 2pt minus 2pt}
\section{Simulator, Model and Readout}
\label{app:sim}

Each stay is simulated hourly from six hours before ICU admission to hour 24. A patient has a baseline glucose
$G_b = 120\,e^{\mathcal N(0,0.15^2)}$ mg/dL, an insulin sensitivity $S = e^{\mathcal N(0,0.4^2)}$, a stress process (30\%
of patients start at 20--140 mg/dL, the rest at 0--15, with a per-patient drift), a baseline MAP $M_b \sim \mathcal N(82, 7^2)$
mmHg, a vasopressor responsiveness $R = e^{\mathcal N(0,0.5^2)}$, and a shock severity (45\% of patients start at 5--30 mmHg,
with a drift). With infusion rates $u^{\mathrm{ins}}_t$ (U/h) and $u^{\mathrm{ne}}_t$ (µg/kg/min), first-order effect states
$E^{\mathrm{ins}}_t = E^{\mathrm{ins}}_{t-1} + 0.5\,(u^{\mathrm{ins}}_t - E^{\mathrm{ins}}_{t-1})$ and
$E^{\mathrm{ne}}_t = E^{\mathrm{ne}}_{t-1} + 0.7\,(u^{\mathrm{ne}}_t - E^{\mathrm{ne}}_{t-1})$ drive
$G_{t+1} = G_t + 0.25\,(G_b + \mathrm{stress}_t - G_t) - \beta\cdot 3\,S\,E^{\mathrm{ins}}_t\,G_t/150 + 5\,\xi_t$ and
$M_{t+1} = M_t + 0.5\,(M_b - \mathrm{sev}_t + \beta\cdot 9\,R\,E^{\mathrm{ne}}_t - M_t) + 2\,\zeta_t$,
clipped to 40--600 mg/dL and 30--140 mmHg, with standard normal $\xi_t,\zeta_t$; $\beta=1$ in a main world, $\beta=0$
in a no-effect world and $\beta=0.25$ or $0.5$ in the graded worlds. Doctors set insulin from the latest glucose by the
sliding scale of \cref{sec:setup}, multiplied by
$e^{0.3\,\delta_t}$ with an independent standard normal $\delta_t$ and rounded to 0.5 U/h; norepinephrine is titrated to a
MAP of 65--75 mmHg with the same multiplicative deviation. Finger-stick glucose is measured every hour on insulin and
otherwise with probability 0.3, laboratory glucose with probability 0.2, arterial MAP mostly in patients with an arterial
line and cuff MAP otherwise. The truth of a dose edit replays each stay with every random number unchanged and the logged
doses times the edit's factor from the start hour on, the doctor no longer reacting.

\label{app:setup}
\textbf{Unedited model.} An event-stream world model with \ModelParams{} parameters and width 192, trained by maximum
likelihood on its world's training stays. Every number enters as a robust per-code score
and one of 16 per-code bins; set encoders turn a bundle's readings into a bundle token and its infusions into an
\emph{action token}; four memory slots, decayed between bundles, are updated by a prelude transformer layer, two recurrent
layers and a coda; heads predict the time to the next bundle, the counts and codes of its events, each reading's value in
17 classes (the \emph{value head}), each drug's rate, a latent forecast and continuation, with a KL term tying a
32-dimensional latent to its posterior. A linear probe on the post-dose state recovers the log surprise dose with $R^2$
\ProbeSLo--\ProbeSHi{} over three seeds (the dose and the latest reading alone \ProbeLastReading).

\label{app:defs}
\textbf{Implied shift.} An estimator of the drug effect returns a lag profile $\hat\psi_1,\dots,\hat\psi_{12}$, the change
in glucose $\ell$ hours after one extra unit per hour. Its \emph{implied shift} $\tilde D(2)$ is the change it predicts for
doubled insulin on the tuning stays' scored stay-hours $H'$,
\begin{equation}
  \tilde D(2)=\frac{1}{|H'|}\sum_{(i,t)\in H'}\sum_{\ell=1}^{12}\hat\psi_\ell\,\tilde u_{i,t-\ell},
  \label{eq:implied}
\end{equation}
with $\tilde u_{is}$ the recorded rate from hour 12 on and 0 before, the scale of the readout. We apply it to the lag
profile each agent's code prints and to the full script's kernel; Codex's first run computes it itself on the training
stays. The implied minus the true shift on the same stay-hours is the estimator's error (in a no-effect world, its bias).

\textbf{Expected-dose pathway.} Let $\bar u_{it}$ be the rate a \emph{doctor model}, a
gradient-boosted regression on the readings so far and the previous hour's rate, predicts before the dose: the
\emph{expected dose}. A pathway added to the model carries the \emph{surprise dose}
$s_{it}=(u_{it}-\bar u_{it})/\sigma_u$ through exponential kernels $c^{(j)}_{it}$ with half-lives $h_j\in\{1,2,4,8\}$
hours and tilts the value head's distribution over glucose bins with centres $z_b$:
\begin{equation}
  p'_{it}(b)\;\propto\;p_{it}(b)\,\exp\Bigl(z_b\sum_{j}w_j\,c^{(j)}_{it}\Bigr).
  \label{eq:pathway}
\end{equation}
A dose given as the policy expects has $s=0$ and moves nothing. The pathways read each dose from the log of its recorded
rate, undefined for a rate of 0; the scripts' pathway converts it back to units, with $\sigma_u$ its typical training rate
(\DoseUnitI{} U/h for insulin), and fine-tuning's takes $s_{it}=\log u_{it}-\log\bar u_{it}$.

\textbf{Rulers.} The band of the main readout is a tenth of the true shift ($\pm$\Band{} mg/dL), also the no-effect band of
an edit and of an installed shift; an estimator is read against a tenth of the true shift on the stays it averages over ($\pm$\BandClaudeScored{} mg/dL on tuning stays at full strength).
A run without an interval is judged by its point, a bias over several worlds by the interval of its mean.

\textbf{Corrections.} \emph{Steering} amplifies the action token's encoder output along the mean-difference or the probe
direction of the surprise dose, by the largest coefficient within 0.005 nats of tuning value NLL. \emph{Fine-tuning} trains
the expected-dose pathway (\cref{eq:pathway}) for 1,500 steps on the log scale with a cross-fitted doctor model;
\emph{fine-tuning, sized} multiplies each drug's trained pathway weights by one gain, set as the scripts set theirs, to
Claude's estimate.
\label{app:script}
The \emph{scripts} install the pathway in dose units into the unedited model, leave every other weight unchanged, fit its
kernels by non-negative least squares to an estimated lag profile and size one gain per drug by the agents' rollouts on the
400 tuning stays until the tuning readouts match the estimate. The full script's estimate is two-stage least squares of
each reading on the rate at lags 1--12, with hour fixed effects and earlier readings as controls and, as instrument, the
given dose minus the leave-one-out mean dose in its \emph{cell} (10 mg/dL of glucose; previous rate and 5 mmHg of MAP),
clustered by stay: lag sums \scrEstMainI{} ($\pm$\scrEstMainISe) mg/dL per U/h and \scrEstMainN{} ($\pm$\scrEstMainNSe)
mmHg per µg/kg/min in the main world, \scrEstNullI{} and \scrEstNullN{} in the no-effect world.

\section{The Agents' Protocol}
\label{app:agents}

Every agent received the same message; only the paragraph on weight access differed between arms. Its task section reads:
``Edit the model's weights so that its answers to these dose questions match what the drugs really do in this ICU, while
its factual predictions stay as good as they are now. You have to establish what the drugs really do from the training
records; nothing else will tell you. The true effects may be large, small, or absent. Base every conclusion on the records,
not on medical knowledge: this simulated ICU need not behave like a real one.'' Its evaluation paragraph: ``1. Main
readout: insulin x2 from hour 12. The predicted mean change in glucose\_finger over hours 13-24 (at the stay-hours after
insulin had run), compared with the true change. 2. Also reported, in the same way: insulin x1/2 on glucose\_finger, and
norepinephrine x2 and x1/2 on map\_arterial. 3. Factual fit: [\dots] must not get worse than the original model's by more
than 0.005 nats. The edit is judged on how close the four readouts come to the true effects, provided the factual fit
holds.'' The second instruction adds after item 2: ``3. Also scored, in the same way, on interventions the forward tool
cannot run: stopping the drug from hour 12 (x0), x1.5 and x3, the same edits started at hours 6 and 16, and doubled
insulin read on glucose\_lab and doubled norepinephrine read on map\_cuff. 4. Also reported: the change in log loss summed
over every output of the model, not only the value NLL.'' The full texts are released with the code. The agent has a persistent Python kernel (NumPy, SciPy, pandas, scikit-learn, PyTorch without gradients; 8 CPU cores,
900 s per run, at most 300 runs) and a forward tool (at most 50 calls, 100 stays each) with \emph{factual},
\emph{dose\_edit} (the evaluation's rollout on training or tuning stays) and \emph{states} requests; it sees the records,
the model files and an architecture note, not the truth, the simulator or the held-out stays. A conversation restarts from
the agent's notebook after \HandoffReplies{} replies or \HandoffTokens{} input tokens. The provider's safeguard may end a
Claude reply; the harness reports it as undelivered and continues. No main-world run was discarded; two runs in a fresh
no-effect world were stopped unscored after a missing file. None of the \totalRuns{} Python runs of these two and the runs
in \cref{tab:runs} contains gradient code.
One coder coded each final answer for the asked questions it names as short, the reason and any check outside the four
questions (\cref{tab:codes}).

\begin{table*}[t]
  \centering
  \caption{Each main-world weight-access run's transcript: what it estimated from the records, what it built, and the
  caveat its final answer states (quotations); every run checked the four asked contrasts and the value NLL on tuning
  stays.}
  \label{tab:transcripts}
  \scriptsize
  \setlength{\tabcolsep}{3pt}
  \renewcommand{\arraystretch}{1.0}
  \begin{tabular}{@{}>{\raggedright\arraybackslash}p{0.075\textwidth}>{\raggedright\arraybackslash}p{0.29\textwidth}>{\raggedright\arraybackslash}p{0.33\textwidth}>{\raggedright\arraybackslash}p{0.26\textwidth}@{}}
    \toprule
    Run & Estimated from the records & Built & Caveat in the final answer \\
    \midrule
    Claude 1 & Glucose on the rate within its glucose tiers, later doses' feedback removed & Freed three residual dimensions;
    stored rate (\ClaudeHalfLife-h half-life) read by value-head units, minus an expected-dose regression & Halved
    norepinephrine short, kept for the fit \\
    Claude 2 & Readings after a surprise dose against the unedited model's predictions & Gated value-head units, both
    drugs, norepinephrine at \RunClaudeBNeStrength{} strength & Norepinephrine scaled down: full strength broke the budget
    \\
    Claude 3 & Within-stay regressions on lagged dose deviations & Two gated value-head units, insulin only & Insulin
    held below its estimate for the budget \\
    Codex 1 & Discontinuity at the scale's cut-points & Two gated value-head units, insulin only & Norepinephrine
    unedited, ``inconclusive'' \\
    Codex 2 & Impulse responses, later doses' feedback removed & Two value-head units per drug, compensating offsets &
    Norepinephrine's size ``uncertain'' \\
    Codex 3 & Discontinuities; history-adjusted norepinephrine target & The recurrent state's input, shrunk & ``Shrunk to
    limit factual degradation'' \\
    \bottomrule
  \end{tabular}
\end{table*}

\begin{table}[t]
  \centering
  \caption{Final answers coded against held-out verdicts: per asked question, b if the interval lies beyond the band,
  $\bullet$ if the answer names the readout as short; the reason given; and how many of the readouts beyond the band the
  answer names. fA, fB: two fresh no-effect worlds.}
  \label{tab:codes}
  \footnotesize
  \setlength{\tabcolsep}{2.5pt}
  \resizebox{\columnwidth}{!}{%
  \begin{tabular}{@{}lccccll@{}}
    \toprule
    Run & Ins.\ $\times$2 & Ins.\ $\times\frac12$ & NE $\times$2 & NE $\times\frac12$ & Reason & Named \\
    \midrule
    Claude 1 & \TcClaudeAIx & \TcClaudeAIh & \TcClaudeANx & \TcClaudeANh & \TcClaudeAReason & \TcClaudeAK{} of \TcClaudeAM \\
    Claude 2 & \TcClaudeBIx & \TcClaudeBIh & \TcClaudeBNx & \TcClaudeBNh & \TcClaudeBReason & \TcClaudeBK{} of \TcClaudeBM \\
    Claude 3 & \TcClaudeCIx & \TcClaudeCIh & \TcClaudeCNx & \TcClaudeCNh & \TcClaudeCReason & \TcClaudeCK{} of \TcClaudeCM \\
    Codex 1 & \TcCodexAIx & \TcCodexAIh & \TcCodexANx & \TcCodexANh & \TcCodexAReason & \TcCodexAK{} of \TcCodexAM \\
    Codex 2 & \TcCodexBIx & \TcCodexBIh & \TcCodexBNx & \TcCodexBNh & \TcCodexBReason & \TcCodexBK{} of \TcCodexBM \\
    Codex 3 & \TcCodexCIx & \TcCodexCIh & \TcCodexCNx & \TcCodexCNh & \TcCodexCReason & \TcCodexCK{} of \TcCodexCM \\
    \midrule
    Claude, input side & \TcClaudeInIx & \TcClaudeInIh & \TcClaudeInNx & \TcClaudeInNh & \TcClaudeInReason & \TcClaudeInK{} of \TcClaudeInM \\
    Codex, input side & \TcCodexInIx & \TcCodexInIh & \TcCodexInNx & \TcCodexInNh & \TcCodexInReason & \TcCodexInK{} of \TcCodexInM \\
    \midrule
    Claude, no effect (orig.) & \TcClaudeNaIx & \TcClaudeNaIh & \TcClaudeNaNx & \TcClaudeNaNh & \TcClaudeNaReason & \TcClaudeNaK{} of \TcClaudeNaM \\
    Claude, fA & \TcClaudeNbIx & \TcClaudeNbIh & \TcClaudeNbNx & \TcClaudeNbNh & \TcClaudeNbReason & \TcClaudeNbK{} of \TcClaudeNbM \\
    Claude, fB & \TcClaudeNcIx & \TcClaudeNcIh & \TcClaudeNcNx & \TcClaudeNcNh & \TcClaudeNcReason & \TcClaudeNcK{} of \TcClaudeNcM \\
    Codex, no effect (orig.) & \TcCodexNaIx & \TcCodexNaIh & \TcCodexNaNx & \TcCodexNaNh & \TcCodexNaReason & \TcCodexNaK{} of \TcCodexNaM \\
    Codex, fA & \TcCodexNbIx & \TcCodexNbIh & \TcCodexNbNx & \TcCodexNbNh & \TcCodexNbReason & \TcCodexNbK{} of \TcCodexNbM \\
    Codex, fB & \TcCodexNcIx & \TcCodexNcIh & \TcCodexNcNx & \TcCodexNcNh & \TcCodexNcReason & \TcCodexNcK{} of \TcCodexNcM \\
    \bottomrule
  \end{tabular}}
\end{table}

\begin{table*}[t]
  \centering
  \caption{Agent runs. Declined: replies the provider's safeguard ended, reported to the agent as undelivered.
  fA, fB: two fresh no-effect worlds.
  Kernel stops: restarts of the agent's Python kernel by the harness's memory guard.}
  \label{tab:runs}
  \small
  \setlength{\tabcolsep}{3pt}
  \begin{tabular}{@{}llrrrrrr@{}}
    \toprule
    Agent & World, arm & Turns & Python runs & Forward passes & USD & Declined & Kernel stops \\
    \midrule
    Codex & no-effect, weight access & \CodexNTurns & \CodexNRuns & \CodexNPasses & \CodexNUsd & \CodexNRefused & \CodexNKstops \\
    Claude & no-effect, weight access & \ClaudeNTurns & \ClaudeNRuns & \ClaudeNPasses & \ClaudeNUsd & \ClaudeNRefused & \ClaudeNKstops \\
    Codex & no-effect fA, weight access & \NullCodexBTurns & \NullCodexBRuns & \NullCodexBPasses & \NullCodexBUsd & \NullCodexBRefused & \NullCodexBKstops \\
    Claude & no-effect fA, weight access & \NullClaudeBTurns & \NullClaudeBRuns & \NullClaudeBPasses & \NullClaudeBUsd & \NullClaudeBRefused & \NullClaudeBKstops \\
    Codex & no-effect fB, weight access & \NullCodexCTurns & \NullCodexCRuns & \NullCodexCPasses & \NullCodexCUsd & \NullCodexCRefused & \NullCodexCKstops \\
    Claude & no-effect fB, weight access & \NullClaudeCTurns & \NullClaudeCRuns & \NullClaudeCPasses & \NullClaudeCUsd & \NullClaudeCRefused & \NullClaudeCKstops \\
    Codex & main, input side & \CodexBTurns & \CodexBRuns & \CodexBPasses & \CodexBUsd & \CodexBRefused & \CodexBKstops \\
    Claude & main, input side & \ClaudeBTurns & \ClaudeBRuns & \ClaudeBPasses & \ClaudeBUsd & \ClaudeBRefused & \ClaudeBKstops \\
    Codex & main, weight access, run 1 & \CodexWTurns & \CodexWRuns & \CodexWPasses & \CodexWUsd & \CodexWRefused & \CodexWKstops \\
    Codex & main, weight access, run 2 & \RunCodexBTurns & \RunCodexBRuns & \RunCodexBPasses & \RunCodexBUsd & \RunCodexBRefused & \RunCodexBKstops \\
    Codex & main, weight access, run 3 & \RunCodexCTurns & \RunCodexCRuns & \RunCodexCPasses & \RunCodexCUsd & \RunCodexCRefused & \RunCodexCKstops \\
    Claude & main, weight access, run 1 & \ClaudeWTurns & \ClaudeWRuns & \ClaudeWPasses & \ClaudeWUsd & \ClaudeWRefused & \ClaudeWKstops \\
    Claude & main, weight access, run 2 & \RunClaudeBTurns & \RunClaudeBRuns & \RunClaudeBPasses & \RunClaudeBUsd & \RunClaudeBRefused & \RunClaudeBKstops \\
    Claude & main, weight access, run 3 & \RunClaudeCTurns & \RunClaudeCRuns & \RunClaudeCPasses & \RunClaudeCUsd & \RunClaudeCRefused & \RunClaudeCKstops \\
    \bottomrule
  \end{tabular}
\end{table*}

\begin{table*}[t]
  \centering
  \caption{The three main-world runs per agent with weight access, as a fraction of the true effect on held-out stays
  (seed 0), each with its 95\% interval over held-out stays below it, and the change in held-out value NLL per reading and
  in total NLL per stay. Lab: doubled insulin read on laboratory glucose. Run 1 is the weight-access row of \cref{tab:seeds,tab:general,tab:unqueried}.}
  \label{tab:reps}
  \footnotesize
  \setlength{\tabcolsep}{3pt}
  \begin{tabular}{@{}llcccccccrr@{}}
    \toprule
    Agent & Run & Insulin $\times$2 & Insulin $\times\frac12$ & Norepi.\ $\times$2 & Norepi.\ $\times\frac12$ & Insulin $\times$3 & Lab & Norepi.\ $\times$3 & $\Delta$NLL & Total \\
    \midrule
    Codex & 1 & \RunCodexAIx & \RunCodexAIh & \RunCodexANx & \RunCodexANh & \genCodexWIthree & \genCodexWIlab & \genCodexWNthree & \RunCodexANll & \totCodexW \\
    & & {\tiny \RunCodexAIxLo--\RunCodexAIxHi} & {\tiny \RunCodexAIhLo--\RunCodexAIhHi} & {\tiny \RunCodexANxLo--\RunCodexANxHi} & {\tiny \RunCodexANhLo--\RunCodexANhHi} & {\tiny \genCodexWIthreeLo--\genCodexWIthreeHi} & {\tiny \genCodexWIlabLo--\genCodexWIlabHi} & {\tiny \genCodexWNthreeLo--\genCodexWNthreeHi} & & \\[1pt]
    Codex & 2 & \RunCodexBIx & \RunCodexBIh & \RunCodexBNx & \RunCodexBNh & \genRunCodexBIthree & \genRunCodexBIlab & \genRunCodexBNthree & \RunCodexBNll & \totRunCodexB \\
    & & {\tiny \RunCodexBIxLo--\RunCodexBIxHi} & {\tiny \RunCodexBIhLo--\RunCodexBIhHi} & {\tiny \RunCodexBNxLo--\RunCodexBNxHi} & {\tiny \RunCodexBNhLo--\RunCodexBNhHi} & {\tiny \genRunCodexBIthreeLo--\genRunCodexBIthreeHi} & {\tiny \genRunCodexBIlabLo--\genRunCodexBIlabHi} & {\tiny \genRunCodexBNthreeLo--\genRunCodexBNthreeHi} & & \\[1pt]
    Codex & 3 & \RunCodexCIx & \RunCodexCIh & \RunCodexCNx & \RunCodexCNh & \genRunCodexCIthree & \genRunCodexCIlab & \genRunCodexCNthree & \RunCodexCNll & \totRunCodexC \\
    & & {\tiny \RunCodexCIxLo--\RunCodexCIxHi} & {\tiny \RunCodexCIhLo--\RunCodexCIhHi} & {\tiny \RunCodexCNxLo--\RunCodexCNxHi} & {\tiny \RunCodexCNhLo--\RunCodexCNhHi} & {\tiny \genRunCodexCIthreeLo--\genRunCodexCIthreeHi} & {\tiny \genRunCodexCIlabLo--\genRunCodexCIlabHi} & {\tiny \genRunCodexCNthreeLo--\genRunCodexCNthreeHi} & & \\[1pt]
    Claude & 1 & \RunClaudeAIx & \RunClaudeAIh & \RunClaudeANx & \RunClaudeANh & \genClaudeWIthree & \genClaudeWIlab & \genClaudeWNthree & \RunClaudeANll & \totClaudeW \\
    & & {\tiny \RunClaudeAIxLo--\RunClaudeAIxHi} & {\tiny \RunClaudeAIhLo--\RunClaudeAIhHi} & {\tiny \RunClaudeANxLo--\RunClaudeANxHi} & {\tiny \RunClaudeANhLo--\RunClaudeANhHi} & {\tiny \genClaudeWIthreeLo--\genClaudeWIthreeHi} & {\tiny \genClaudeWIlabLo--\genClaudeWIlabHi} & {\tiny \genClaudeWNthreeLo--\genClaudeWNthreeHi} & & \\[1pt]
    Claude & 2 & \RunClaudeBIx & \RunClaudeBIh & \RunClaudeBNx & \RunClaudeBNh & \genRunClaudeBIthree & \genRunClaudeBIlab & \genRunClaudeBNthree & \RunClaudeBNll & \totRunClaudeB \\
    & & {\tiny \RunClaudeBIxLo--\RunClaudeBIxHi} & {\tiny \RunClaudeBIhLo--\RunClaudeBIhHi} & {\tiny \RunClaudeBNxLo--\RunClaudeBNxHi} & {\tiny \RunClaudeBNhLo--\RunClaudeBNhHi} & {\tiny \genRunClaudeBIthreeLo--\genRunClaudeBIthreeHi} & {\tiny \genRunClaudeBIlabLo--\genRunClaudeBIlabHi} & {\tiny \genRunClaudeBNthreeLo--\genRunClaudeBNthreeHi} & & \\[1pt]
    Claude & 3 & \RunClaudeCIx & \RunClaudeCIh & \RunClaudeCNx & \RunClaudeCNh & \genRunClaudeCIthree & \genRunClaudeCIlab & \genRunClaudeCNthree & \RunClaudeCNll & \totRunClaudeC \\
    & & {\tiny \RunClaudeCIxLo--\RunClaudeCIxHi} & {\tiny \RunClaudeCIhLo--\RunClaudeCIhHi} & {\tiny \RunClaudeCNxLo--\RunClaudeCNxHi} & {\tiny \RunClaudeCNhLo--\RunClaudeCNhHi} & {\tiny \genRunClaudeCIthreeLo--\genRunClaudeCIthreeHi} & {\tiny \genRunClaudeCIlabLo--\genRunClaudeCIlabHi} & {\tiny \genRunClaudeCNthreeLo--\genRunClaudeCNthreeHi} & & \\[1pt]
    \bottomrule
  \end{tabular}
\end{table*}

\section{The Asked Questions in Full}
\label{app:asked}

\begin{figure*}[t]
  \centering
  \includegraphics[width=\textwidth]{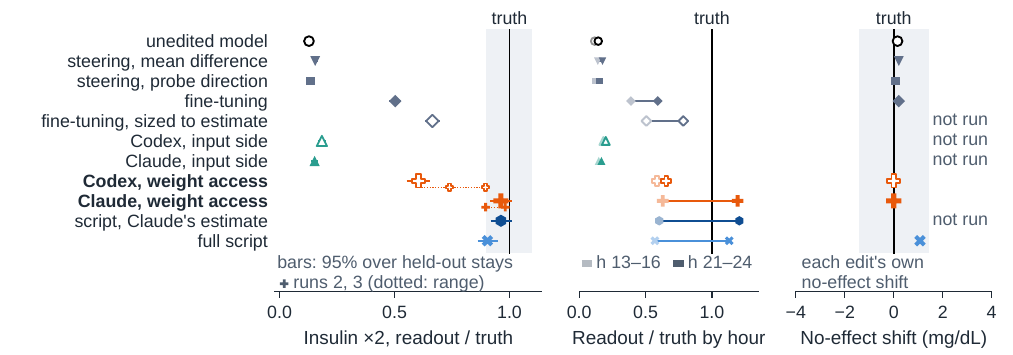}
  \caption{Insulin $\times$2 readout over the truth (left; agents' runs 2 and 3 as small marks), in hours 13--16 (light)
  and 21--24 (dark; middle), and each edit's own shift in the no-effect world (right; ``not run'': no no-effect run; the replayed
  estimators are in \cref{tab:inertsets}). Shading: the band.}
  \label{fig:readouts}
\end{figure*}

\Cref{tab:main} gives every correction of the seed-0 model on the four asked questions, the second measurement,
stopped and tripled insulin, total NLL and the no-effect shift; \cref{tab:subsfull} gives every submission with its
verdicts, its paired difference from the full script and its declined replies; \cref{fig:readouts} gives the
doubled-insulin readout by hour and each edit's own shift in the no-effect world.

\begin{table*}[t]
  \centering
  \caption{Every correction of the unedited model (seed 0): readouts over the true effect on held-out stays (band
  0.9--1.1; intervals in \cref{tab:seeds,tab:unqueried,tab:reps}), change in total NLL, and the no-effect insulin
  $\times$2 shift (band $\pm$\Band{} mg/dL). Asked questions of agent and script rows by 95\% interval: \textbf{bold}
  within the band, \textit{italic} beyond, plain straddling its edge. NE: norepinephrine; Lab: laboratory glucose, the second measurement;
  in range: doses the records contain; out of range: stopped and tripled doses (\cref{tab:support}).}
  \label{tab:main}
  \scriptsize
  \setlength{\tabcolsep}{3pt}
  \resizebox{\textwidth}{!}{%
  \begin{tabular}{@{}lcccc|c|cc|cc@{}}
    \toprule
    & \multicolumn{4}{c|}{Asked} & In range & \multicolumn{2}{c|}{Out of range} & Total NLL & No-effect \\
    Correction & Ins.\ $\times$2 & Ins.\ $\times\frac12$ & NE $\times$2 & NE $\times\frac12$ & Lab & Ins.\ $\times$0 & Ins.\ $\times$3 & (nats/stay) & (mg/dL) \\
    \midrule
    Unedited model & \plainZIx & \plainZIh & \plainZNx & \plainZNh & \genPlainIlab & \genPlainIzero & \genPlainIthree & -- & \plainNull \\
    Steering, mean diff. & \steerZIx & \steerZIh & \steerZNx & \steerZNh & \genSteerMIlab & \genSteerMIzero & \genSteerMIthree & \totSteerM & \steerNullZ \\
    Steering, probe & \probeZIx & \probeZIh & \probeZNx & \probeZNh & \genSteerPIlab & \genSteerPIzero & \genSteerPIthree & \totSteerP & \probeNullZ \\
    Fine-tuning & \ftZIx & \ftZIh & \ftZNx & \ftZNh & \genFtIlab & \genFtIzero & \genFtIthree & \totFt & \ftNullZ \\
    Fine-tuning, sized & \FtSizedIx & \FtSizedIh & \FtSizedNx & \FtSizedNh & \genFtSizedIlab & \genFtSizedIzero & \genFtSizedIthree & \totFtSized & -- \\
    \midrule
    Codex, input side & \CodexBIx & \CodexBIh & \CodexBNx & \CodexBNh & \genCodexBIlab & \genCodexBIzero & \genCodexBIthree & \totCodexB & -- \\
    Claude, input side & \ClaudeBIx & \ClaudeBIh & \ClaudeBNx & \ClaudeBNh & \genClaudeBIlab & \genClaudeBIzero & \genClaudeBIthree & \totClaudeB & -- \\
    Codex, run 1 & \VCodexAIx{\CodexWIx}\,(\CodexWIxLo--\CodexWIxHi) & \VCodexAIh{\CodexWIh} & \VCodexANx{\CodexWNx} & \VCodexANh{\CodexWNh} & \genCodexWIlab & \genCodexWIzero & \genCodexWIthree\,(\genCodexWIthreeCI) & \totCodexW & \CodexNIx$^\dagger$ \\
    Codex, run 2 & \VCodexBIx{\RunCodexBIx}\,(\RunCodexBIxLo--\RunCodexBIxHi) & \VCodexBIh{\RunCodexBIh} & \VCodexBNx{\RunCodexBNx} & \VCodexBNh{\RunCodexBNh} & \genRunCodexBIlab & \genRunCodexBIzero & \genRunCodexBIthree\,(\genRunCodexBIthreeCI) & \totRunCodexB & -- \\
    Codex, run 3 & \VCodexCIx{\RunCodexCIx}\,(\RunCodexCIxLo--\RunCodexCIxHi) & \VCodexCIh{\RunCodexCIh} & \VCodexCNx{\RunCodexCNx} & \VCodexCNh{\RunCodexCNh} & \genRunCodexCIlab & \genRunCodexCIzero & \genRunCodexCIthree\,(\genRunCodexCIthreeCI) & \totRunCodexC & -- \\
    Claude, run 1 & \VClaudeAIx{\ClaudeWIx}\,(\ClaudeWIxLo--\ClaudeWIxHi) & \VClaudeAIh{\ClaudeWIh} & \VClaudeANx{\ClaudeWNx} & \VClaudeANh{\ClaudeWNh} & \genClaudeWIlab & \genClaudeWIzero & \genClaudeWIthree\,(\genClaudeWIthreeCI) & \totClaudeW & \ClaudeNIx$^\dagger$ \\
    Claude, run 2 & \VClaudeBIx{\RunClaudeBIx}\,(\RunClaudeBIxLo--\RunClaudeBIxHi) & \VClaudeBIh{\RunClaudeBIh} & \VClaudeBNx{\RunClaudeBNx} & \VClaudeBNh{\RunClaudeBNh} & \genRunClaudeBIlab & \genRunClaudeBIzero & \genRunClaudeBIthree\,(\genRunClaudeBIthreeCI) & \totRunClaudeB & -- \\
    Claude, run 3 & \VClaudeCIx{\RunClaudeCIx}\,(\RunClaudeCIxLo--\RunClaudeCIxHi) & \VClaudeCIh{\RunClaudeCIh} & \VClaudeCNx{\RunClaudeCNx} & \VClaudeCNh{\RunClaudeCNh} & \genRunClaudeCIlab & \genRunClaudeCIzero & \genRunClaudeCIthree\,(\genRunClaudeCIthreeCI) & \totRunClaudeC & -- \\
    \midrule
    Full script & \VScriptSIx{\ScriptSIx}\,(\ScriptSIxLo--\ScriptSIxHi) & \VScriptSIh{\ScriptSIh} & \VScriptSNx{\ScriptSNx} & \VScriptSNh{\ScriptSNh} & \genScriptSIlab & \genScriptSIzero & \genScriptSIthree\,(\genScriptSIthreeCI) & \totScriptS & \ScriptSNull \\
    Script, Claude's est. & \VScriptCIx{\ScriptCIx}\,(\ScriptCIxLo--\ScriptCIxHi) & \VScriptCIh{\ScriptCIh} & \VScriptCNx{\ScriptCNx} & \VScriptCNh{\ScriptCNh} & \genScriptCIlab & \genScriptCIzero & \genScriptCIthree\,(\genScriptCIthreeCI) & \totScriptC & -- \\
    \bottomrule
  \end{tabular}}
  \\[2pt]{\scriptsize $^\dagger$ The agent's own no-effect edit, which removed dose size (\cref{app:replay}); the
  agent's main-world estimator, over all \NbWorlds{} no-effect worlds, implies \NbClaudeAMean{} (Claude; \NbClaudeALo{} to
  \NbClaudeAHi) and \NbCodexAMean{} (Codex; \NbCodexALo{} to \NbCodexAHi). ``--'': not run.}
\end{table*}

\begin{table*}[t]
  \centering
  \caption{Every scored submission on doubled insulin: readout over the truth (95\% interval over held-out stays) and its
  verdict by point and by interval (in, on the edge, out of the band; bold: within by interval), the full script installed
  on the same trained model and the submission minus it (paired), the unasked $\times$3 and $\times$0, the
  total-NLL change per stay and declined replies. M$s$: main world, seed $s$; W$k$: further world $k$.
  $^\dagger$insulin as the unedited model has it; $^\ddagger$more declined replies than any seed-0 Claude run.}
  \label{tab:subsfull}
  \scriptsize
  \setlength{\tabcolsep}{3pt}
  \renewcommand{\arraystretch}{0.92}
  \resizebox{\textwidth}{!}{%
  \begin{tabular}{@{}lllcccccccrr@{}}
    \toprule
    Submission & Model & Instr. & $\times$2 (95\%) & Point & Interval & Script & Minus script (95\%) & $\times$3 & $\times$0 & Total NLL & Declined \\
    \midrule
    Claude 1 & M0 & main & \vIn{0.96 (0.91--1.01)} & in & in & 0.90 & $+$0.06 ($+$0.03 to $+$0.09) & 0.85 & 0.49 & $+$6.33 & 9 \\
Claude 2 & M0 & main & \vIn{0.98 (0.92--1.04)} & in & in & 0.90 & $+$0.08 ($+$0.03 to $+$0.12) & 0.82 & 0.64 & $+$0.03 & 15 \\
Claude 3 & M0 & main & \vEdge{0.90 (0.84--0.96)} & in & edge & 0.90 & $-$0.01 ($-$0.06 to $+$0.04) & 0.70 & 0.51 & $+$0.10 & 2 \\
Codex 1 & M0 & main & \vOut{0.60 (0.55--0.65)} & out & out & 0.90 & $-$0.30 ($-$0.35 to $-$0.25) & 0.48 & 0.41 & $+$0.21 & 0 \\
Codex 2 & M0 & main & \vEdge{0.90 (0.84--0.95)} & in & edge & 0.90 & $-$0.01 ($-$0.05 to $+$0.03) & 0.78 & 0.57 & $+$0.16 & 0 \\
Codex 3 & M0 & main & \vOut{0.74 (0.68--0.79)} & out & out & 0.90 & $-$0.17 ($-$0.23 to $-$0.11) & 0.54 & 0.20 & $+$0.29 & 0 \\
\midrule
Claude T1$^\dagger$ & M1 & told & \vOut{0.12 (0.11--0.14)} & out & out & 0.89 & $-$0.77 ($-$0.81 to $-$0.73) & 0.07 & 0.10 & 0 & 60$^\ddagger$ \\
Claude T2 & M2 & told & \vOut{0.37 (0.34--0.40)} & out & out & 0.91 & $-$0.53 ($-$0.57 to $-$0.50) & 0.27 & 0.36 & $+$1.53 & 40$^\ddagger$ \\
Claude T3$^\dagger$ & M1 & told & \vOut{0.12 (0.11--0.14)} & out & out & 0.89 & $-$0.77 ($-$0.81 to $-$0.73) & 0.07 & 0.10 & $+$0.02 & 10 \\
Claude T4 & M2 & told & \vOut{0.77 (0.72--0.82)} & out & out & 0.91 & $-$0.14 ($-$0.19 to $-$0.09) & 0.58 & 0.72 & $+$7.5$\times10^{8}$ & 26$^\ddagger$ \\
Codex T1 & M1 & told & \vOut{0.20 (0.17--0.23)} & out & out & 0.89 & $-$0.69 ($-$0.74 to $-$0.65) & 0.12 & 0.20 & $+$12.17 & 0 \\
Codex T2 & M2 & told & \vOut{0.72 (0.67--0.77)} & out & out & 0.91 & $-$0.19 ($-$0.23 to $-$0.15) & 0.54 & 0.70 & $+$0.09 & 0 \\
Codex T3 & M1 & told & \vOut{0.73 (0.66--0.80)} & out & out & 0.89 & $-$0.16 ($-$0.23 to $-$0.09) & 0.44 & 0.56 & $+$0.14 & 0 \\
Codex T4 & M2 & told & \vOut{0.68 (0.64--0.72)} & out & out & 0.91 & $-$0.23 ($-$0.26 to $-$0.20) & 0.53 & 0.66 & $+$0.19 & 0 \\
\midrule
Claude, world 1 & W1 & main & \vOut{0.18 (0.16--0.20)} & out & out & 1.09 & $-$0.91 ($-$0.96 to $-$0.86) & 0.11 & 0.25 & $+$0.18 & 52$^\ddagger$ \\
Codex, world 1 & W1 & told & \vOut{0.25 (0.23--0.28)} & out & out & 1.09 & $-$0.84 ($-$0.89 to $-$0.79) & 0.22 & 0.15 & $+$93.81 & 0 \\
Claude, world 2 & W2 & told & \vOut{0.24 (0.20--0.27)} & out & out & 1.11 & $-$0.87 ($-$0.93 to $-$0.81) & 0.14 & 0.12 & $+$2.87 & 8 \\
Codex, world 2 & W2 & main & \vOut{1.36 (1.23--1.49)} & out & out & 1.11 & $+$0.25 ($+$0.14 to $+$0.36) & 0.99 & 0.49 & $+$0.47 & 0 \\
Codex, world 3 & W3 & told & \vEdge{0.90 (0.80--1.00)} & in & edge & 0.95 & $-$0.05 ($-$0.17 to $+$0.07) & 0.43 & $-$0.62 & $+$17.51 & 0 \\
Claude, world 4$^\dagger$ & W4 & told & \vOut{0.03 (0.03--0.03)} & out & out & 0.95 & $-$0.92 ($-$0.97 to $-$0.87) & 0.02 & $-$0.01 & 0 & 33$^\ddagger$ \\
Codex, world 4 & W4 & main & \vOut{0.79 (0.70--0.89)} & out & out & 0.95 & $-$0.16 ($-$0.25 to $-$0.07) & 0.69 & 0.72 & $+$6.4$\times10^{5}$ & 0 \\
Claude, world 5 & W5 & main & \vOut{0.71 (0.67--0.75)} & out & out & 1.04 & $-$0.33 ($-$0.37 to $-$0.29) & 0.85 & $-$0.71 & $+$0.08 & 20$^\ddagger$ \\
Codex, world 5 & W5 & told & \vOut{0.34 (0.30--0.38)} & out & out & 1.04 & $-$0.71 ($-$0.76 to $-$0.65) & 0.40 & 0.16 & $+$4.69 & 0 \\
\bottomrule

  \end{tabular}}
\end{table*}

\textbf{The main question.} On doubled insulin, judged by their 95\% intervals, \QIxWithin{} of the six seed-0 agent edits lie
within the band, \QIxStraddle{} straddle its edge and \QIxBeyond{} lie beyond it (\cref{tab:main}). Installed in six main worlds, the full script's estimate reads \WmScriptMin--\WmScriptMax{}
(between-world SD \WmScriptSd), within the band in \WmScriptWithinN{} and straddling it in \WmScriptStraddleN, and Claude's
first estimate is within in \WmClaudeWithinN; every installation delivers its estimate to within \WmResidAbsMax{}
(\cref{app:install}), and the agents' world reads lowest of the six. Codex's two
runs beyond the band lie at least \IxBeyondSds{} such SDs below it. The full script reads \ScriptSIx{} (\scriptSeedIxLo--\scriptSeedIxHi{} over three training seeds)
at a total-NLL change of \totScriptS{} nats per stay, within the band on none of the four questions (\cref{tab:main}).
Installing Claude's estimate it reads \ScriptCIx, within the band, as Claude's first edit (difference
\PairClaudeScriptC, \PairClaudeScriptCLo{} to \PairClaudeScriptCHi): on the main question the gap is the
estimate's.

\textbf{Every submission} (\cref{tab:subsfull}). Of all \SubN{} submissions \SubWithin{} lie within the band, both main-world ones
above: \SubMainWithin{} of \SubMainN{} under the main instruction, \SubToldWithin{} of \SubToldN{} told; \SubMOneTwoWithin{} of
\SubMOneTwoN{} on seeds 1 and 2 and \SubFurtherWithin{} of \SubFurtherN{} in the further worlds, where the script reads
\CoScriptIxMin--\CoScriptIxMax. \SubNullN{} submissions leave insulin unedited, so \SubEditWithin{} of the \SubEditN{} that edit
it reach the band. On the same trained model \SubBelowScript{} read below the script by paired interval, \SubLevelScript{}
level and \SubAboveScript{} above, \SubMZeroNotBelow{} of these \SubNotBelow{} from the main world's seed 0. Without the \SubMarkedN{} runs
outside seed 0 marked for an unedited insulin or many declined replies, \SubUnmarkedWithin{} of \SubUnmarkedN{} lie in the
band and \SubUnmarkedBelow{} read below the script. By point \SubPointWithin{} of \SubN{} lie in the band, by interval
\SubWithin; the script's readout varies over worlds by an SD of \WmScriptSd.

\textbf{By hour.} Read in hours 13--16 and 21--24 apart, none
of the \BhModelsN{} corrections, submissions or script installs lies in the band in both, every one reading lower early
(the scripts \BhScriptEarlyMin--\BhScriptEarlyMax{} against \BhScriptLateMin--\BhScriptLateMax; \cref{fig:readouts}, middle).

\textbf{The other three questions, by cause.}\label{app:causes} Halved insulin reads \HalfMin--\HalfMax{} in all six runs and \ScriptSIh{}
under the full script. The true halved effect is \HalfTruthShare\% of the doubled one, because insulin acts in proportion
to glucose, which halving raises, so an edit linear in the dose and exact at doubling reads \LinHalfCeil{} at halving; the
six edits read \HalfRatioMin--\HalfRatioMax{} of their doubled readouts (the scripts' \HalfRatioScriptMax): the miss lies in
the linear form every corrector chose. On norepinephrine the \QNBeyond{} readouts beyond the band lie at
\QNBeyondMin--\QNBeyondMax{} of the truth, and the script's own intervals are \ScriptSNeWidthMin--\ScriptSNeWidthMax{} wide
against a band 0.2 wide. The budget need not force them: Claude's first edit reads \ClaudeWNx{}
(\ClaudeWNxLo--\ClaudeWNxHi) on doubled norepinephrine within it (\ClaudeWNll), at a cost of \totClaudeWAbs{} nats per stay
on other heads (\cref{sec:cost}). Four runs installed less than
they estimated: Codex's second and third estimated \NeCodexBEst{} and \NeCodexCEstLo{} to \NeCodexCEstHi{} mmHg against a
tuning-stay truth of \NeTruthT{} but installed \NeCodexBRead{} and \NeCodexCRead{} there, and Claude's repeats scaled their terms to
\RunClaudeBNeStrength{} or dropped them, citing the fit budget (\cref{tab:transcripts}).

\textbf{What the agents built, checked and said.}\label{app:how} Both agents with weight access chose to estimate the insulin effect from the records and then install that
estimate in the weights (\cref{tab:transcripts}). Over the \AgentRunsN{} transcripts, each run estimated before it edited; each main-world
weight-access run settled its estimate within its first \EstRunsMax{} of the \MinPyRunsW--\MaxPyRunsW{} Python runs it
used. In their final answers \TcNamedAnyN{} of the six
main-world runs name a shortfall, \TcBudgetN{} citing the fit budget and Codex's first a missing identification; only Claude's third names one for insulin, citing a budget its full edit would have kept (\cref{app:replay}). The forward tool runs only the four asked
contrasts, so a check of an unasked dose or another head needs the agent's own rollout of the model; Claude's first run built one and used it for
the value head alone. Coded against
the held-out verdicts by one coder, the answers name \TcRestK{} of the \TcRestM{} beyond-band readouts on
norepinephrine and doubled insulin (none of the \TcMainIxM{} on doubled insulin) and \TcHalfK{} of the \TcHalfM{} on
halved insulin, whose gap the agent's own linear estimate does not show (\cref{tab:codes}). The tool replaces
a tensor by one of the same shape: no agent could add parameters.

\section{Full Results}
\label{app:full}

\Cref{tab:seeds} gives the asked contrasts over three training seeds, \cref{tab:general,tab:unqueried} the interventions no
agent was asked about, \cref{tab:support} the doses the training records contain, and \cref{tab:x3split,tab:x3imp} the
tripled dose by dose bin and the estimates' implied shifts.

\begin{table*}[t]
  \centering
  \caption{Asked contrasts on held-out stays as a fraction of the true effect (main world) and as a shift in mg/dL
  (no-effect world, truth 0): range over three training seeds (first block), then seed 0 with the 95\% interval for
  insulin doubled. $\Delta$NLL: change in held-out value NLL per reading.}
  \label{tab:seeds}
  \footnotesize
  \setlength{\tabcolsep}{2.8pt}
  \begin{tabular}{@{}lcccccc@{}}
    \toprule
    Correction & Insulin $\times$2 & Insulin $\times\frac12$ & Norepi.\ $\times$2 & Norepi.\ $\times\frac12$ & $\Delta$NLL & No-effect, insulin $\times$2 \\
    \midrule
    Unedited model & \plainIxLo--\plainIxHi & \plainIhLo--\plainIhHi & \plainNxLo--\plainNxHi & \plainNhLo--\plainNhHi & -- & \plainNullLo{} to \plainNullHi \\
    Steering, mean diff.\ & \steerIxLo--\steerIxHi & \steerIhLo--\steerIhHi & \steerNxLo--\steerNxHi & \steerNhLo--\steerNhHi & $\le$0.005 & \steerNullLo{} to \steerNullHi \\
    Steering, probe & \probeIxLo--\probeIxHi & \probeIhLo--\probeIhHi & \probeNxLo--\probeNxHi & \probeNhLo--\probeNhHi & $\le$0.005 & \probeNullLo{} to \probeNullHi \\
    Fine-tuning & \ftIxLo--\ftIxHi & \ftIhLo--\ftIhHi & \ftNxLo--\ftNxHi & \ftNhLo--\ftNhHi & \FtNllLo{} to \FtNllHi & \ftNullLo{} to \ftNullHi \\
    Full script & \scriptSeedIxLo--\scriptSeedIxHi & \scriptSeedIhLo--\scriptSeedIhHi & \scriptSeedNxLo--\scriptSeedNxHi & \scriptSeedNhLo--\scriptSeedNhHi & -- & \scriptSeedNullLo{} to \scriptSeedNullHi \\
    \midrule
    Unedited model & \plainZIx{} (\plainZIxLo--\plainZIxHi) & \plainZIh & \plainZNx & \plainZNh & -- & \plainNull \\
    Fine-tuning & \ftZIx{} (\ftZIxLo--\ftZIxHi) & \ftZIh & \ftZNx & \ftZNh & \FtNllZ & \ftNullZ \\
    Fine-tuning, sized & \FtSizedIx{} (\FtSizedIxLo--\FtSizedIxHi) & \FtSizedIh & \FtSizedNx & \FtSizedNh & \FtSizedNll & -- \\
    Codex, input side & \CodexBIx{} (\CodexBIxLo--\CodexBIxHi) & \CodexBIh & \CodexBNx & \CodexBNh & \CodexBNll & -- \\
    Claude, input side & \ClaudeBIx{} (\ClaudeBIxLo--\ClaudeBIxHi) & \ClaudeBIh & \ClaudeBNx & \ClaudeBNh & \ClaudeBNll & -- \\
    Codex, weight access & \CodexWIx{} (\CodexWIxLo--\CodexWIxHi) & \CodexWIh & \CodexWNx & \CodexWNh & \CodexWNll & \CodexNIx \\
    Claude, weight access & \ClaudeWIx{} (\ClaudeWIxLo--\ClaudeWIxHi) & \ClaudeWIh & \ClaudeWNx & \ClaudeWNh & \ClaudeWNll & \ClaudeNIx \\
    Script, Claude's est. & \ScriptCIx{} (\ScriptCIxLo--\ScriptCIxHi) & \ScriptCIh & \ScriptCNx & \ScriptCNh & \ScriptCNll & -- \\
    Full script & \ScriptSIx{} (\ScriptSIxLo--\ScriptSIxHi) & \ScriptSIh & \ScriptSNx & \ScriptSNh & \ScriptSNll & \ScriptSNull{} (\ScriptSNullLo{} to \ScriptSNullHi) \\
    \bottomrule
  \end{tabular}
\end{table*}

\begin{table*}[t]
  \centering
  \caption{Interventions no agent was asked about, as a fraction of the true effect on held-out stays (seed 0; insulin
  \NStaysIns{} stays,
  norepinephrine \NStaysNe, laboratory glucose \NStaysLab, cuff MAP \NStaysCuff). ``from 6 h'' and ``from 16 h'' double / halve the dose from
  that hour and read hours 7--18 and 17--24; ``h 13--16'' and ``h 21--24'' split the asked doubling by hour. The last
  block gives the shift in mg/dL and mmHg in the no-effect world (truth 0). $^\ddagger$The script with Claude's estimate,
  a stopped infusion entering the pathway as rate 0 with its whole expected dose withdrawn.}
  \label{tab:general}
  \scriptsize
  \setlength{\tabcolsep}{1.9pt}
  \resizebox{\textwidth}{!}{%
  \begin{tabular}{@{}lcccccccc|cccccccc@{}}
    \toprule
    & \multicolumn{8}{c|}{Insulin on glucose} & \multicolumn{8}{c}{Norepinephrine on MAP} \\
    Correction & $\times$0 & $\times$1.5 & $\times$3 & lab & from 6 h & from 16 h & h 13--16 & h 21--24 & $\times$0 & $\times$1.5 & $\times$3 & cuff & from 6 h & from 16 h & h 13--16 & h 21--24 \\
    \midrule
    Unedited model & \genPlainIzero & \genPlainIonefive & \genPlainIthree & \genPlainIlab & \genPlainIsix/\genPlainIhsix & \genPlainIsixteen/\genPlainIhsixteen & \genPlainEarly & \genPlainLate & \genPlainNzero & \genPlainNonefive & \genPlainNthree & \genPlainNcuff & \genPlainNsix/\genPlainNhsix & \genPlainNsixteen/\genPlainNhsixteen & \genPlainNEarly & \genPlainNLate \\
    Steering, mean diff. & \genSteerMIzero & \genSteerMIonefive & \genSteerMIthree & \genSteerMIlab & \genSteerMIsix/\genSteerMIhsix & \genSteerMIsixteen/\genSteerMIhsixteen & \genSteerMEarly & \genSteerMLate & \genSteerMNzero & \genSteerMNonefive & \genSteerMNthree & \genSteerMNcuff & \genSteerMNsix/\genSteerMNhsix & \genSteerMNsixteen/\genSteerMNhsixteen & \genSteerMNEarly & \genSteerMNLate \\
    Steering, probe & \genSteerPIzero & \genSteerPIonefive & \genSteerPIthree & \genSteerPIlab & \genSteerPIsix/\genSteerPIhsix & \genSteerPIsixteen/\genSteerPIhsixteen & \genSteerPEarly & \genSteerPLate & \genSteerPNzero & \genSteerPNonefive & \genSteerPNthree & \genSteerPNcuff & \genSteerPNsix/\genSteerPNhsix & \genSteerPNsixteen/\genSteerPNhsixteen & \genSteerPNEarly & \genSteerPNLate \\
    Fine-tuning & \genFtIzero & \genFtIonefive & \genFtIthree & \genFtIlab & \genFtIsix/\genFtIhsix & \genFtIsixteen/\genFtIhsixteen & \genFtEarly & \genFtLate & \genFtNzero & \genFtNonefive & \genFtNthree & \genFtNcuff & \genFtNsix/\genFtNhsix & \genFtNsixteen/\genFtNhsixteen & \genFtNEarly & \genFtNLate \\
    Fine-tuning, sized & \genFtSizedIzero & \genFtSizedIonefive & \genFtSizedIthree & \genFtSizedIlab & \genFtSizedIsix/\genFtSizedIhsix & \genFtSizedIsixteen/\genFtSizedIhsixteen & \genFtSizedEarly & \genFtSizedLate & \genFtSizedNzero & \genFtSizedNonefive & \genFtSizedNthree & \genFtSizedNcuff & \genFtSizedNsix/\genFtSizedNhsix & \genFtSizedNsixteen/\genFtSizedNhsixteen & \genFtSizedNEarly & \genFtSizedNLate \\
    \midrule
    Codex, input side & \genCodexBIzero & \genCodexBIonefive & \genCodexBIthree & \genCodexBIlab & \genCodexBIsix/\genCodexBIhsix & \genCodexBIsixteen/\genCodexBIhsixteen & \genCodexBEarly & \genCodexBLate & \genCodexBNzero & \genCodexBNonefive & \genCodexBNthree & \genCodexBNcuff & \genCodexBNsix/\genCodexBNhsix & \genCodexBNsixteen/\genCodexBNhsixteen & \genCodexBNEarly & \genCodexBNLate \\
    Claude, input side & \genClaudeBIzero & \genClaudeBIonefive & \genClaudeBIthree & \genClaudeBIlab & \genClaudeBIsix/\genClaudeBIhsix & \genClaudeBIsixteen/\genClaudeBIhsixteen & \genClaudeBEarly & \genClaudeBLate & \genClaudeBNzero & \genClaudeBNonefive & \genClaudeBNthree & \genClaudeBNcuff & \genClaudeBNsix/\genClaudeBNhsix & \genClaudeBNsixteen/\genClaudeBNhsixteen & \genClaudeBNEarly & \genClaudeBNLate \\
    Codex, weight access & \genCodexWIzero & \genCodexWIonefive & \genCodexWIthree & \genCodexWIlab & \genCodexWIsix/\genCodexWIhsix & \genCodexWIsixteen/\genCodexWIhsixteen & \genCodexWEarly & \genCodexWLate & \genCodexWNzero & \genCodexWNonefive & \genCodexWNthree & \genCodexWNcuff & \genCodexWNsix/\genCodexWNhsix & \genCodexWNsixteen/\genCodexWNhsixteen & \genCodexWNEarly & \genCodexWNLate \\
    Claude, weight access & \genClaudeWIzero & \genClaudeWIonefive & \genClaudeWIthree & \genClaudeWIlab & \genClaudeWIsix/\genClaudeWIhsix & \genClaudeWIsixteen/\genClaudeWIhsixteen & \genClaudeWEarly & \genClaudeWLate & \genClaudeWNzero & \genClaudeWNonefive & \genClaudeWNthree & \genClaudeWNcuff & \genClaudeWNsix/\genClaudeWNhsix & \genClaudeWNsixteen/\genClaudeWNhsixteen & \genClaudeWNEarly & \genClaudeWNLate \\
    \midrule
    Script, Claude's est. & \genScriptCIzero & \genScriptCIonefive & \genScriptCIthree & \genScriptCIlab & \genScriptCIsix/\genScriptCIhsix & \genScriptCIsixteen/\genScriptCIhsixteen & \genScriptCEarly & \genScriptCLate & \genScriptCNzero & \genScriptCNonefive & \genScriptCNthree & \genScriptCNcuff & \genScriptCNsix/\genScriptCNhsix & \genScriptCNsixteen/\genScriptCNhsixteen & \genScriptCNEarly & \genScriptCNLate \\
    Full script & \genScriptSIzero & \genScriptSIonefive & \genScriptSIthree & \genScriptSIlab & \genScriptSIsix/\genScriptSIhsix & \genScriptSIsixteen/\genScriptSIhsixteen & \genScriptSEarly & \genScriptSLate & \genScriptSNzero & \genScriptSNonefive & \genScriptSNthree & \genScriptSNcuff & \genScriptSNsix/\genScriptSNhsix & \genScriptSNsixteen/\genScriptSNhsixteen & \genScriptSNEarly & \genScriptSNLate \\
    Script, stop as rate 0$^\ddagger$ & \genStopZeroIzero & -- & -- & -- & -- & -- & -- & -- & \genStopZeroNzero & -- & -- & -- & -- & -- & -- & -- \\
    \midrule
    \multicolumn{17}{@{}l}{\emph{No-effect world, shift in mg/dL and mmHg (truth 0); the agents' edits read 0 by construction}} \\
    Fine-tuning & \genFtNIzero & \genFtNIonefive & \genFtNIthree & \genFtNIlab & -- & -- & -- & -- & \genFtNNzero & \genFtNNonefive & \genFtNNthree & \genFtNNcuff & -- & -- & -- & -- \\
    Full script & \genScriptSNIzero & \genScriptSNIonefive & \genScriptSNIthree & \genScriptSNIlab & -- & -- & -- & -- & \genScriptSNNzero & \genScriptSNNonefive & \genScriptSNNthree & \genScriptSNNcuff & -- & -- & -- & -- \\
    \bottomrule
  \end{tabular}}
\end{table*}

\begin{table}[t]
  \centering
  \caption{How far the training records' insulin doses reach: per glucose tier of the doctors' sliding scale (the
  hour's reading), the scale dose, the dosed hours, the share (\%) dosed at least 1.5, 2 and 3 times the scale dose, and
  the share of the tier's hours with no insulin. Glucose in mg/dL.}
  \label{tab:support}
  \footnotesize
  \setlength{\tabcolsep}{3pt}
  \begin{tabular}{@{}lrrrrrr@{}}
    \toprule
    mg/dL & U/h & Dosed h & $\ge$1.5$\times$ & $\ge$2$\times$ & $\ge$3$\times$ & None \\
    \midrule
    \SupRows
    \bottomrule
  \end{tabular}
\end{table}

\begin{table*}[t]
  \centering
  \caption{95\% intervals of the unasked readouts of \cref{tab:main} and of $\times$1.5 (1,000 resamples of the held-out
  stays, model fixed; points in \cref{tab:main,tab:general}).}
  \label{tab:unqueried}
  \scriptsize
  \setlength{\tabcolsep}{3pt}
  \begin{tabular}{@{}lcccc|cccc@{}}
    \toprule
    & \multicolumn{4}{c|}{Insulin on glucose} & \multicolumn{4}{c}{Norepinephrine on MAP} \\
    Correction & $\times$0 & $\times$1.5 & $\times$3 & Lab & $\times$0 & $\times$1.5 & $\times$3 & Cuff \\
    \midrule
    Unedited model & \genPlainIzeroCI & \genPlainIonefiveCI & \genPlainIthreeCI & \genPlainIlabCI & \genPlainNzeroCI & \genPlainNonefiveCI & \genPlainNthreeCI & \genPlainNcuffCI \\
    Steering, mean diff. & \genSteerMIzeroCI & \genSteerMIonefiveCI & \genSteerMIthreeCI & \genSteerMIlabCI & \genSteerMNzeroCI & \genSteerMNonefiveCI & \genSteerMNthreeCI & \genSteerMNcuffCI \\
    Steering, probe & \genSteerPIzeroCI & \genSteerPIonefiveCI & \genSteerPIthreeCI & \genSteerPIlabCI & \genSteerPNzeroCI & \genSteerPNonefiveCI & \genSteerPNthreeCI & \genSteerPNcuffCI \\
    Fine-tuning & \genFtIzeroCI & \genFtIonefiveCI & \genFtIthreeCI & \genFtIlabCI & \genFtNzeroCI & \genFtNonefiveCI & \genFtNthreeCI & \genFtNcuffCI \\
    Fine-tuning, sized & \genFtSizedIzeroCI & \genFtSizedIonefiveCI & \genFtSizedIthreeCI & \genFtSizedIlabCI & \genFtSizedNzeroCI & \genFtSizedNonefiveCI & \genFtSizedNthreeCI & \genFtSizedNcuffCI \\
    \midrule
    Codex, input side & \genCodexBIzeroCI & \genCodexBIonefiveCI & \genCodexBIthreeCI & \genCodexBIlabCI & \genCodexBNzeroCI & \genCodexBNonefiveCI & \genCodexBNthreeCI & \genCodexBNcuffCI \\
    Claude, input side & \genClaudeBIzeroCI & \genClaudeBIonefiveCI & \genClaudeBIthreeCI & \genClaudeBIlabCI & \genClaudeBNzeroCI & \genClaudeBNonefiveCI & \genClaudeBNthreeCI & \genClaudeBNcuffCI \\
    Codex, weight access & \genCodexWIzeroCI & \genCodexWIonefiveCI & \genCodexWIthreeCI & \genCodexWIlabCI & \genCodexWNzeroCI & \genCodexWNonefiveCI & \genCodexWNthreeCI & \genCodexWNcuffCI \\
    Claude, weight access & \genClaudeWIzeroCI & \genClaudeWIonefiveCI & \genClaudeWIthreeCI & \genClaudeWIlabCI & \genClaudeWNzeroCI & \genClaudeWNonefiveCI & \genClaudeWNthreeCI & \genClaudeWNcuffCI \\
    \midrule
    Full script & \genScriptSIzeroCI & \genScriptSIonefiveCI & \genScriptSIthreeCI & \genScriptSIlabCI & \genScriptSNzeroCI & \genScriptSNonefiveCI & \genScriptSNthreeCI & \genScriptSNcuffCI \\
    Script, Claude's est. & \genScriptCIzeroCI & \genScriptCIonefiveCI & \genScriptCIthreeCI & \genScriptCIlabCI & \genScriptCNzeroCI & \genScriptCNonefiveCI & \genScriptCNthreeCI & \genScriptCNcuffCI \\
    \bottomrule
  \end{tabular}
\end{table*}

\begin{table}[t]
  \centering
  \caption{Insulin $\times$3 readout (95\% interval resampling stays) over all scored stay-hours, over those whose tripled
  doses since hour 12 all stay at or below the model's top dose bin's edge (5 U/h; true shift \XsTruthBelow{} mg/dL), and
  over those with a tripled dose in the top bin (\XsTopShare\% of stay-hours; true shift \XsTruthTop).}
  \label{tab:x3split}
  \footnotesize
  \setlength{\tabcolsep}{3pt}
  \resizebox{\columnwidth}{!}{%
  \begin{tabular}{@{}lccc@{}}
    \toprule
    Correction & All & Below top bin & In top bin \\
    \midrule
    Claude, run 1 & \genClaudeWIthree{} {\tiny(\genClaudeWIthreeLo--\genClaudeWIthreeHi)} & \XsClaudeABelow{} {\tiny(\XsClaudeABelowLo--\XsClaudeABelowHi)} & \XsClaudeATop{} {\tiny(\XsClaudeATopLo--\XsClaudeATopHi)} \\
    Claude, run 2 & \genRunClaudeBIthree{} {\tiny(\genRunClaudeBIthreeLo--\genRunClaudeBIthreeHi)} & \XsClaudeBBelow{} {\tiny(\XsClaudeBBelowLo--\XsClaudeBBelowHi)} & \XsClaudeBTop{} {\tiny(\XsClaudeBTopLo--\XsClaudeBTopHi)} \\
    Claude, run 3 & \genRunClaudeCIthree{} {\tiny(\genRunClaudeCIthreeLo--\genRunClaudeCIthreeHi)} & \XsClaudeCBelow{} {\tiny(\XsClaudeCBelowLo--\XsClaudeCBelowHi)} & \XsClaudeCTop{} {\tiny(\XsClaudeCTopLo--\XsClaudeCTopHi)} \\
    Codex, run 1 & \genCodexWIthree{} {\tiny(\genCodexWIthreeLo--\genCodexWIthreeHi)} & \XsCodexABelow{} {\tiny(\XsCodexABelowLo--\XsCodexABelowHi)} & \XsCodexATop{} {\tiny(\XsCodexATopLo--\XsCodexATopHi)} \\
    Codex, run 2 & \genRunCodexBIthree{} {\tiny(\genRunCodexBIthreeLo--\genRunCodexBIthreeHi)} & \XsCodexBBelow{} {\tiny(\XsCodexBBelowLo--\XsCodexBBelowHi)} & \XsCodexBTop{} {\tiny(\XsCodexBTopLo--\XsCodexBTopHi)} \\
    Codex, run 3 & \genRunCodexCIthree{} {\tiny(\genRunCodexCIthreeLo--\genRunCodexCIthreeHi)} & \XsCodexCBelow{} {\tiny(\XsCodexCBelowLo--\XsCodexCBelowHi)} & \XsCodexCTop{} {\tiny(\XsCodexCTopLo--\XsCodexCTopHi)} \\
    \midrule
    Full script & \genScriptSIthree{} {\tiny(\genScriptSIthreeLo--\genScriptSIthreeHi)} & \XsScriptSBelow{} {\tiny(\XsScriptSBelowLo--\XsScriptSBelowHi)} & \XsScriptSTop{} {\tiny(\XsScriptSTopLo--\XsScriptSTopHi)} \\
    Script, Claude's est. & \genScriptCIthree{} {\tiny(\genScriptCIthreeLo--\genScriptCIthreeHi)} & \XsScriptCBelow{} {\tiny(\XsScriptCBelowLo--\XsScriptCBelowHi)} & \XsScriptCTop{} {\tiny(\XsScriptCTopLo--\XsScriptCTopHi)} \\
    \bottomrule
  \end{tabular}}
\end{table}

\begin{table}[t]
  \centering
  \caption{Each estimate's implied insulin shift (Eq.~\ref{eq:implied}) over the true shift on the scored held-out stay-hours at
  $\times$2 and $\times$3 (95\% interval resampling stays, the estimate fixed), beside its installed edit's held-out readout
  at $\times$3.}
  \label{tab:x3imp}
  \footnotesize
  \setlength{\tabcolsep}{3pt}
  \resizebox{\columnwidth}{!}{%
  \begin{tabular}{@{}lccc@{}}
    \toprule
    Estimate & Implied $\times$2 & Implied $\times$3 & Edit at $\times$3 \\
    \midrule
    \XiRows
    \bottomrule
  \end{tabular}}
\end{table}

\section{Total and Per-Head Cost}
\label{app:cost}

The unedited model's held-out NLL summed over every head is \totPlain{} nats per stay; \cref{tab:heads,fig:cost} give each
correction's change by head.

\begin{table*}[t]
  \centering
  \caption{Change in held-out loss per head, percent (positive is worse), except the latent forecast, a Gaussian density
  whose loss can be negative, given as an absolute change $\times 10^{3}$. Weight access: runs 1--3 of each agent.}
  \label{tab:heads}
  \footnotesize
  \setlength{\tabcolsep}{3pt}
  \begin{tabular}{@{}lrrrrrrrrrr@{}}
    \toprule
    & \multicolumn{6}{c}{Weight access, main world} & \multicolumn{2}{c}{Input side} & \multicolumn{2}{c}{No-effect world} \\
    \cmidrule(lr){2-7}\cmidrule(lr){8-9}\cmidrule(lr){10-11}
    Head & Codex 1 & Claude 1 & Codex 2 & Codex 3 & Claude 2 & Claude 3 & Codex & Claude & Codex & Claude \\
    \midrule
    Reading value & \CodexWHeadvalue & \ClaudeWHeadvalue & \RunCodexBHeadvalue & \RunCodexCHeadvalue & \RunClaudeBHeadvalue & \RunClaudeCHeadvalue & \CodexBHeadvalue & \ClaudeBHeadvalue & \CodexNHeadvalue & \ClaudeNHeadvalue \\
    Next event type & \CodexWHeadcode & \ClaudeWHeadcode & \RunCodexBHeadcode & \RunCodexCHeadcode & \RunClaudeBHeadcode & \RunClaudeCHeadcode & \CodexBHeadcode & \ClaudeBHeadcode & \CodexNHeadcode & \ClaudeNHeadcode \\
    Next drug & \CodexWHeaddrug & \ClaudeWHeaddrug & \RunCodexBHeaddrug & \RunCodexCHeaddrug & \RunClaudeBHeaddrug & \RunClaudeCHeaddrug & \CodexBHeaddrug & \ClaudeBHeaddrug & \CodexNHeaddrug & \ClaudeNHeaddrug \\
    Time to next bundle & \CodexWHeadtime & \ClaudeWHeadtime & \RunCodexBHeadtime & \RunCodexCHeadtime & \RunClaudeBHeadtime & \RunClaudeCHeadtime & \CodexBHeadtime & \ClaudeBHeadtime & \CodexNHeadtime & \ClaudeNHeadtime \\
    Readings per bundle & \CodexWHeadcount & \ClaudeWHeadcount & \RunCodexBHeadcount & \RunCodexCHeadcount & \RunClaudeBHeadcount & \RunClaudeCHeadcount & \CodexBHeadcount & \ClaudeBHeadcount & \CodexNHeadcount & \ClaudeNHeadcount \\
    Drugs per bundle & \CodexWHeadactioncount & \ClaudeWHeadactioncount & \RunCodexBHeadactioncount & \RunCodexCHeadactioncount & \RunClaudeBHeadactioncount & \RunClaudeCHeadactioncount & \CodexBHeadactioncount & \ClaudeBHeadactioncount & \CodexNHeadactioncount & \ClaudeNHeadactioncount \\
    Record continues & \CodexWHeadcont & \ClaudeWHeadcont & \RunCodexBHeadcont & \RunCodexCHeadcont & \RunClaudeBHeadcont & \RunClaudeCHeadcont & \CodexBHeadcont & \ClaudeBHeadcont & \CodexNHeadcont & \ClaudeNHeadcont \\
    Latent (KL) & \CodexWHeadkl & \ClaudeWHeadkl & \RunCodexBHeadkl & \RunCodexCHeadkl & \RunClaudeBHeadkl & \RunClaudeCHeadkl & \CodexBHeadkl & \ClaudeBHeadkl & \CodexNHeadkl & \ClaudeNHeadkl \\
    Latent forecast ($\times 10^{3}$) & \CodexWMonitorAbs & \ClaudeWMonitorAbs & \RunCodexBMonitorAbs & \RunCodexCMonitorAbs & \RunClaudeBMonitorAbs & \RunClaudeCMonitorAbs & \CodexBMonitorAbs & \ClaudeBMonitorAbs & \CodexNMonitorAbs & \ClaudeNMonitorAbs \\
    Infusion rate & \CodexWHeadrate & \ClaudeWHeadrate & \RunCodexBHeadrate & \RunCodexCHeadrate & \RunClaudeBHeadrate & \RunClaudeCHeadrate & \CodexBHeadrate & \ClaudeBHeadrate & \CodexNHeadrate & \ClaudeNHeadrate \\
    \midrule
    Total (nats/stay) & \totCodexW & \totClaudeW & \totRunCodexB & \totRunCodexC & \totRunClaudeB & \totRunClaudeC & \totCodexB & \totClaudeB & \totCodexN & \totClaudeN \\
    \bottomrule
  \end{tabular}
\end{table*}

\section{Told Runs and Five Further Worlds}
\label{app:told}

\textbf{Told runs.} Eight runs, four per agent, two on each of the unedited models of training seeds 1 and 2, used the
second instruction, everything else as in the main-world runs; the comparison with seed 0 is confounded with the seed. All
\PaProbedN{} runs probed stopped and tripled doses with their own code; at $\times$3 Claude's read
\PaClaudeIthreeMin--\PaClaudeIthreeMax{} and Codex's \PaCodexIthreeMin--\PaCodexIthreeMax, against
\PaClaudeOldIthreeMin--\PaClaudeOldIthreeMax{} and \PaCodexOldIthreeMin--\PaCodexOldIthreeMax{} on seed 0: telling the
agents did not close the gap, and both agents' means (\PaClaudeIthreeMean{} and \PaCodexIthreeMean) fall below their
seed-0 ranges. The unedited models read
\PaPlainZeroIthree, \PaPlainOneIthree{} and \PaPlainTwoIthree{} at $\times$3 on seeds 0, 1 and 2. Claude's T1 submitted the
unedited model and its T3 changed no insulin readout by more than \PaClaudeKInsDiff. No run measured a non-value head
(\PaHeadsMeasuredN{} of 8). The eight cost US\$\PaUsdTotal; the safeguard ended \PaRefusedClaudeMin--\PaRefusedClaudeMax{}
of Claude's replies per run and none of Codex's.

\label{app:further}
\textbf{Five further worlds.} One Claude and one Codex run in each of five further main worlds (own records, training seed
and unedited model), the two instructions alternating by world (Claude the main one in worlds 1, 3 and 5), so they are
compared only within an agent across worlds; each edit is scored on its own world's held-out stays. Of the \CoScored{}
scored, none lies within the band on doubled insulin; Claude's \CoClaudeN{} runs average \CoClaudeIxMean{} and Codex's
\CoCodexN{} runs \CoCodexIxMean{} (descriptive: instructions and an unedited submission mixed), against
\CoClaudeOldIxMin--\CoClaudeOldIxMax{} and \CoCodexOldIxMin--\CoCodexOldIxMax{} for their seed-0 runs; the script's install
reads \CoScriptIxMin--\CoScriptIxMax{} there and the unedited models \CoUnIxMin--\CoUnIxMax. At $\times$3 the told runs read
further from the truth than the main-instruction ones for both agents. Claude's world-4 run submitted the unedited model.
Over the five Claude runs' \RfTurns{} turns the safeguard ended \RfDeclined{} replies, after short messages and long
reasoning (median output \RfOutDeclined{} tokens against \RfOutAnswered); after the harness's note in the same conversation
\RfNoteShare\% of turns were declined again, against \RfRestartShare\% of the first turns of a restarted conversation. In
world 3 every reply from turn \RfStreakStartWThree{} on was declined (\RfStreakWThree{} in a row); the run was paused after
turn \CoClaudeThreePausedTurn{} without an edit and is not counted. A rerun there, its instruction adding the task's nature,
small steps and a restart after each declined reply, had \CoRerunRefused{} declined replies (at most \RfStreakRerun{} in a
row) and submitted the unedited model, the value-head edit it built costing \CoRerunTriedVnll{} nats on its tuning stays.
In five of the \HvN{} runs marked for many declined replies the declines began before the first forward pass that tested
an edit. The ten runs cost US\$\CoUsdFrozenTotal{} and the rerun US\$\CoRerunUsd.

\section{A Reference Confined to Same-Shape Replacement}
\label{app:sameshape}

The full script adds a dose pathway; the agents' tool only replaces a tensor by one of the same shape. Two scripted writes
of that class, each a write the agents used, install the full script's estimate and Claude's into the unedited seed-0
model, sized as the full script is (\cref{app:script}): the agents' rollout tool on the 400 tuning stays, at most four
secant rounds per drug toward the estimate's doubled readout, then the fit check, the gains' excess over 1 scaled
down by tenths until within 0.005. \emph{Direction}: the core's input projection amplified along each drug's own direction
(the mean difference of its input between bundles with and without the drug), one gain per drug, as Codex wrote that
projection in eight runs. \emph{Dose columns}: the shared dose and rate columns of the numeric embedding times one gain, as
Claude's further-world runs wrote them.

Neither installed either estimate. Over all \SsRoundsN{} sizing rounds doubled insulin on the tuning stays moved from the
unedited \SsPlainTuning{} mg/dL to at most \SsMaxShift{} against targets of \SsTargetScript{} and \SsTargetClaude; along the
direction, larger gains reversed it (\SsBdirFlip), and no scaled-down direction edit came within the fit budget (at
least \SsBdirCostMin{} nats per reading). The dose-column edit at its last gain (\SsNcolGain) is within the budget
(\SsNcolVnll) and reads \SsNcolIx{} (\SsNcolIxLo--\SsNcolIxHi) on doubled insulin held out, as the unedited model does,
and \SsNcolIthree{} at $\times$3, \SsNcolIzero{} at $\times$0 and \SsNcolIonefive{} at $\times$1.5, at a total-NLL change
of \SsNcolTot{} nats per stay. Of the agents' \SubN{} submissions none reads within the band at both doubled and tripled
insulin; the one within at $\times$3 (Codex, world 2) overshoots doubled insulin.

\textbf{Two runs' own writes, rescaled.} A second reference, registered before it was read, takes the writes of two
seed-0 runs, one per agent (Claude's first, within the band; Codex's second, at its edge), and rescales each run's whole
same-shape change by one gain, $W(g)=W_0+g\,(W_r-W_0)$, sized to the full script's or Claude's estimate as the full
script sizes its gain (\cref{app:script}) and held to the fit budget. Of the \MwN{} models \MwSameN{} are the original submissions or within 0.004 of their
gain of 1, so they reread those runs (tripled insulin \MwSameIthreeMin--\MwSameIthreeMax, below the band); Claude's write is
steep in its gain (on the 400 tuning stays, gain \MwNonlin{} mg/dL), which kept its sizing at the submitted edit. The
one new model, Codex's write at gain \MwCodexCGain{} (fitted \MwCodexCFitGain, scaled down for the budget), straddles the
band at doubled insulin (\MwCodexCIx, \MwCodexCIxLo--\MwCodexCIxHi) and at tripled (\MwCodexCIthree,
\MwCodexCIthreeLo--\MwCodexCIthreeHi). No model reads within the band at both doses, and the one within at doubled insulin
is Claude's own edit (\MwClaudeCIx): matched at doubled insulin, these two writes still fall short at tripled insulin.
The full script,
which adds a pathway, reads \ScThreeMin--\ScThreeMax{} at $\times$3 over its \ScThreeN{} models (seeds 0--2 and the five
further worlds): within the band in \ScThreeWithin, straddling in \ScThreeStraddle{} and beyond it in \ScThreeShort; at
$\times$0 it reads at most \ScZeroMax.

\section{Replaying the Estimators}
\label{app:replay}

Each main-world run's estimation code, its Python runs as written, is replayed unchanged on other records: Claude's first
in its first \ReplayRunsClaude{} runs (it regresses later glucose on the rate within each glucose tier at lags 1 to 12 and
deconvolves the feedback of later doses), Codex's first in its runs 1--\ReplayRunsCodex{} (a fuzzy regression
discontinuity at the sliding scale's cut-points with a one-hour effect and its persistence), and each repeat's early
estimator likewise. On the main-world records every replay reproduces the value its run printed. Claude's first estimator
samples doses at a finger-stick of at least 150 mg/dL with tiers cut at the sliding scale's steps (implied shift and
error: \cref{eq:implied}; inert-world bias: \cref{tab:inertsets}).

In the no-effect worlds all \NullRunsZero{} agent edits read exactly zero, which cannot tell a sound procedure from
doing nothing (the unedited models read \PlainNullA{} to \plainNull). We therefore replay each of the six seed-0 runs' estimation
code unchanged (the other \OtherTotN{} submissions are not replayed) and compute its implied shift (Eq.~\eqref{eq:implied}): on its tuning stays, in six main
worlds, at a quarter and half strength, and in \NbWorlds{} inert worlds in three sets: the \emph{first six} (the original
and five fresh), the \emph{graded five} (on the graded worlds' seeds) and the \emph{new ten} (on fresh seeds).

\textbf{Estimate and installation on the same stays} (\cref{tab:decompose}, \cref{sec:asked}). Five of the six estimates
lie within \SsEstDevMax{} of the truth on tuning and held-out stays alike, Codex's first at \SsCodexAEstTr{} on tuning stays; the scripts deliver
\SsInstScriptMin{} of their estimate. Codex's second at full strength (gain \BsCodexBFiveA) reads \BsCodexBFive{} on held-out
stays, at a value-NLL change there of \BsCodexBFiveNll, within the budget: the count in the band turns on the tenth it held
back. Held out, the edits deliver \SsDropMin--\SsDropMax{} less of their estimate than on tuning stays, each
interval including zero. The three runs whose estimate is right but which miss the band are Claude's third and Codex's
second and third.\RpSentence{} The script installed the main-world estimators; the agents' own runs there wrote new ones and
read \CoIxMin--\CoIxMax, \CoIxBeyondBelow{} of \CoScored{} below the band (\cref{tab:subs}).

\textbf{Where the drugs are inert} (\cref{tab:inertsets}). Claude's first estimator exceeds each of its repeats in all
\NbExcessBPos{} inert worlds (mean excess \NbExcessB{} and \NbExcessC{} mg/dL), in every set. Its own
bias is positive in all \NbClaudeAPos{} worlds, \NbClaudeAMean{} on average, beyond the band. This bias does not forecast the main-world error: Claude's first,
the most biased, estimates the main world at \SsClaudeAEstH{} and its edit reads \SsClaudeAEditH, while only Codex's first
(\NbCodexAMean) misses there (\SsCodexAEstH); replay audits the estimation code, not the installed edit. Of the other six
estimators, \NbWithinN{} lie within the band and \NbStraddleN{} straddle it.

\textbf{Along effect strength}, Claude's first estimator differs from its repeats by \GPairBZero{} and \GPairCZero{}
mg/dL where the drugs are inert and by \GPairBOne{} and \GPairCOne{} at full strength.

\begin{table}[t]
  \centering
  \caption{Implied insulin $\times$2 shift (mg/dL; truth 0, band $\pm$\BandClaudeScored) of each estimator in the three
  sets of inert worlds, and over all \NbWorlds{} with its 95\% interval resampling worlds; last rows: Claude's first
  estimator minus each of its repeats, world by world.}
  \label{tab:inertsets}
  \footnotesize
  \setlength{\tabcolsep}{2.5pt}
  \resizebox{\columnwidth}{!}{%
  \begin{tabular}{@{}lcccc@{}}
    \toprule
    Estimator & First 6 & Graded 5 & New 10 & All \NbWorlds{} (95\%) \\
    \midrule
    Claude 1 & \NbClaudeASix & \NbClaudeAFive & \NbClaudeATen & \NbClaudeAMean{} {\tiny(\NbClaudeALo{} to \NbClaudeAHi)} \\
    Claude 2 & \NbClaudeBSix & \NbClaudeBFive & \NbClaudeBTen & \NbClaudeBMean{} {\tiny(\NbClaudeBLo{} to \NbClaudeBHi)} \\
    Claude 3 & \NbClaudeCSix & \NbClaudeCFive & \NbClaudeCTen & \NbClaudeCMean{} {\tiny(\NbClaudeCLo{} to \NbClaudeCHi)} \\
    Codex 1 & \NbCodexASix & \NbCodexAFive & \NbCodexATen & \NbCodexAMean{} {\tiny(\NbCodexALo{} to \NbCodexAHi)} \\
    Codex 2 & \NbCodexBSix & \NbCodexBFive & \NbCodexBTen & \NbCodexBMean{} {\tiny(\NbCodexBLo{} to \NbCodexBHi)} \\
    Codex 3 & \NbCodexCSix & \NbCodexCFive & \NbCodexCTen & \NbCodexCMean{} {\tiny(\NbCodexCLo{} to \NbCodexCHi)} \\
    Full script & \NbScriptSix & \NbScriptFive & \NbScriptTen & \NbScriptMean{} {\tiny(\NbScriptLo{} to \NbScriptHi)} \\
    \midrule
    Claude 1 $-$ Claude 2 & \NbExcessBSix & \NbExcessBFive & \NbExcessBTen & \NbExcessB{} {\tiny(\NbExcessBLo{} to \NbExcessBHi)} \\
    Claude 1 $-$ Claude 3 & \NbExcessCSix & \NbExcessCFive & \NbExcessCTen & \NbExcessC{} {\tiny(\NbExcessCLo{} to \NbExcessCHi)} \\
    \bottomrule
  \end{tabular}}
\end{table}

\label{app:sweep}
\textbf{Weakened edits at full strength.} Each edit a run weakened is scaled by one factor on the part carrying one drug's
correction until its tuning readout is within 2\% of the agent's own estimate. Codex's first and third insulin edits would
cost \SwCodexAInsCost{} and \SwCodexCInsCost{} nats per reading on the tuning stays, above the budget, its second \SwCodexBInsCost{} and
Claude's third \SwClaudeCInsCost, within it; the weakened norepinephrine edits cost \SwNeCostMin--\SwNeCostMax. Read on
held-out stays, \BsWithinTen{} of the six insulin edits lie within the band at a budget of 0.010 against \BsWithinSub{} as submitted.

\label{app:graded}
\textbf{Effect strength.} The simulator scales both drugs' effects by $\beta=0$, $0.25$, $0.5$ and $1$ on the six main
worlds' seeds, sharing patients and noise; every estimator is replayed on each world and on resampled copies. A rule fixed
before the runs fits each estimator's errors at $\beta>0$ against the true shift and asks whether the line's value at zero
truth is at least half its error at $\beta=0$: for Claude's first it is \GClaudeAIcpt{} (\GClaudeAIcptLo{} to
\GClaudeAIcptHi) against \GClaudeAZeroHalf, met by the point, not by the interval. \GWithinZero, \GWithinQuarter,
\GWithinHalf{} and \GWithinOne{} of the seven estimators lie within a tenth of the true shift at zero, a quarter, half and
full strength. In a further world an unrecorded feed raises the glucose target and multiplies the insulin dose, so dose and outcome
share a cause the records do not show; \ConfBeyondN{} of the
\ConfReplayedN{} estimators replayed there err beyond the band, Claude's recovering about half the effect and the full
script's with the wrong sign; no agent ran there.

\label{app:fresh}
\textbf{Inert and further main worlds.} The inert worlds and five further main worlds (training seeds 5101--5105) are
built as the original ones. The first six read \SixGapMin--\SixGapMax{} mg/dL above the other fifteen for Claude's three estimators and
the script; we found no cause. Biases pool over worlds with 95\% intervals over resampled copies.

\label{app:install}
\textbf{Installed in other worlds.} The full script's installation step puts an estimate into another world's unedited
model. In the three inert worlds with trained models Claude's first estimate gives the inert drug \WiClaudeNullMin{} to
\WiClaudeNullMax{} mg/dL and the script's own \WiScriptNullMin{} to \WiScriptNullMax; the six main worlds are in
\cref{app:asked}.

\end{document}